\documentclass[pdflatex,sn-mathphys-num]{sn-jnl}%

\usepackage{graphicx}%
\usepackage{multirow}%
\usepackage{amsmath,amssymb,amsfonts}%
\usepackage{amsthm}%
\usepackage{mathrsfs}%
\usepackage[title]{appendix}%
\usepackage{xcolor}%
\usepackage{textcomp}%
\usepackage{manyfoot}%
\usepackage{booktabs}%
\usepackage{algorithm}%
\usepackage{algorithmicx}%
\usepackage{algpseudocode}%
\usepackage{listings}%

\usepackage{subcaption}
\usepackage{bm}
\usepackage{float}
\let\orcidlogo\relax
\let\orcidlink\relax
\usepackage{orcidlink}
\usepackage{xurl}%
\usepackage{tikz}
\usetikzlibrary{arrows.meta, fit, backgrounds, calc}

\usepackage{geometry}
\newcommand{\figMainHalf}{0.48\textwidth}

\newcommand{\figMainDash}{0.98\textwidth}
\newcommand{\figSuppWide}{0.90\textwidth}
\newcommand{\figSuppHalf}{0.48\textwidth}

\newcommand{\figSuppThird}{0.31\textwidth}
\newcommand{\figSuppDash}{0.94\textwidth}
\newcommand{\figSuppAudit}{0.88\textwidth}

\begin{document}

\title[Uncertainty and Explainability in Cross-Domain Few-Shot Breast Ultrasound Image Segmentation]{Uncertainty and Explainability in Cross-Domain Few-Shot\\Breast Ultrasound Image Segmentation}

\author*[1]{\fnm{Amin} \sur{Golnari} \orcidlink{0000-0002-3841-0588}}\email{amin.g@vinuni.edu.vn}
\equalcont{These authors contributed equally to this work.}

\author[2]{\fnm{Sahar} \sur{Askari} \orcidlink{0009-0006-3933-5432}}\email{askarisahar92@gmail.com}
\equalcont{These authors contributed equally to this work.}

\author[1,3,4]{\fnm{Saeid} \sur{Sanei} \orcidlink{0000-0002-1446-5744}}\email{saeid.s@vinuni.edu.vn}

\affil*[1]{\orgdiv{College of Engineering \& Computer Science}, \orgname{VinUniversity}, \orgaddress{\city{Hanoi}, \country{Vietnam}}}

\affil[2]{\orgdiv{Department of Computer Science and Engineering}, \orgname{Shiraz University}, \orgaddress{\city{Shiraz}, \country{Iran}}}

\affil[3]{\orgdiv{College of Health Science}, \orgname{VinUniversity}, \orgaddress{\city{Hanoi}, \country{Vietnam}}}

\affil[4]{\orgdiv{Institute of Psychiatry, Psychology \& Neuroscience}, \orgname{King's College London}, \orgaddress{\country{UK}}}

\abstract{\unboldmath Breast ultrasound segmentation models based on artificial intelligence systems degrade under scanner shift and can fail silently, producing confident but wrong boundaries. We show that accuracy and reliability are separable: the backbone governs the mean accuracy, while pixel-wise uncertainty from the probabilistic model makes errors reviewable without a detectable change in mean Dice. We developed a probabilistic few-shot framework for lesion segmentation, not malignancy classification, compared it with a deterministic head, and evaluated it in a retrospective, leave-one-domain-out study covering seven datasets, seven backbones, and three heads. The mean Dice depended on the backbone ($p<10^{-9}$); no head effect was detected (Friedman $p=0.65$; average block-level differences below 0.025 Dice). Deferring 21\% most uncertain pixels raised the retained-pixel Dice from 0.785 to 0.905 and lowered pixel error from 3.95\% to 0.83\%, while deferring about 60\% of lesion pixels, with the largest gains on the weakest datasets. Uncertainty concentrated on lesions, which were deferred 2.9 times faster than under proportional removal, and the lesion calibration error of the predicted-class probability (0.12) far exceeded its overall error (0.02). Therefore, uncertainty is best used to route lesion regions to expert review, with calibration reported separately for lesion pixels. The code is available on \href{https://github.com/amingolnari/FewShotMDN}{GitHub}.}


\maketitle

\section{Introduction}
\label{introduction}

Breast cancer is the most common cancer in women worldwide. In 2022 it was diagnosed in 2.3 million women and caused 670,000 deaths \cite{freihat2025global}. Common breast abnormalities include simple cysts (anechoic, with posterior enhancement), fibroadenomas (oval, circumscribed, hypoechoic), lipid-containing \cite{gupta2019echogenic} lesions such as lipomas and fat necrosis (echogenic or isoechoic), and malignant masses (often hypoechoic with irregular margins).

Breast ultrasound (BUS) is a real-time, portable, radiation-free modality widely used for breast cancer assessment. It detects masses well but depicts microcalcifications less well than mammography, which lowers its sensitivity for ductal carcinoma in situ \cite{holzer2017cutoff}. Detection also falls with lesion size: in one reader study, 97.5\% of 5--10 mm lesions were detected, versus 71.4\% of 3 mm lesions \cite{ha2024assessment}. Benign and malignant lesions overlap in appearance, and in 763 biopsied T1-sized lesions no size cut-off could justify omitting biopsy \cite{holzer2017cutoff}. Ultrasound therefore narrows the diagnosis, but indeterminate lesions still need histopathology. This ambiguity motivates pixel-wise uncertainty estimation: a segmentation model should report how certain it is about each delineated region, showing where the segmented mass can be trusted and where expert review or histopathology is needed.

Deep networks are now applied throughout medical image analysis \cite{iqbal2023analyses}, yet aggregate scores can hide large differences in behaviour: in chest radiography, classifiers with nearly identical test performance differed widely in how strongly individual patients' records could be identified as training members \cite{askari2026demographic}. Likewise, aggregate Dice or intersection over union (IoU), a standard metric used to evaluate image segmentation, says little about where a prediction can be trusted. Speckle, acoustic shadowing, and irregular margins degrade the image quality (or the visible lesion boundary) at diagnostic interfaces. A deterministic network reduces every pixel to a single estimate, and generally, reconstruction-oriented deterministic models tend to favor smooth outputs that lower pixel-wise error while attenuating high-frequency detail \cite{golnari2026stax}, so a reliable boundary cannot be distinguished from a confident error.

Two further constraints compound this risk. First, the segmentation models degrade under shifts in scanner, protocol, or vendor \cite{yoon2023survey, bi2024generalized}, and apparent dataset invariance can mislead \cite{failure2023domain}. Cyclic leave-one-domain-out (LODO) validation exposes this fragility more rigorously than in-distribution testing \cite{alanazi2026domain, garrucho2024mamamia}. Second, pixel-wise annotation is expensive, which motivates few-shot segmentation from a handful of annotated support images \cite{tang2021fewshot}.

Explainable artificial intelligence (XAI) and uncertainty quantification address this gap from two sides. Prototype-based few-shot matching makes the link between a query region and its support evidence inspectable. Pixel-wise predictive uncertainty indicates where a prediction should not be trusted. Mixture density networks (MDNs) parameterize a Gaussian mixture at every pixel \cite{bishop1994mixture}, so the expected segmentation and several uncertainty measures follow from one forward pass, and Monte Carlo (MC) dropout adds a complementary epistemic uncertainty level \cite{gal2016dropout}. Most domain-generalization methods, however, remain deterministic \cite{chen2023trid, cvpr2022crossmodality}. Whether uncertainty levels stay reliable under unseen-domain shift, and how much acting on them helps, is rarely quantified.

This study is to find out what explainability and uncertainty add to cross-domain few-shot BUS segmentation, and where they help most. We answer it with a controlled, matched-head study under real domain shift: the proposed probabilistic few-shot framework is paired with a matched deterministic head, so that the contribution of probabilistic modelling is isolated. The central finding is that accuracy and reliability are separable. The backbone responsible for feature detection governs mean accuracy, while probabilistic heads responsible for classification and segmentation add a pixel-wise uncertainty level that makes errors reviewable without changing the mean Dice. The main objective of this work is to design a three-head AI-based classifier that gives out the image segments as well as the uncertainty levels in the edges. Our contributions are as follows.
\begin{itemize}
    \item \textbf{Testbed:} A probabilistic few-shot framework with sub-cluster prototypes, feature-wise linear modulation (FiLM), and a pixel-wise MDN, compared with a deterministic head and a coarse-to-fine variant that share the same encoder and prototype branch.
    \item \textbf{Strict dataset-level hold-out cross-domain evidence:} A cyclic LODO protocol over seven BUS datasets, seven backbones, and three heads (147 configurations), analysed with paired episode-level tests.
    \item \textbf{Accuracy--reliability attribution:} Provision of evidence that the backbone governs the mean accuracy, whereas head effects are configuration-specific and largest where the deterministic head performs poorly.
    \item \textbf{Reliability audit with a quantified deferral benefit:} Calibration by pixel subset and uncertainty stratum, and a selective-prediction analysis that measures how strongly uncertainty-guided deferral reduces the error and where the deferred pixels lie.
\end{itemize}
\noindent\textbf{Novelty:} To the best of our knowledge, three aspects of this study have not been reported together.
(\textit{i})\textit{~Few-shot cross-domain adaptation with prototype and MDN components:} this is the first study that jointly evaluates a few-shot segmentation framework built on an MDN and prototype-based explanation under a strict LODO protocol over seven breast ultrasound datasets.
(\textit{ii})\textit{~Accuracy--reliability separability:} the backbone determines mean accuracy, whereas the probabilistic head supplies pixel-wise uncertainty that makes errors reviewable without a detectable change in mean Dice.
(\textit{iii})\textit{A practical deferral mechanism:} deferring the most uncertain pixels lowered the pixel error rate 4.7-fold (3.95\% to 0.83\% at 21\% deferral), and the deferred pixels were concentrated on lesions (2.9 times faster than proportional removal), so that about 60\% of lesion pixels are routed to review.
Section~\ref{sec:related_work} reviews related work, Section~\ref{sec:methodology} describes the testbed, Section~\ref{sec:experimental} details the evaluation, Section~\ref{sec:results} reports the results, Section~\ref{sec:discussion} discusses the implications for medical imaging, and Section~\ref{sec:conclusion} concludes.

\section{Related Work}
\label{sec:related_work}

\subsection{Domain Generalization and Validation}

Domain generalization seeks models that remain reliable under shifts in hospital, scanner, or protocol without target-dataset training data \cite{yoon2023survey}. The proposed strategies include domain randomization \cite{chen2023trid}, style augmentation with dual normalization \cite{cvpr2022crossmodality}, and decoupled feature queries \cite{bi2024generalized}. These methods improve robustness while they have deterministic outcomes, so they cannot flag any unreliable prediction. In breast imaging, LODO and balanced leave-one-center-out evaluations on multicenter benchmarks expose hidden fragility \cite{alanazi2026domain, garrucho2024mamamia}.

\subsection{Few-Shot Segmentation and Prototype-Based Explanation}

Few-shot image segmentation reduces annotation burden by learning a similarity metric from support--query episodes \cite{tang2021fewshot}. For this, the AI model learns to generate pixel-level masks for new, unseen object classes using only a small handful of labeled examples. Prototype matching suits XAI because the decision rule is explicit: a query region is assigned to the support-derived prototype it most resembles.

\subsection{Probabilistic Modelling, Uncertainty, and Representation Learning}

An MDN predicts the parameters of a Gaussian mixture model, from which means, variances, and mixing weights yield both the expected output and uncertainty \cite{bishop1994mixture}. The MC dropout approximates posterior uncertainty by keeping dropout active at inference and measuring predictive disagreement \cite{gal2016dropout}. Bayesian formulations have also been proposed to improve interpretable generalization in medical segmentation \cite{gao2023bayeseg}. Such estimates are useful only if they are calibrated and ordered consistently with errors, which requires explicit evaluation over the unseen datasets. On the representation side, the supervised contrastive learning \cite{khosla2020supcon} has improved cross-vendor mammography generalization \cite{li2024domain}, and correlation alignment matches second-order feature statistics across datasets \cite{sun2016coral}.

\section{Methodology}
\label{sec:methodology}

\subsection{Framework Overview}

The testbed has five coupled components. A dataset-agnostic representation stage (Section~\ref{subsec:repr-learning}) learns image features that transfer across datasets, i.e., across acquisition centres, scanners, and annotation practices. A prototype-based few-shot stage (Section~\ref{subsec:fewshot}) adapts to a new dataset through support prototypes and FiLM conditioning. Three segmentation heads (Section~\ref{subsec:heads}) then produce the segmentation: a pixel-wise mixture density network (MDN) head, a matched deterministic (Standard) head, and a coarse-to-fine (C2F) MDN head. Finally, the uncertainty and explanation outputs (Section~\ref{subsec:xai}) are derived from the mixture and from Monte Carlo (MC) dropout. Fig.~\ref{fig:framework} gives an overview of the framework.

\definecolor{cQuery}{HTML}{2F80ED}%
\definecolor{cSupp}{HTML}{12A88A}%
\definecolor{cEnc}{HTML}{6C5CE7}%
\definecolor{cFilm}{HTML}{E84393}%
\definecolor{cProto}{HTML}{E59A00}%
\definecolor{cMatch}{HTML}{0097B2}%
\definecolor{cHead}{HTML}{F0643C}%
\definecolor{cDec}{HTML}{3867D6}%
\definecolor{cEdge}{HTML}{4B7BEC}%
\definecolor{cUnc}{HTML}{8E44AD}%
\definecolor{cSeg}{HTML}{20A35A}%
\definecolor{cAle}{HTML}{E67E22}%
\definecolor{cEpi}{HTML}{D63031}%
\definecolor{cLine}{HTML}{3B4252}%
\definecolor{cPanel}{HTML}{5A6B85}%
\begin{figure}[!htbp]
\centering
\resizebox{\textwidth}{!}{%
\begin{tikzpicture}[
    font=\footnotesize,
    >={Stealth[length=2.2mm,width=1.7mm]},
    blk/.style={
        draw=#1!80!black, line width=0.9pt, rounded corners=4pt,
        fill=#1, fill opacity=0.13, text opacity=1,
        align=center, inner xsep=3pt, inner ysep=4pt, text=black,
        text width=19mm, minimum height=11mm},
    conn/.style={->, draw=cLine, line width=0.85pt, rounded corners=3pt},
    line/.style={draw=cLine, line width=0.85pt, rounded corners=3pt},
    dot/.style={circle, fill=cLine, inner sep=0pt, minimum size=4.2pt},
    lbl/.style={font=\scriptsize, text=cLine, inner sep=1.5pt},
    panel/.style={draw=cPanel!40, line width=0.6pt, dashed, rounded corners=7pt,
                  fill=cPanel, fill opacity=0.04, inner sep=0pt},
    tag/.style={font=\scriptsize\bfseries, text=cPanel!90!black, anchor=north west},
]
\useasboundingbox (-1.22,-3.52) rectangle (18.32,3.62);

\begin{scope}[on background layer]
  \def\yt{3.55} \def\yb{-3.45}
  \node[panel, fit={(-1.15,\yb) (1.15,\yt)}]  (p0) {};
  \node[panel, fit={(1.55,\yb) (3.95,\yt)}]   (p1) {};
  \node[panel, fit={(4.40,\yb) (9.45,\yt)}]   (p2) {};
  \node[panel, fit={(9.62,\yb) (15.25,\yt)}]  (p3) {};
  \node[panel, fit={(15.62,\yb) (18.25,\yt)}] (p4) {};
\end{scope}
\node[tag] at ([xshift=3pt,yshift=-3pt]p0.north west) {Inputs};
\node[tag] at ([xshift=3pt,yshift=-3pt]p1.north west) {\textcircled{\tiny1} Encoder};
\node[tag] at ([xshift=3pt,yshift=-3pt]p2.north west) {\textcircled{\tiny2} Few-shot adaptation};
\node[tag] at ([xshift=3pt,yshift=-3pt]p3.north west) {\textcircled{\tiny3} Heads \& decoding};
\node[tag] at ([xshift=3pt,yshift=-3pt]p4.north west) {\textcircled{\tiny4} Outputs};

\node[blk=cQuery] (query) at (0, 1.75)
    {{\bfseries Query image}\\[-1pt]\scriptsize BUS scan};
\node[blk=cSupp]  (supp)  at (0,-1.75)
    {{\bfseries Support set}\\[-1pt]\scriptsize $N{=}5$ images\\[-2pt]\scriptsize + masks};

\node[blk=cEnc, minimum height=26mm, text width=20mm] (enc) at (2.75,0)
    {{\bfseries Shared}\\[-1pt]{\bfseries encoder}\\[3pt]
     \scriptsize 7 backbones\\[-1pt]
     \scriptsize SupCon + CORAL\\[4pt]
     \scriptsize $F_{64},\,F_{32},\,F_{16}$};

\node[blk=cFilm, text width=20mm] (film) at (5.75, 1.75)
    {{\bfseries FiLM}\\[-1pt]{\bfseries conditioning}\\[-1pt]
     \scriptsize scale $\gamma$, shift $\beta$};
\node[blk=cProto, text width=20mm] (proto) at (5.75,-1.75)
    {{\bfseries Prototype}\\[-1pt]{\bfseries extraction}\\[-1pt]
     \scriptsize masked pooling};
\node[blk=cMatch] (match) at (8.35, 0)
    {{\bfseries Prototype}\\[-1pt]{\bfseries matching}\\[-1pt]
     \scriptsize cosine sim.\\[-1pt]\scriptsize $s_f,\,s_b$};

\node[blk=cHead, minimum height=8.5mm, text width=16mm] (hstd) at (10.9, 1.05)
    {{\bfseries Standard}\\[-2pt]\tiny deterministic};
\node[blk=cHead, minimum height=8.5mm, text width=16mm] (hmdn) at (10.9, 0)
    {{\bfseries MDN}\\[-2pt]\tiny $M{=}4$ mixture};
\node[blk=cHead, minimum height=8.5mm, text width=16mm] (hc2f) at (10.9,-1.05)
    {{\bfseries C2F}\\[-2pt]\tiny coarse-to-fine};
\begin{scope}[on background layer]
  \node[draw=cHead!80!black, line width=0.7pt, densely dashed,
        rounded corners=5pt, fit=(hstd)(hmdn)(hc2f),
        inner xsep=1.6mm, inner ysep=1.8mm] (heads) {};
\end{scope}
\node[font=\scriptsize\itshape, text=cHead!75!black, anchor=south, inner sep=2pt]
      at (heads.north) {one of three heads};

\node[blk=cDec, text width=22mm] (dec) at (13.95, 1.75)
    {{\bfseries Skip decoder}\\[-1pt]\scriptsize uncertainty-aware};
\node[blk=cEdge, text width=15mm, minimum height=7mm, inner ysep=2pt,
      font=\scriptsize] (edge) at (14.35, 0.05)
    {\bfseries Edge branch};
\node[blk=cUnc, minimum height=13mm, text width=20mm] (unc) at (13.95,-1.80)
    {{\bfseries Uncertainty}\\[-1pt]{\bfseries estimation}\\[-1pt]
     \scriptsize mixture\\[-2pt]\scriptsize + MC dropout};

\node[blk=cSeg, text width=20mm] (seg) at (16.93, 1.75)
    {{\bfseries Segmentation}\\[-1pt]{\bfseries mask} $\hat{y}$};
\node[blk=cAle, text width=20mm] (ale) at (16.93,-0.75)
    {{\bfseries Aleatoric}\\[-1pt]{\bfseries map} $\mathcal{U}_a$\\[-2pt]\tiny\itshape MDN, C2F};
\node[blk=cEpi, text width=20mm] (epi) at (16.93,-2.75)
    {{\bfseries Epistemic}\\[-1pt]{\bfseries map} $\mathcal{U}_e$\\[-2pt]\tiny\itshape MDN, C2F};

\draw[conn] (query.east) -| (enc.north);

\coordinate (jS) at ($(supp.east)+(0.27,0)$);
\draw[line] (supp.east) -- (jS);
\draw[conn] (jS) -| (enc.south);
\node[lbl, anchor=south] at ($(jS)!0.45!(enc.south |- jS)+(0,1pt)$) {images};
\draw[conn, dashed] (jS) |- ($(proto.south)+(0,-0.75)$) -- (proto.south);
\node[lbl, anchor=south] at ($(jS |- proto.south)+(1.6,-0.72)$) {masks};
\node[dot] at (jS) {};

\coordinate (jE) at (4.15, 0);
\coordinate (yBus) at (0, 2.90);
\draw[line] (enc.east) -- (jE);
\draw[conn] (jE) |- (film.west);
\draw[conn] (jE) |- (proto.west);
\draw[conn] (jE |- film.west) -- (jE |- yBus) -| (dec.north);
\node[lbl, anchor=west] at ($(jE)!0.5!(jE |- film.west)+(1pt,0)$)  {$F_q$};
\node[lbl, anchor=west] at ($(jE)!0.5!(jE |- proto.west)+(1pt,0)$) {$F^{s}_{16}$};
\node[lbl, anchor=north] at ($(jE |- yBus)!0.55!(dec.north |- yBus)+(0,-1pt)$)
      {multi-scale skip features $F_{64},\,F_{32}$};
\node[dot] at (jE) {};
\node[dot] at (jE |- film.west) {};

\coordinate (jP) at (proto.north |- match.west);
\draw[line] (proto.north) -- (jP);
\draw[conn] (jP) -- (film.south);
\draw[conn] (jP) -- (match.west);
\node[lbl, anchor=west] at ($(jP)!0.5!(film.south)+(1pt,0)$) {$\bar{p}_f,\,p_b$};
\node[lbl, anchor=south] at ($(jP)!0.5!(match.west)+(0,1pt)$) {$\hat{p}_k,\,p_b$};
\node[lbl, anchor=north west, font=\tiny] at ($(jP)+(1pt,-1pt)$)
      {$J{\le}J_{\max}{=}3$};
\node[dot] at (jP) {};

\draw[conn] (film.east) -| (match.north);
\node[lbl, anchor=south] at ($(film.east)!0.5!(match.north |- film.east)+(0,1pt)$) {$\tilde{F}_q$};

\draw[conn] (match.east) -- (heads.west);

\coordinate (jH) at ($(heads.east)+(0.38,0)$);
\draw[line] (heads.east) -- (jH);
\draw[conn] (jH) |- (dec.west);
\draw[conn, dashed] (jH) |- (unc.west);
\node[lbl, anchor=west, align=left] at ($(jH)+(1pt,-0.62)$)
      {$\pi,\mu,\sigma$\\[-2pt]{\tiny\itshape MDN, C2F}};
\node[dot] at (jH) {};

\draw[conn] (edge.north) -- (edge.north |- dec.south);
\node[lbl, anchor=east] at ($(edge.north)!0.5!(edge.north |- dec.south)+(-1pt,0)$) {edge features};

\draw[conn] (dec.east) -- (seg.west);

\coordinate (jU) at (15.42, 0 |- unc.east);
\draw[line] (unc.east) -- (jU);
\draw[conn] (jU) |- (ale.west);
\draw[conn] (jU) |- (epi.west);
\node[dot] at (jU) {};

\end{tikzpicture}%
}
\caption{Overview of the proposed framework. A shared encoder, trained with
supervised contrastive learning and CORAL alignment, extracts multi-scale
features from the query and the $N$ support images. Support masks yield
foreground prototypes $\hat{p}_k$ and a background prototype $p_b$, which
condition the query features through FiLM and are matched to them by cosine
similarity. The resulting evidence is decoded by one of three matched heads
(Standard, MDN, or C2F) and an uncertainty-aware skip decoder that also
receives learned edge features. For the probabilistic heads (MDN and C2F),
the mixture parameters and MC dropout give the aleatoric map
$\mathcal{U}_a$ and the epistemic map $\mathcal{U}_e$.}
\label{fig:framework}
\end{figure}
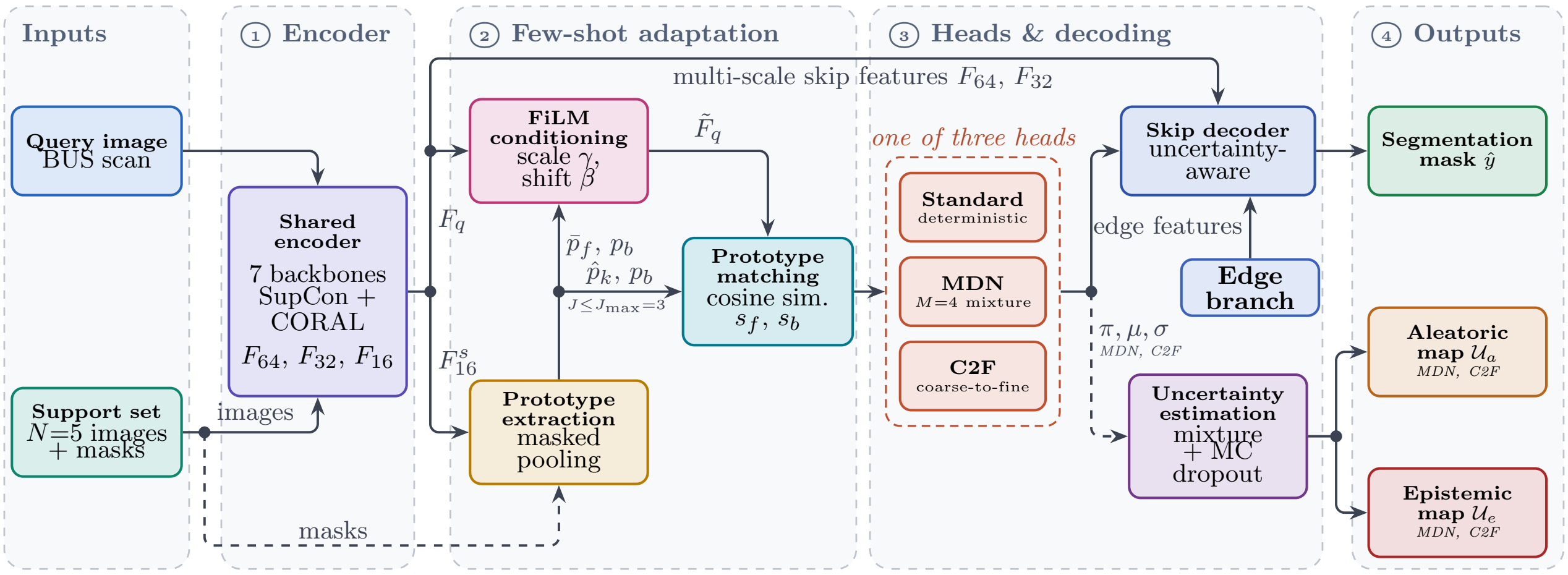

\subsection{Dataset-Agnostic Representation Learning}
\label{subsec:repr-learning}

\subsubsection{Backbones}

Seven encoders pretrained by ImageNet-1K were compared: MaxViT-Tiny \cite{tu2022maxvit}, ConvNeXt-Tiny \cite{liu2022convnext}, Swin Transformer-Tiny (Swin-T) \cite{liu2021swin}, Swin Transformer V2-Tiny (Swin-V2-T) \cite{liu2022swinv2}, EfficientNet-B0 \cite{tan2019efficientnet}, ResNet-34, and ResNet-18 \cite{he2016resnet}. Since BUS images are single-channel, the pretrained RGB patch-embedding weights are summed over the colour dimension:
\begin{equation}
\tilde{\mathbf{W}}=\sum_{c=1}^{3}\mathbf{W}^{(c)}\in\mathbb{R}^{C_{\mathrm{out}}\times1\times s\times s},
\label{eq:patch}
\end{equation}
where $\mathbf{W}^{(c)}$ is the pretrained weight for colour channel $c$, $C_{\mathrm{out}}$ is the number of output channels, and $s\times s$ is the embedding kernel size. Three hierarchical feature maps $\mathbf{F}_{k}\in\mathbb{R}^{B\times C_{k}\times k\times k}$ with $k\in\{64,32,16\}$ are retained for $256\times256$ inputs ($k\in\{56,28,14\}$ for the $224\times224$ inputs used with MaxViT-Tiny), where $B$ is the batch size and $C_{k}$ is the stage-wise channel width. A two-layer convolutional block, global average pooling, and a linear projection map $\mathbf{F}_{16}$ to a $d=256$ dimensional embedding $\mathbf{z}$.

\subsubsection{Supervised Contrastive Learning and Correlation Alignment}

To promote class-conditional compactness across source datasets, we use crop-aware supervised contrastive (SupCon) learning \cite{khosla2020supcon}. For the $2B$ augmented embeddings $\mathbf{z}_i$,
\begin{equation}
\mathcal{L}_{c}= -\frac{1}{2B}\sum_{i=1}^{2B}\frac{1}{|\mathcal{P}(i)|}\sum_{p\in\mathcal{P}(i)} \log\frac{\exp(\mathbf{z}_i^\top\mathbf{z}_p/\tau)}{\sum_{a\neq i}\exp(\mathbf{z}_i^\top\mathbf{z}_a/\tau)},
\label{eq:supcon}
\end{equation}
where $\mathcal{P}(i)$ is the set of embeddings sharing the crop-aware semantic label of $i$ and $\tau$ is the temperature, set empirically to $0.1$. The label is derived from tumour occupancy within the crop, so the masked background crops cannot create artificial positives. Second-order alignment across source datasets uses CORAL \cite{sun2016coral}:
\begin{equation}
\mathcal{L}_{a}=\frac{1}{d\,|\mathcal{Q}|}\sum_{(i,j)\in\mathcal{Q}}\left\|\boldsymbol{\Sigma}_i-\boldsymbol{\Sigma}_j\right\|_F^2,
\label{eq:coral}
\end{equation}
where $\mathcal{Q}$ is the set of source-dataset pairs that both have at least two samples in the mini-batch, and $\boldsymbol{\Sigma}_i\in\mathbb{R}^{d\times d}$ is the covariance of the $n_i$ unnormalized embeddings of dataset $i$ in that mini-batch. The representation objective is
\begin{equation}
\mathcal{L}_{r}=\mathcal{L}_{c}+\lambda_{a}\mathcal{L}_{a},
\label{eq:repr}
\end{equation}
where the alignment weight $\lambda_{\mathrm{a}}=4\times10^{4}$ was selected empirically, because the CORAL term is numerically much smaller than the contrastive term.

\subsection{Prototype-Based Few-Shot Segmentation}
\label{subsec:fewshot}

Throughout this paper, $(u,v)$ denotes the coordinates of a pixel (or feature-map location), and all pixel-wise quantities are indexed by $(u,v)$. Each episode contains $N$ support image--mask pairs and one query, with $N\sim\mathcal{U}\{1,\ldots,10\}$ in training, $N\sim\mathcal{U}\{1,\ldots,5\}$ in validation, and $N=5$ at test time. Connected-component analysis is applied to every support mask to preserve lesion topology. For each component $k$ with an area above 10 pixels, the prototype is the masked mean of $\mathbf{F}_{16}$ over its region $\Omega_k$, followed by normalization:
\begin{subequations}
\label{eq:proto}
\begin{align}
p_k &=\frac{1}{|\Omega_k|}\sum_{(u,v)\in\Omega_k}\mathbf{F}_{16}(u,v),\label{eq:proto-mean}\\
\hat{p}_k &=\frac{p_k}{\|p_k\|_2}.\label{eq:proto-norm}
\end{align}
\end{subequations}
where $\mathbf{F}_{16}(u,v)\in\mathbb{R}^{C_{16}}$ is the feature vector at location $(u,v)$, $\Omega_k$ is the set of locations in component $k$, $p_k\in\mathbb{R}^{C_{16}}$ is the prototype vector of component $k$, $\|\cdot\|_2$ is the Euclidean ($\ell_2$) norm of a vector, and $\hat{p}_k\in\mathbb{R}^{C_{16}}$ is the resulting unit-length prototype; $(u,v)$ is a spatial coordinate.
The components are sorted by area and truncated to at most $J_{\max}=3$, which bounds the computational cost but ignores very small satellite lesions. Because a support set may contain fewer than three components, we write $J\le J_{\max}$ for the number of foreground prototypes actually available in the episode. The background prototype $p_{b}$ is the normalized mean of $\mathbf{F}_{16}$ over all non-foreground locations. Because each foreground prototype derives from one support component, the matching score of a query region can be attributed to a specific support sub-cluster.

The averaged foreground prototype $\bar{p}_{f}=\frac{1}{J}\sum_{k=1}^{J}\hat{p}_k$ and the background prototype drive a FiLM generator:
\begin{subequations}
\label{eq:film}
\begin{align}
[\boldsymbol{\gamma}\,\Vert\,\boldsymbol{\beta}] &=\mathit{MLP}\left([\bar{p}_{f}\Vert p_{b}]\right)\in\mathbb{R}^{2C_{16}},\label{eq:film-mlp}\\
\tilde{\mathbf{F}}_q &=\mathbf{F}_q\odot(1+\boldsymbol{\gamma})+\boldsymbol{\beta}.\label{eq:film-mod}
\end{align}
\end{subequations}
where $\mathit{MLP}$ is a multi-layer perceptron, $\boldsymbol{\gamma}\in\mathbb{R}^{C_{16}}$ and $\boldsymbol{\beta}\in\mathbb{R}^{C_{16}}$ are the channel-wise scale and shift (bias) vectors, obtained by splitting the $2C_{16}$-dimensional output of the $\mathit{MLP}$ into two halves, $\mathbf{F}_q\in\mathbb{R}^{C_{16}\times h\times w}$ is the query feature map, $\Vert$ denotes concatenation, and $\odot$ is channel-wise multiplication, in which $\boldsymbol{\gamma}$ and $\boldsymbol{\beta}$ are broadcast over the spatial dimensions $h\times w$, so that $\tilde{\mathbf{F}}_q\in\mathbb{R}^{C_{16}\times h\times w}$. Cosine similarity then gives foreground and background scores:
\begin{subequations}
\label{eq:sim}
\begin{align}
s_{f}(u,v) &=\max_{k=1,\ldots,J}\left\langle\hat{\mathbf{F}}_q(u,v),\hat{p}_k\right\rangle,\label{eq:sim-f}\\
s_{b}(u,v) &=\left\langle\hat{\mathbf{F}}_q(u,v),p_{b}\right\rangle,\label{eq:sim-b}
\end{align}
\end{subequations}
where $J$ is the number of foreground prototypes defined above, and $\hat{\mathbf{F}}_q$ denotes the $\ell_2$-normalized modulated query features. The two-channel scores are scaled by a learned temperature and form the deterministic coarse evidence consumed by the heads.

\subsection{Segmentation Heads}
\label{subsec:heads}

\subsubsection{Pixel-Wise Mixture Density Network Head}

Following Bishop \cite{bishop1994mixture}, the MDN head first maps the enriched features $\mathbf{X}\in\mathbb{R}^{B\times C_{\mathrm{in}}\times h\times w}$ to $\mathbf{G}\in\mathbb{R}^{B\times256\times h\times w}$ through a $5\times5$ convolution followed by a $3\times3$ convolution with a dilation rate of 2. Three parallel $1\times1$ convolutions then parameterize, at each location $(u,v)$, a Gaussian mixture with $M=4$ components for each of the $C=2$ classes:
\begin{subequations}
\label{eq:mdn-params}
\begin{align}
\boldsymbol{\mu} &=\mathrm{Sigmoid}(\mathbf{W}_{\mu}*\mathbf{G})\in[0,1],\label{eq:mdn-mu}\\
\boldsymbol{\sigma} &=\mathrm{Softplus}(\mathbf{W}_{\sigma}*\mathbf{G})+\epsilon,\label{eq:mdn-sigma}\\
\boldsymbol{\pi} &=\mathrm{Softmax}_{M}(\mathbf{W}_{\pi}*\mathbf{G}),\label{eq:mdn-pi}
\end{align}
\end{subequations}
where $*$ is convolution operation, $\mathbf{W}_{\mu}$, $\mathbf{W}_{\sigma}$, and $\mathbf{W}_{\pi}$ are the $1\times1$ convolution weights, and $\epsilon$ is a small positive constant. With $\mathcal{S}$ denoting the support set, the predictive density and expected segmentation probability at pixel $(u,v)$ are
\begin{subequations}
\label{eq:mdn-density}
\begin{align}
P\big(y(u,v)\mid\mathbf{x}(u,v),\mathcal{S}\big) &=\sum_{m=1}^{M}\pi_{m}(u,v)\times\mathcal{N}\big(y(u,v);\mu_{m}(u,v),\sigma_{m}^{2}(u,v)\big),\label{eq:mdn-p}\\
\hat{y}(u,v) &=\sum_{m=1}^{M}\pi_{m}(u,v)\,\mu_{m}(u,v),\label{eq:mdn-yhat}
\end{align}
\end{subequations}
where $\mathbf{x}(u,v)$ and $y(u,v)$ are the input features and the label of pixel $(u,v)$, $m$ indexes the Gaussian mixture components, and $\mathcal{N}(y;\mu_m,\sigma_m^{2})$ denotes the Gaussian density of $y$ with mean $\mu_m$ and variance $\sigma_m^{2}$, the semicolon separating the variable from the parameters. Label smoothing, $\tilde{y}=y(1-\eta)+\eta/C$ with $\eta=0.05$ set empirically, prevents components from collapsing onto overly sharp distributions. The negative log-likelihood is computed with log-sum-exp stabilization:
\begin{equation}
\mathcal{L}_{n}=-\frac{1}{BCHW}\sum_{b,c,u,v}\log\sum_{m=1}^{M}\pi_m(u,v)
\times\exp\!\Big[-\tfrac{(\tilde y(u,v)-\mu_m(u,v))^2}{2\sigma_m^2(u,v)}
-\tfrac{1}{2}\log(2\pi\sigma_m^2(u,v))\Big],
\label{eq:mdn-nll}
\end{equation}
where $B$ is the batch size, $C$ is the number of classes, and $H\times W$ is the input size. The number of components was set empirically to $M=4$. Ultrasound images carry heterogeneous information (speckle, shadowing, and varied lesion textures), and four components were enough to represent it while the network remained easy to train. When $M$ was increased to 8 or more in preliminary experiments, only one or two components received non-negligible mixture weights and the others stayed inactive, so the extra components added parameters without adding usable modes.

\subsubsection{Standard and Coarse-to-Fine Heads}

The Standard head replaces the MDN parameterization with the same $5\times5$ and dilated $3\times3$ layers followed by a $1\times1$ two-class projection. FiLM conditioning, prototype matching, the edge branch, the skip decoder, and all optimization settings are unchanged, so any difference isolates the contribution of probabilistic modelling.

The C2F head couples a deterministic coarse locator with the probabilistic refiner. The coarse pathway produces logits $\mathbf{V}_{\mathrm{c}}$ through convolutional layers with MC dropout (rate $0.15$). A $1\times1$ prior expansion maps these two channels to 16 and concatenates them with the FiLM-modulated query features $\tilde{\mathbf{F}}_q$. The MDN expected probability becomes a zero-centered residual shift $\Delta=2(\sum_{m}\pi_m\mu_m-\tfrac12)$, and a prototype cross-attention block computes dense correlations between the query features and the support prototypes:
\begin{subequations}
\label{eq:attn}
\begin{align}
\mathbf{Q} &=\mathrm{Conv}_{1\times1}(\tilde{\mathbf{F}}_q),\label{eq:attn-q}\\
\mathbf{K} &=\mathbf{W}_{K}\left[p_{b}\Vert\hat{p}_1\Vert\cdots\Vert\hat{p}_J\right],\label{eq:attn-k}\\
\mathbf{A} &=\mathrm{Softmax}\!\left(\frac{\mathbf{K}\mathbf{Q}^{\top}}{\sqrt{d_{K}}}\right)\in\mathbb{R}^{B\times(J+1)\times hw},\label{eq:attn-a}
\end{align}
\end{subequations}
where $\mathbf{W}_{\mathrm{K}}$ is a learned key projection and $d_{\mathrm{K}}$ is the key dimension. Let $\mathbf{V}_{p}$ denote the logits derived from $\mathbf{A}$. The fused coarse-scale logits are
\begin{equation}
\mathbf{V}=\left(\mathrm{sg}[\mathbf{V}_{c}]+\Delta+w_{p}\mathbf{V}_{p}\right)\kappa,
\label{eq:combined}
\end{equation}
where $\mathrm{sg}[\cdot]$ is the stop-gradient operator, which passes its argument forward unchanged but blocks back-propagation through it, so the coarse logits act as a fixed reference for the refinement terms. The scalars $w_{\mathrm{p}}$ and $\kappa$ are positive, learned in log-space, and respectively weight the prototype-attention logits and scale (sharpen) the fused logits. The MDN-derived uncertainty map $\mathbf{U}_{16}=\mathrm{mean}_{m}(\boldsymbol{\sigma})$ is bilinearly upsampled to the $\mathbf{F}_{32}$ and $\mathbf{F}_{64}$ resolutions and fed to an uncertainty-aware skip decoder together with multi-scale encoder features and learned edge features.

\subsubsection{Composite Loss}

The training objective combines the final segmentation loss, the MDN likelihood, and auxiliary coarse supervision:
\begin{equation}
\mathcal{L}_{tot}=\mathcal{L}_{s}+\lambda_{n}\mathcal{L}_{n}+\lambda_{k}\mathcal{L}_{k},
\label{eq:total}
\end{equation}
\begin{equation}
\mathcal{L}_{s} = \lambda_1\mathcal{L}_{X}+\lambda_2\mathcal{L}_{D}+\lambda_3\mathcal{L}_{T}
+\lambda_4\mathcal{L}_{B}+\lambda_5\mathcal{L}_{E},
\label{eq:seg}
\end{equation}
\begin{equation}
\mathcal{L}_{k}=\mathcal{L}_{X}^{(0)}+\mathcal{L}_{D'}^{(0)},
\label{eq:aux}
\end{equation}
where $\mathcal{L}_{\mathrm{X}}$, $\mathcal{L}_{\mathrm{D}}$, $\mathcal{L}_{\mathrm{T}}$, $\mathcal{L}_{\mathrm{B}}$, $\mathcal{L}_{\mathrm{E}}$, and $\mathcal{L}_{\mathrm{D}'}$ are defined below, and the superscript $(0)$ marks losses computed on the coarse logits.

The terms are defined as follows, where $q_c(u,v)$ and $g_c(u,v)$ are the predicted probability and the reference label of class $c$ at pixel $(u,v)$, and $\mathrm{TP}$, $\mathrm{FP}$, and $\mathrm{FN}$ are the soft true-positive, false-positive, and false-negative counts of the foreground class.

\textit{Cross-entropy:}
\begin{equation}
\mathcal{L}_{X}=-\frac{1}{HW}\sum_{u,v}\sum_{c}g_c(u,v)\log q_c(u,v).
\end{equation}

\textit{Class-balanced Dice:}
\begin{equation}
\mathcal{L}_{D}=1-\sum_{c}w_c\,\frac{2\sum_{u,v}q_c g_c+\epsilon}{\sum_{u,v}q_c+\sum_{u,v}g_c+\epsilon},
\end{equation}
where $w_c\propto 1/f_c$ is the normalized inverse pixel frequency $f_c$ of class $c$ \cite{golnari2026adaptive}. The \textit{standard Dice} loss $\mathcal{L}_{\mathrm{D}'}$ is the same expression with $w_c=1$ for the foreground class only.

\textit{Tversky loss} \cite{salehi2017tversky} is an asymmetric, region-based loss used in image segmentation, particularly for medical images. It generalizes the Dice loss (recovered for $\varphi_{+}=\varphi_{-}=0.5$) by allowing separate weighting of false positives and false negatives:
\begin{equation}
\mathcal{L}_{T}=1-\frac{\mathrm{TP}}{\mathrm{TP}+(\varphi_{+}\,\mathrm{FP})+(\varphi_{-}\,\mathrm{FN})}.
\end{equation}
We use $\varphi_{+}=0.3$ and $\varphi_{-}=0.7$, which favours sensitivity at the expense of more false positives.

\textit{Boundary-weighted loss} is the pixel-wise binary cross-entropy multiplied by a weight map $\omega(u,v)$ that is largest in a morphological band around the mask contour:
\begin{equation}
\mathcal{L}_{B}=-\frac{1}{HW}\sum_{u,v}\omega(u,v)\,\big[g\log q+(1-g)\log(1-q)\big].
\end{equation}
\textit{Edge loss} $\mathcal{L}_{\mathrm{E}}$ is the binary cross-entropy between the output of the edge branch and the contour of the reference mask.

\noindent The weights $\lambda_1=0.2$, $\lambda_2=0.5$, $\lambda_3=1$, $\lambda_4=0.5$, $\lambda_5=0.3$, $\lambda_{\mathrm{n}}=0.2$, and $\lambda_{\mathrm{k}}=0.5$ were selected empirically.

\subsection{Uncertainty and Explanation Outputs}
\label{subsec:xai}

\subsubsection{Aleatoric and Epistemic Uncertainty}

Aleatoric uncertainty is the expected conditional variance of the Gaussian mixture,
\begin{equation}
\mathcal{U}_{a}(u,v)=\sum_{m=1}^{M}\pi_{m}(u,v)\,\sigma_{m}^{2}(u,v),
\label{eq:aleatoric}
\end{equation}
where $M$ is the number of Gaussian components of the mixture, and the quantity captures ambiguity intrinsic to the observed image evidence. Both mixture quantities are computed at the coarse feature resolution, averaged over the $C$ classes, and bilinearly upsampled to the input size. The spread of the mixture means gives a first epistemic uncertainty level,
\begin{subequations}
\label{eq:epi-mix}
\begin{align}
\mathcal{U}_{m}(u,v)&=\sum_{m=1}^{M}\pi_{m}(u,v)\left(\mu_{m}(u,v)-\bar{\mu}(u,v)\right)^2,\label{eq:epi-mix-var}\\
\bar{\mu}(u,v)&=\sum_{m=1}^{M}\pi_{m}(u,v)\,\mu_{m}(u,v).\label{eq:epi-mix-mean}
\end{align}
\end{subequations}
A second uncertainty level follows Gal and Ghahramani \cite{gal2016dropout}: $T=50$ stochastic forward passes are run with dropout active and batch normalization in evaluation mode. The mutual information:
\begin{equation}
\mathcal{U}_{I}(u,v) = \mathcal{H}\!\left[\frac{1}{T}\sum_{t=1}^{T}P\big(y(u,v)\mid\mathbf{x}(u,v),\boldsymbol{\omega}_t\big)\right]
-\frac{1}{T}\sum_{t=1}^{T}\mathcal{H}\!\left[P\big(y(u,v)\mid\mathbf{x}(u,v),\boldsymbol{\omega}_t\big)\right],
\label{eq:epi-mc}
\end{equation}

where $\boldsymbol{\omega}_t$ are the network weights of pass $t$ and $\mathcal{H}$ is Shannon entropy. Negative values caused by finite-sample effects are clamped to zero. The epistemic measure averages the two uncertainty levels:
\begin{equation}
\mathcal{U}_{e}=0.5\,\mathcal{U}_{m}+0.5\,\mathcal{U}_{I}.
\label{eq:epi}
\end{equation}

\subsubsection{Explanation Outputs}

Each prediction is accompanied by a predicted and a reference contour, the epistemic map $\mathcal{U}_{\mathrm{e}}$, the aleatoric map $\mathcal{U}_{\mathrm{a}}$, and a prototype attention map derived from Eq.~\eqref{eq:attn}. The quantitative analysis targets the epistemic uncertainty level and the confidence derived from it (Section~\ref{sec:uncertainty-eval}); the aleatoric and attention maps support qualitative inspection (Section~\ref{sec:res-xai}).

\section{Datasets and Evaluation Protocol}
\label{sec:experimental}

\subsection{Datasets}
\label{subsec:datasets}

We used the seven multi-center BUS datasets in Table~\ref{tab:datasets}, chosen to span scanner characteristics, patient populations, lesion morphology, and annotation practice. $D_1$ and $D_5$ include normal (lesion-free) BUS images, whereas the other datasets are lesion-focused collections, which changes the class prior seen during source training.

\begin{table}[!htbp]
\centering
\caption{Summary of the multi-center breast ultrasound datasets.}
\footnotesize
\setlength{\tabcolsep}{4pt}%
\begin{tabular}{@{}cccccl@{}}
\toprule
\textbf{ID} & \textbf{Dataset} & \textbf{\#Images} & \textbf{\#Subjects} & \textbf{Class breakdown} & \textbf{Origin / type} \\
\midrule
$D_1$ & BUSI & 780 & 600 & 133 Normal, 437 Benign, 210 Malignant & Public benchmark \\
$D_2$ & BUS Synthetic & 500 & -- & -- & Synthetic dataset \\
$D_3$ & BUET BUSD & 260 & 223 & 190 Benign, 70 Malignant & Bangladesh \\
$D_4$ & QAMEBI & 232 & Unstated & 109 Benign, 123 Malignant & Tehran, Iran \\
$D_5$ & BUS-UCLM & 683 & 38 & 419 Normal, 174 Benign, 90 Malignant & UCLM, Spain \\
$D_6$ & UDIAT & 163 & 163 & 110 Benign, 53 Malignant & Standard benchmark \\
$D_7$ & BUS-BRA & 1,875 & 1,064 & 722 Benign, 342 Malignant (per-subject) & Brazil \\
\bottomrule
\end{tabular}
\label{tab:datasets}
\end{table}

\subsection{Strict Dataset-Level Hold-Out Evaluation}
\label{subsec:lodo}

We used a 7-fold cyclic LODO protocol, where a dataset is one of the seven datasets in Table 1. In each fold, six datasets served as training sources and one was withheld as the unseen target. During source-dataset training and model selection, target-dataset images and labels were excluded from representation learning, decoder optimization, and checkpoint selection (model selection used a random image-level validation split of the six source datasets). At evaluation, a labeled few-shot support set drawn from the held-out target dataset was used only to construct task-specific prototypes and condition the network, without gradient-based updates or target-dataset fine-tuning. The full factorial design comprised 7 backbones $\times$ 3 heads $\times$ 7 target datasets $=147$ configurations. The hold-out is therefore enforced at the dataset level, while allowing the explicitly defined few-shot support conditioning at test time.

\subsection{Implementation Details}
\label{subsec:implementation}

Principal settings are listed in Table~\ref{tab:implementation}. The images were converted to grayscale, resized to $256\times256$ ($224\times224$ for MaxViT-Tiny), enhanced with contrast-limited adaptive histogram equalization (CLAHE; clip limit 2.0, $8\times8$ grid), normalized to $[0,1]$, and linearly mapped to $[-1,1]$. Episodic augmentation comprised random resized cropping (scale $0.7$--$1.0$), horizontal flipping, and rotations by $90^\circ$, $180^\circ$, or $270^\circ$, applied to masks with nearest-neighbour interpolation.

\begin{table}[!htbp]
\centering
\caption{Implementation and hyperparameter configuration.}
\footnotesize
\setlength{\tabcolsep}{4pt}%
\begin{tabular}{@{}lp{4.6cm}@{}}
\toprule
\textbf{Parameter} & \textbf{Value / configuration} \\
\midrule
Backbones & Seven (Section~\ref{subsec:repr-learning}) \\
Embedding dimension & 256 \\
MDN components ($M$) & 4 \\
Few-shot shots ($N$) & Train: $N\sim\mathcal{U}\{1,\dots,10\}$; Val: $N\sim\mathcal{U}\{1,\dots,5\}$; Test: $N=5$ \\
Episodes per epoch & 200 train, 100 validation \\
Optimizer & Adam \\
Learning rates & Head: $10^{-4}$, Encoder: $10^{-5}$ \\
Weight decay & $10^{-4}$ \\
Scheduler & Linear warmup (5 epochs) + cosine annealing \\
Gradient clipping & Maximum norm 1.0 \\
Phase-1 batch size & 128 \\
Early stopping & 30--40 epochs patience \\
\bottomrule
\end{tabular}
\label{tab:implementation}
\end{table}

\subsection{Segmentation Metrics}
\label{subsec:metrics}

Let TP, FP, and FN be the numbers of true-positive, false-positive, and false-negative pixels. Dice and IoU are defined as:
\begin{subequations}
\label{eq:dice}
\begin{align}
\mathrm{Dice} &=\frac{2\,\mathrm{TP}}{2\,\mathrm{TP}+\mathrm{FP}+\mathrm{FN}},\label{eq:dice-d}\\
\mathrm{IoU} &=\frac{\mathrm{TP}}{\mathrm{TP}+\mathrm{FP}+\mathrm{FN}}.\label{eq:dice-i}
\end{align}
\end{subequations}
Both were computed per query episode and averaged over the 100 test episodes of each target dataset. The backbone-averaged row of the paired tests uses the per-episode mean over the seven backbones.

\subsection{Uncertainty Evaluation}
\label{sec:uncertainty-eval}

For uncertainty analyses we used the C2F model, which provides the epistemic uncertainty level $\mathcal{U}_{\mathrm{e}}$ for each backbone and target dataset. We used the first 50 episodes of a separately generated five-shot episode set in which the queries alternate between lesion and lesion-free images where a dataset contains both, with pixels pooled over these episodes; pooled-pixel values (e.g., Dice 0.785 without rejection) are therefore not comparable with the episode-level Dice of Section~\ref{subsec:metrics}. Two pixel-wise confidence scores were compared: the probability of the predicted class, and one minus the epistemic uncertainty min--max-normalized over the pooled pixels of each backbone--dataset configuration. The latter is a rescaled uncertainty rather than a probability, and its min--max normalization depends on the evaluated pixel set. The calibration is therefore assessed primarily with the predicted-class probability, and the ECE of the rescaled epistemic score is reported as a descriptive analysis, not as a calibration measure. We denote the confidence level of pixel $(u,v)$ by $\xi(u,v)$.

\paragraph{Calibration} Calibration is quantified by the expected calibration error (ECE) over $R=15$ equal-width confidence bins $\mathcal{B}_r$ covering the evaluated pixel set $\mathcal{I}$, where $\mathcal{I}$ is the set of evaluated pixel coordinates $(u,v)$,
\begin{equation}
\mathrm{ECE}=\sum_{r=1}^{R}\frac{|\mathcal{B}_r|}{|\mathcal{I}|}\left|A_r-\bar{\xi}_r\right|,
\label{eq:ece}
\end{equation}
where $\mathcal{B}_r=\{(u,v)\in\mathcal{I}:\ \xi(u,v)\in\big(\tfrac{r-1}{R},\tfrac{r}{R}\big]\}$ is the set of pixel coordinates whose confidence $\xi(u,v)$ falls in bin $r$, and $|\cdot|$ denotes the number of elements of a set for $|\mathcal{B}_r|$ and $|\mathcal{I}|$ and the absolute value for $|A_r-\bar{\xi}_r|$.
The accuracy of bin $r$ is
$A_r=\frac{1}{|\mathcal{B}_r|}\sum_{(u,v)\in\mathcal{B}_r}\mathbb{1}\big[\hat{c}(u,v)=c(u,v)\big]$,
the fraction of correctly classified pixels in the bin, where $\hat{c}(u,v)$ and $c(u,v)$ are the predicted and reference class of pixel $(u,v)$ and $\mathbb{1}[\cdot]$ is the indicator function; the mean confidence is
$\bar{\xi}_r=\frac{1}{|\mathcal{B}_r|}\sum_{(u,v)\in\mathcal{B}_r}\xi(u,v)$. ECE was computed over all pixels, lesion pixels, and background pixels, because the large background class can mask poor lesion calibration. To assess whether the uncertainty identifies pixels with poorer lesion--background separation, pixels were divided into terciles (33rd and 67th percentiles) of epistemic uncertainty, and the pixel-level receiver operating characteristic area under the curve (AUC) of the predicted lesion probability was computed within each stratum.

\paragraph{Selective prediction} For a rejection fraction (deferral budget) $\varrho\in\{k/38:k=0,\ldots,19\}$, the $\varrho|\mathcal{I}|$ most uncertain pixels were discarded, ranked either by $\mathcal{U}_{\mathrm{e}}$ or by $1-\xi(u,v)$, where $\xi(u,v)$ is here the predicted-class probability. On the retained pixels, we computed Dice using the corresponding retained subsets of both the predicted and reference masks, together with the pixel error rate and lesion coverage (the fraction of reference lesion pixels retained). The error rate is the retained-pixel risk,
\begin{equation}
\mathcal{R}(\theta)=\frac{\sum_{(u,v):\,q(u,v)\leq\theta}\ell(u,v)}{\left|\{(u,v):\,q(u,v)\leq\theta\}\right|}
\label{eq:risk}
\end{equation}
where $q(u,v)$ is the ranking score of pixel $(u,v)$, $\theta$ is the threshold that retains a fraction $1-\varrho$ of pixels, and $\ell(u,v)\in\{0,1\}$ indicates a misclassified pixel. Retained-pixel Dice is pooled over pixels and therefore differs from the episode-level Dice of Section~\ref{subsec:metrics}.

\subsection{Complementary XAI and Uncertainty Audit}
\label{sec:xai-audit}

To test whether the conclusions transfer beyond the episode sets above, an independent audit was run on episodes that were identical for the three heads, covering all seven backbones and all seven held-out target datasets (147 configurations). For each target dataset, up to 100 five-shot episodes were drawn with a fixed seed (42). Segmentation was assessed on lesion queries only (Dice, the 95th-percentile Hausdorff distance HD95, and the average symmetric surface distance ASSD, both in pixels at the evaluated resolution, 224 pixels for MaxViT-Tiny and 256 pixels for the other backbones, so pixel distances are compared across heads within a backbone but not across backbones). Pixel-wise error detection was performed by the AUROC with which an uncertainty level ranks misclassified pixels above correct ones, over all pixels and separately within a band of 3 pixels around the reference contour (edge) and outside it (non-edge). The uncertainty measures evaluated were $\mathcal{U}_{\mathrm{e}}$, its two components $\mathcal{U}_{\mathrm{m}}$ and $\mathcal{U}_{\mathrm{I}}$, $\mathcal{U}_{\mathrm{a}}$, MC predictive entropy, and two baselines available to every head: softmax entropy and the distance to the predicted contour. At the image level, the mean uncertainty of a query was related to $1-$Dice by the Spearman correlation (pooled after $z$-scoring within each dataset), was used to detect false-positive predictions on lesion-free queries (only $D_1$ and $D_5$ contain them), and was used for image-level deferral, in which the most uncertain fraction of query images is withheld and the Dice of the retained images is compared with random and oracle (worst-first) deferral. The deferral budget is the fraction of query images that is withheld for review; we report the Dice gain at a 20\% budget and its fraction of the oracle gain. This image-level deferral differs from the pixel-level deferral of Section~\ref{sec:uncertainty-eval}. Finally, a deletion test probed the prototype attention map of the C2F model: for up to 30 lesion queries per dataset, pixels were replaced by the image mean in order of decreasing attention (top), increasing attention (bottom), or at random, up to 30\% of the image, and the area under the normalized mean lesion probability of the predicted lesion region was recorded. If the attention were faithful, top deletion should lower this area more than random deletion. The intervals are 95\% percentile-bootstrap intervals that resample query images (image-level clusters, 2000 resamples), and paired comparisons used Wilcoxon signed-rank tests with Benjamini--Hochberg correction.

\subsection{Statistical Analysis}
\label{sec:stats}

Per-dataset confidence intervals are percentile bootstrap intervals of the mean over episodes. Head comparisons (MDN vs.\ Standard, C2F vs.\ MDN) were paired at the episode level and tested for each backbone--dataset pair with the Wilcoxon signed-rank test. Effect sizes were the rank-biserial correlation and Cohen's $d_z$, with 95\% confidence intervals for mean differences. The $p$-values were corrected for multiple comparisons with the Benjamini--Hochberg (BH) false discovery rate procedure, and the result was called significant when the adjusted $p<0.05$. The head effects over the 49 backbone--dataset blocks were tested with the Friedman test, and block-level mean differences were summarized with percentile bootstrap intervals. The backbone differences were tested with the Friedman test over the 21 head--dataset blocks, followed by paired Wilcoxon tests of the top-ranked backbone against each other backbone with Holm correction. For the paired comparisons of calibration and selective-prediction scores we used uncorrected Wilcoxon tests and reported them descriptively.

\section{Results}
\label{sec:results}

\subsection{Segmentation Accuracy on Unseen Datasets}
\label{sec:res-acc}

Backbone choice dominated mean accuracy (Table~\ref{tab:backbones}). Averaged over heads and datasets, Dice ranged from 0.638 (ResNet-18) to 0.773 (MaxViT-Tiny), a spread of 0.135, and the Friedman test over the 21 head--dataset blocks rejected equal backbone performance ($\chi^2_6=53.7$, $p<10^{-9}$). MaxViT-Tiny had the best mean rank (2.24), followed by ConvNeXt-Tiny (2.57). After Holm correction, MaxViT-Tiny exceeded EfficientNet-B0, Swin-V2-T, ResNet-34, and ResNet-18 (adjusted $p$ from $4\times10^{-5}$ to 0.03) but not Swin-T ($p=0.18$) or ConvNeXt-Tiny ($p=0.43$). By contrast, the spread between heads within a backbone was only 0.007 (MaxViT-Tiny) to 0.034 (Swin-V2-T).

\begin{table}[!htbp]
\centering
\caption{Dice ($\uparrow$) by backbone and head, averaged over the seven target datasets. Values are presented as mean (std), where std is the standard deviation across datasets (head columns) or across the 21 head--dataset blocks (Overall). Mean rank ($\downarrow$) is the Friedman rank over those 21 blocks.}
\footnotesize
\setlength{\tabcolsep}{4pt}%
\begin{tabular}{@{}lccccc@{}}
\toprule
\textbf{Backbone} & \textbf{Standard} $\uparrow$ & \textbf{MDN} $\uparrow$ & \textbf{C2F} $\uparrow$ & \textbf{Overall} $\uparrow$ & \textbf{Mean rank} $\downarrow$ \\
\midrule
MaxViT-Tiny & \textbf{0.769 (0.149)} & \textbf{0.776 (0.136)} & 0.774 (0.125) & \textbf{0.773 (0.130)} & \textbf{2.24} \\
ConvNeXt-Tiny & 0.763 (0.121) & 0.770 (0.101) & \textbf{0.780 (0.062)} & 0.771 (0.093) & 2.57 \\
Swin-T & 0.755 (0.074) & 0.747 (0.090) & 0.755 (0.074) & 0.753 (0.076) & 3.48 \\
EfficientNet-B0 & 0.742 (0.092) & 0.731 (0.129) & 0.739 (0.093) & 0.737 (0.100) & 4.29 \\
Swin-V2-T & 0.716 (0.154) & 0.750 (0.090) & 0.733 (0.127) & 0.733 (0.121) & 4.38 \\
ResNet-34 & 0.708 (0.113) & 0.720 (0.101) & 0.709 (0.108) & 0.712 (0.102) & 4.62 \\
ResNet-18 & 0.623 (0.159) & 0.652 (0.124) & 0.640 (0.125) & 0.638 (0.131) & 6.43 \\
\bottomrule
\end{tabular}
\label{tab:backbones}
\end{table}
Dataset difficulty varied more than head choice (Table~\ref{tab:domain}). Averaged over backbones and heads, Dice was lowest on $D_5$ (0.548) and $D_1$ (0.673), the two datasets that contain lesion-free images, and highest on $D_4$ (0.828). Episode-level variability was large on these datasets (std 0.39--0.46 for MaxViT-Tiny). The residual networks also struggled on the synthetic dataset $D_2$: with the Standard head, ResNet-18 and ResNet-34 reached Dice 0.327 and 0.563, against 0.777--0.876 for the five other encoders.

\begin{table}[!htbp]
\centering
\caption{Dice ($\uparrow$) on each held-out target dataset. Values are presented as mean (std). For MaxViT-Tiny, std is the standard deviation across the 100 test episodes; in the pooled rows it is the standard deviation across the seven backbones. In the Mean column, std is the standard deviation across datasets.}
\fontsize{6pt}{7.5pt}\selectfont
\setlength{\tabcolsep}{1.5pt}%
\begin{tabular}{@{}llcccccccc@{}}
\toprule
\textbf{Backbone} & \textbf{Head} & \textbf{$D_1$} $\uparrow$ & \textbf{$D_2$} $\uparrow$ & \textbf{$D_3$} $\uparrow$ & \textbf{$D_4$} $\uparrow$ & \textbf{$D_5$} $\uparrow$ & \textbf{$D_6$} $\uparrow$ & \textbf{$D_7$} $\uparrow$ & \textbf{Mean} $\uparrow$ \\
\midrule
\multirow{3}{*}{\textbf{MaxViT-Tiny}}
& Standard & \textbf{0.705 (0.39)} & 0.876 (0.08) & \textbf{0.826 (0.20)} & \textbf{0.866 (0.14)} & 0.456 (0.45) & \textbf{0.829 (0.24)} & 0.827 (0.21) & 0.769 (0.15) \\
& MDN & 0.696 (0.39) & \textbf{0.902 (0.09)} & 0.823 (0.21) & 0.859 (0.16) & 0.503 (0.45) & 0.828 (0.24) & 0.825 (0.19) & \textbf{0.776 (0.14)} \\
& C2F & 0.667 (0.40) & 0.895 (0.09) & 0.820 (0.19) & 0.855 (0.17) & \textbf{0.541 (0.46)} & 0.813 (0.26) & \textbf{0.828 (0.20)} & 0.774 (0.12) \\
\midrule
\multirow{3}{*}{\textbf{Pooled}}
& Standard & \textbf{0.679 (0.04)} & 0.713 (0.20) & 0.798 (0.04) & 0.826 (0.03) & 0.520 (0.08) & \textbf{0.779 (0.03)} & 0.761 (0.07) & 0.725 (0.10) \\
& MDN & 0.673 (0.04) & \textbf{0.746 (0.16)} & \textbf{0.805 (0.03)} & 0.828 (0.03) & 0.555 (0.07) & 0.773 (0.04) & \textbf{0.766 (0.06)} & \textbf{0.735 (0.09)} \\
& C2F & 0.666 (0.03) & 0.744 (0.15) & 0.798 (0.04) & \textbf{0.829 (0.03)} & \textbf{0.569 (0.08)} & 0.766 (0.04) & 0.758 (0.07) & 0.733 (0.09) \\
\bottomrule
\end{tabular}
\label{tab:domain}
\end{table}

\subsection{Effect of Probabilistic Heads on Accuracy}
\label{sec:res-heads}

Probabilistic modelling left mean accuracy unchanged. Pooled over the 49 backbone--dataset blocks, mean Dice was 0.735 (MDN), 0.733 (C2F), and 0.725 (Standard); the corresponding IoU values were 0.664, 0.662, and 0.656. A Friedman test over blocks found no head effect ($\chi^2_2=0.86$, $p=0.65$; mean ranks 1.90, 2.08, and 2.02 for MDN, C2F, and Standard). Block-level differences were small, and their bootstrap intervals included zero (MDN$-$Standard $+0.010$, 95\% CI $[-0.003,0.024]$; C2F$-$Standard $+0.008$, $[-0.004,0.022]$; C2F$-$MDN $-0.002$, $[-0.013,0.009]$).

For MDN versus Standard, 18 of 49 Dice comparisons were significant after BH correction, 11 favouring the MDN head and 7 the Standard head. For C2F versus MDN, 10 were significant, 3 favouring C2F and 7 favouring MDN. Requiring the confidence interval of the mean difference to exclude zero left 12 and 5 comparisons, and IoU gave the same picture. In the backbone-averaged row, MDN exceeded Standard only on $D_2$ ($+0.033$, 95\% CI $[0.022,0.045]$, adjusted $p=10^{-4}$), and C2F differed from MDN only on $D_3$ ($-0.006$, $[-0.012,-0.001]$, adjusted $p=0.007$).

Head effects were largest where the Standard head performed poorly. The largest gains were Swin-V2-T on $D_5$ (Standard 0.396, MDN 0.610; $+0.214$, 95\% CI $[0.135,0.297]$) and ResNet-18 on $D_2$ (0.327 to 0.498; $+0.171$, $[0.120,0.227]$), and the largest loss was Swin-T on $D_6$ (0.790 to 0.710; $-0.081$, $[-0.117,-0.048]$). In the eight configurations where the Standard head scored below 0.60, MDN and C2F were on average 0.052 and 0.065 higher, and C2F exceeded Standard in six of the eight. In the remaining 41 configurations the mean differences were $+0.002$ and $-0.003$. Since this subset is selected on the Standard score itself, regression to the mean contributes to the contrast (Section~\ref{sec:limitations}). The probabilistic heads therefore tended to improve weak configurations rather than raise accuracy across the board.

\subsection{Calibration of Uncertainty-Derived Confidence}
\label{sec:res-calibration}

\begin{figure}[!htbp]
    \centering
    \begin{subfigure}[t]{\figMainHalf}
        \centering
        \includegraphics[width=\linewidth]{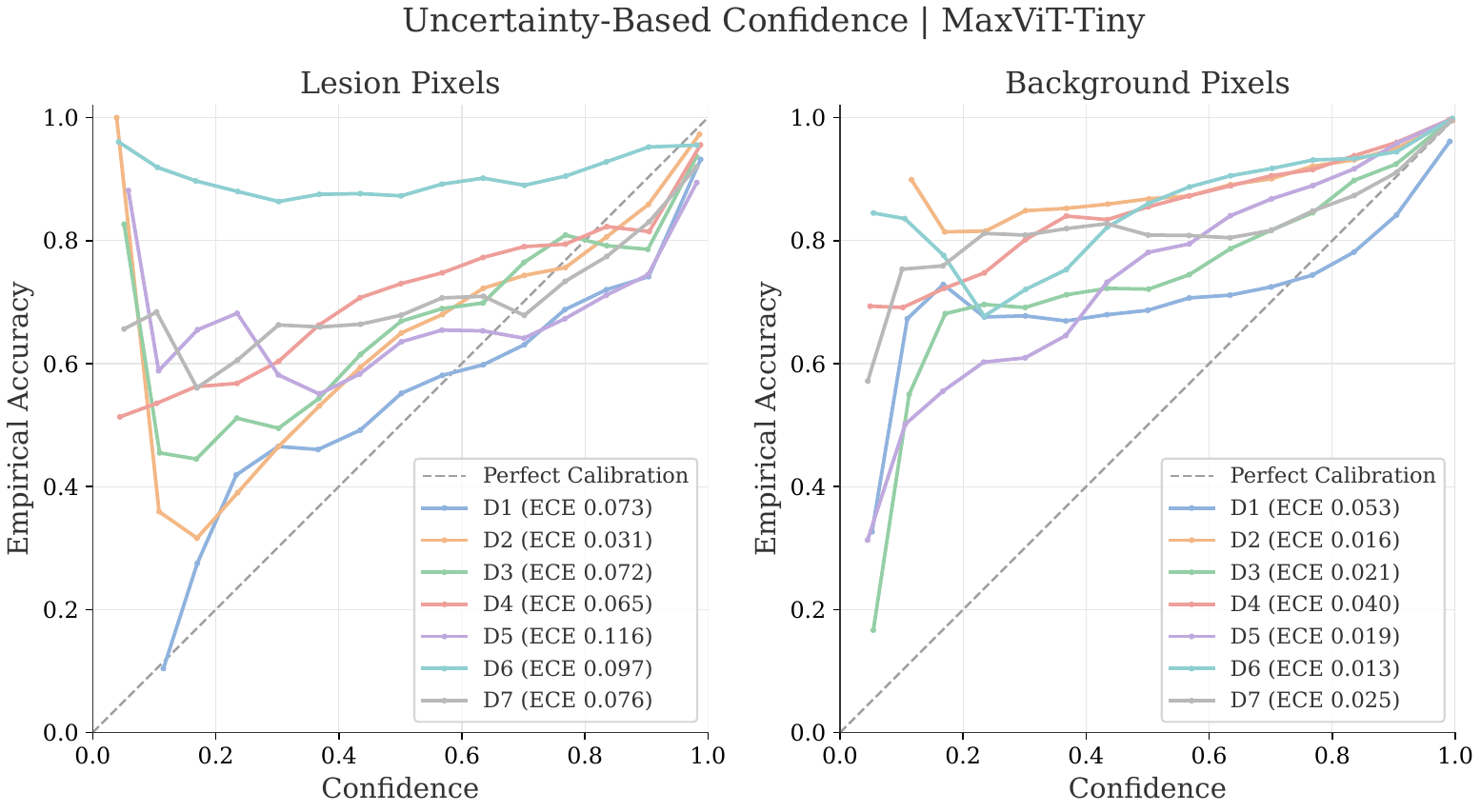}
        \caption{Confidence $=1-$ normalized epistemic uncertainty (descriptive)}
        \label{fig:calibration-unc}
    \end{subfigure}\quad
    \begin{subfigure}[t]{\figMainHalf}
        \centering
        \includegraphics[width=\linewidth]{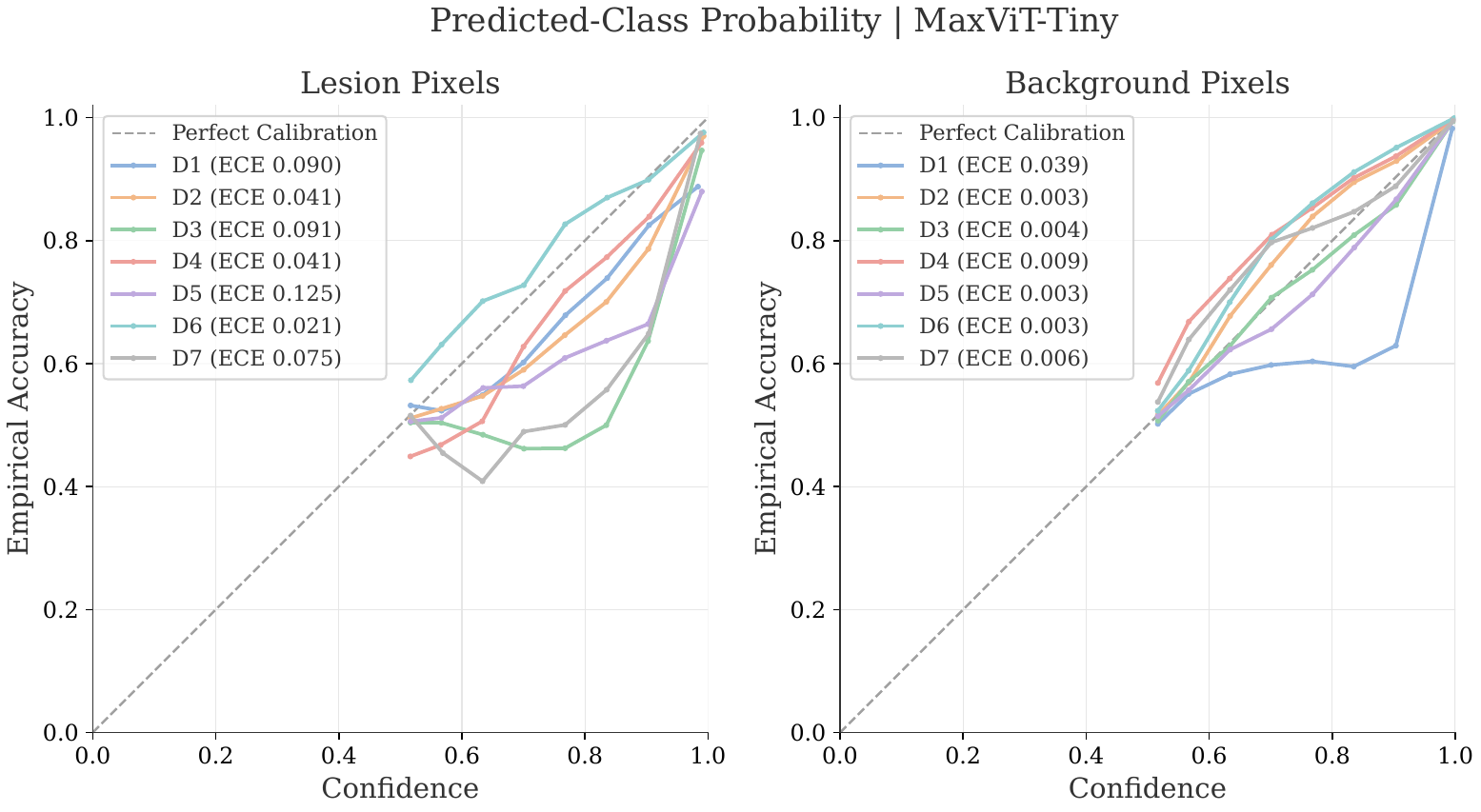}
        \caption{Confidence $=$ predicted-class probability (primary)}
        \label{fig:calibration-prob}
    \end{subfigure}
    \caption{Calibration of the C2F model: reliability diagrams for MaxViT-Tiny with the two confidence scores; in each panel, the left plot shows lesion pixels and the right plot background pixels, each line is one held-out target dataset ($D_1$--$D_7$; legend: per-dataset ECE), and the dashed diagonal marks perfect calibration.}
    \label{fig:calibration}
\end{figure}

Calibration of the predicted-class probability was good overall and markedly weaker on lesions (Table~\ref{tab:ece}; Fig.~\ref{fig:calibration}). Averaged over the 49 backbone--dataset configurations of the C2F model, its ECE was 0.016 over all pixels, 0.007 on background pixels, and 0.121 on lesion pixels, and lesion ECE exceeded background ECE in all 49 configurations. The rescaled epistemic score, reported descriptively because it is not a probability, showed the same pattern (0.026 over all pixels, 0.023 on background, 0.115 on lesions; lesion above background in 48 of 49 configurations), and its lesion ECE ranged across backbones from 0.076 (MaxViT-Tiny) to 0.196 (ResNet-18). The Global ECE therefore understates miscalibration where it matters clinically. Fig.~\ref{fig:calibration} shows the reliability diagrams for MaxViT-Tiny; those of the remaining backbones are given in Supplementary Section~\ref{supp:reliability}.

\begin{table}[!htbp]
\centering
\caption{Expected calibration error ($\downarrow$, 15 bins) of the C2F model by confidence score and pixel subset. The predicted-class probability is the primary calibration measure; the rescaled epistemic score is not a probability and is reported descriptively. The values are presented as mean (std) over the 49 backbone--dataset configurations.}

\footnotesize
\setlength{\tabcolsep}{4pt}%
\begin{tabular}{@{}lccc@{}}
\toprule
\textbf{Confidence score} & \textbf{All pixels} $\downarrow$ & \textbf{Lesion} $\downarrow$ & \textbf{Background} $\downarrow$ \\
\midrule
Predicted-class probability (primary) & 0.016 (0.017) & 0.121 (0.110) & 0.007 (0.007) \\
$1-$normalized epistemic uncertainty (descriptive) & 0.026 (0.012) & 0.115 (0.082) & 0.023 (0.010) \\
\bottomrule
\end{tabular}
\label{tab:ece}
\end{table}

Stratifying pixels by epistemic uncertainty partly separated pixels with different error rates, that is, different levels of confidence (Table~\ref{tab:auc}). The median AUC was 0.995, 0.992, and 0.940 in the high-, medium-, and low-confidence strata, and a Friedman test over the 48 complete configurations indicated a stratum effect ($\chi^2_2=21.3$, $p=2\times10^{-5}$). The low-confidence AUC was below the high- and medium-confidence AUC in 35 of 48 and 38 of 49 configurations, respectively. The high-confidence stratum varied more across configurations: its AUC fell below 0.9 in 10 of 48 configurations, with minima of 0.474 (Swin-V2-T on $D_1$) and 0.511 (MaxViT-Tiny on $D_5$), and it was undefined for Swin-T on $D_6$.

\begin{table}[!htbp]
\centering
\caption{Pixel-level AUC ($\uparrow$) of the predicted lesion probability within terciles of epistemic uncertainty (C2F model). Pairs: backbone--dataset configurations with a defined AUC. Values are presented as mean (std) over pairs.}
\footnotesize
\setlength{\tabcolsep}{4pt}%
\begin{tabular}{@{}lcccc@{}}
\toprule
\textbf{Confidence stratum} & \textbf{Pairs} & \textbf{AUC} $\uparrow$ & \textbf{Median} $\uparrow$ & \textbf{AUC} $<0.9$ \\
\midrule
High & 48 & 0.933 (0.126) & 0.995 & 10 \\
Medium & 49 & \textbf{0.953 (0.076)} & 0.992 & 9 \\
Low & 49 & 0.927 (0.053) & 0.940 & 9 \\
\bottomrule
\end{tabular}
\label{tab:auc}
\end{table}

\subsection{Selective Prediction: Deferring Uncertain Pixels}
\label{sec:res-reject}

\begin{figure}[!htbp]
    \centering
    \begin{subfigure}[t]{0.24\linewidth}
        \centering
        \includegraphics[width=\linewidth]{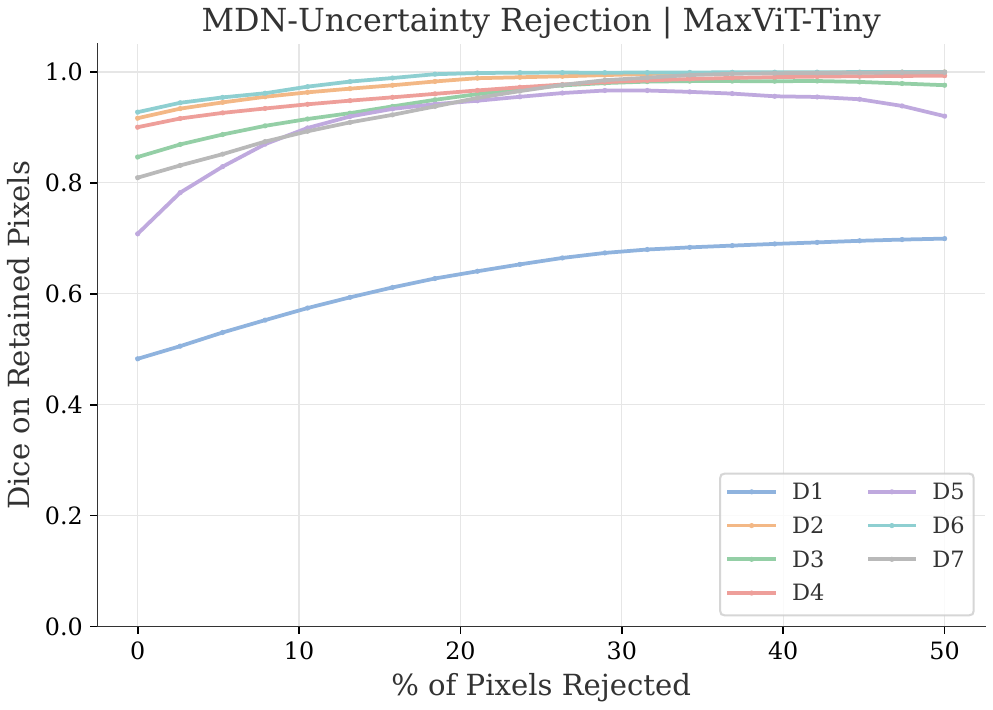}
        \subcaption{}
        \label{fig:reject-unc-dice}
    \end{subfigure}\hfill
    \begin{subfigure}[t]{0.24\linewidth}
        \centering
        \includegraphics[width=\linewidth]{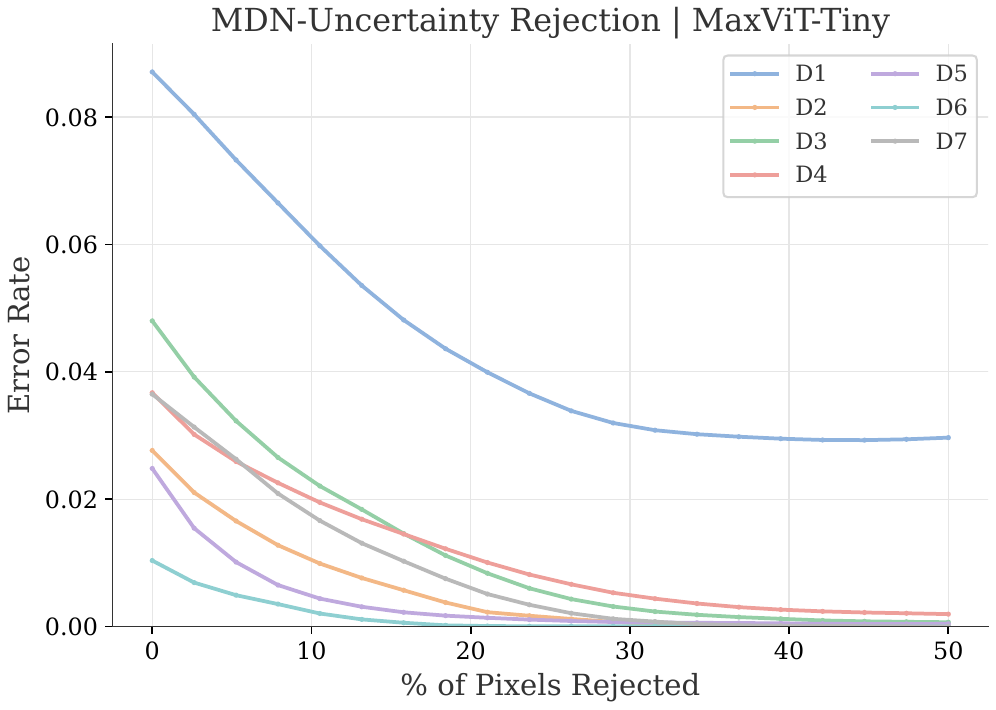}
        \subcaption{}
        \label{fig:reject-unc-err}
    \end{subfigure}\hfill
    \begin{subfigure}[t]{0.24\linewidth}
        \centering
        \includegraphics[width=\linewidth]{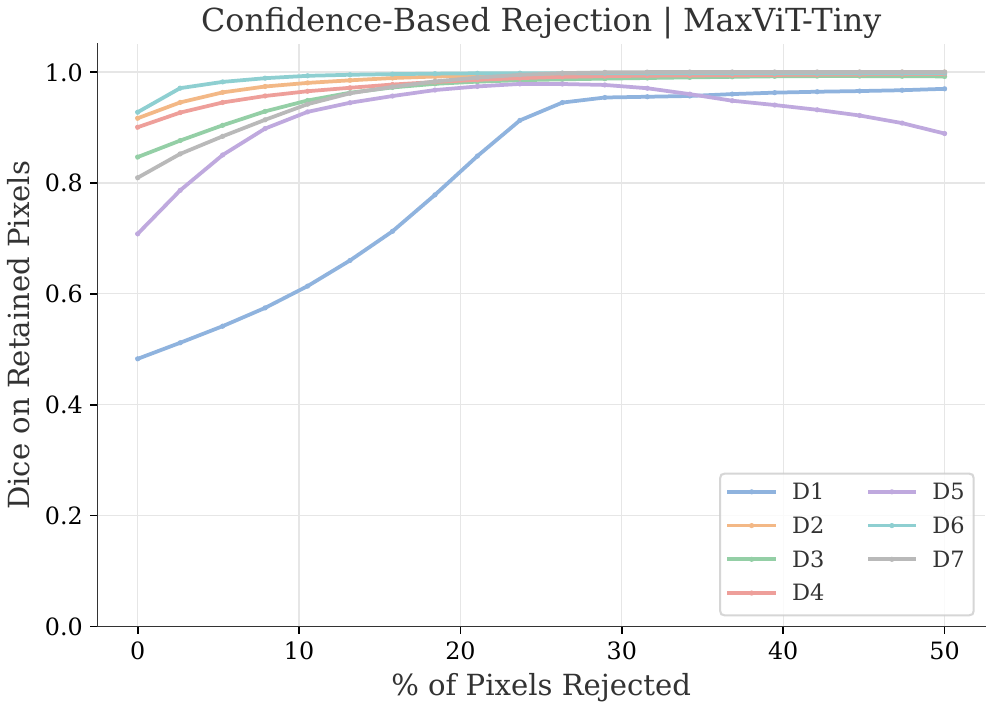}
        \subcaption{}
        \label{fig:reject-conf-dice}
    \end{subfigure}\hfill
    \begin{subfigure}[t]{0.24\linewidth}
        \centering
        \includegraphics[width=\linewidth]{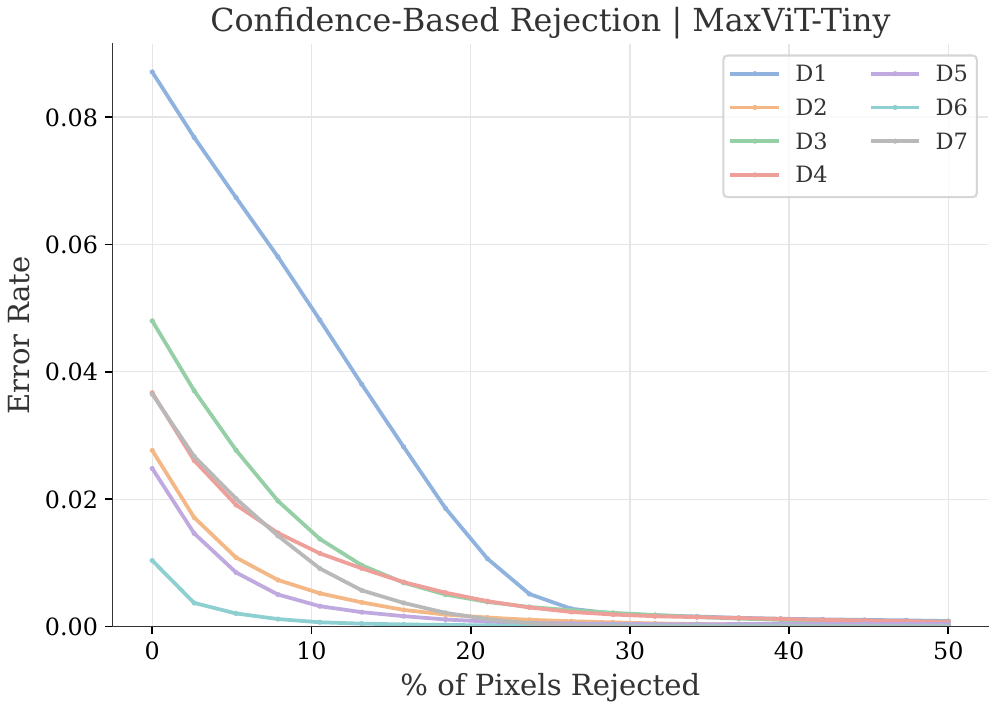}
        \subcaption{}
        \label{fig:reject-conf-err}
    \end{subfigure}
    \caption{Selective-prediction curves of the C2F model with the MaxViT-Tiny backbone against the percentage of pixels rejected. (a) Retained-pixel Dice score when pixels are ranked by epistemic uncertainty. (b) Pixel error rate on retained pixels when ranked by epistemic uncertainty. (c) Retained-pixel Dice score when pixels are ranked by predicted-class probability. (d) Pixel error rate on retained pixels when ranked by predicted-class probability. Each line represents one held-out target dataset ($D_1$--$D_7$).}
    \label{fig:reject}
\end{figure}

Deferring the most uncertain pixels raised retained-pixel Dice substantially at modest budgets (Table~\ref{tab:reject}; Fig.~\ref{fig:reject}). Averaged over the 49 configurations, ranking by epistemic uncertainty raised Dice from 0.785 without rejection to 0.847, 0.879, and 0.905 at $\varrho=0.05$, 0.11, and 0.21, and lowered the pixel error rate from 3.95\% to 0.83\% at $\varrho=0.21$, a 4.7-fold decrease. The mean Dice curve peaked at $\varrho=0.21$ (0.905) and declined thereafter (0.891 at 0.32 and 0.858 at 0.50), whereas the error rate kept falling (0.22\% at 0.50). Curves were heterogeneous: Dice peaked at $\varrho=0.50$ in 24 of 49 configurations, yet at $\varrho=0.50$ it fell below the no-rejection value in 9 of 49 (3 of 49 at $\varrho=0.21$). Fig.~\ref{fig:reject} shows the per-dataset curves for MaxViT-Tiny; the remaining backbones are given in Supplementary Section~\ref{supp:rejection}.

\begin{table}[!htbp]
\centering
\caption{Selective prediction of the C2F model, ranked by epistemic uncertainty or by confidence (predicted-class probability). The values are presented as mean (std) over the 49 backbone--dataset configurations at rejection fractions $\varrho=k/38$, shown rounded. Lesion coverage is the fraction of reference lesion pixels retained.}
\fontsize{6pt}{7.5pt}\selectfont
\setlength{\tabcolsep}{1.5pt}%
\begin{tabular}{@{}llcccccc@{}}
\toprule
 & & \multicolumn{6}{c}{\textbf{Rejection fraction} $\varrho$} \\
\cmidrule(l){3-8}
\textbf{Metric} & \textbf{Ranking score} & \textbf{0} & \textbf{0.05} & \textbf{0.11} & \textbf{0.21} & \textbf{0.32} & \textbf{0.50} \\
\midrule
\multirow{2}{*}{\textbf{Retained-pixel Dice $\uparrow$}}
& Epistemic uncertainty & 0.785 (0.123) & 0.847 (0.110) & 0.879 (0.110) & 0.905 (0.118) & 0.891 (0.175) & 0.858 (0.241) \\
& Confidence & 0.785 (0.123) & \textbf{0.857 (0.119)} & \textbf{0.894 (0.116)} & \textbf{0.917 (0.125)} & \textbf{0.907 (0.154)} & \textbf{0.893 (0.196)} \\
\midrule
\multirow{2}{*}{\textbf{Pixel error rate (\%) $\downarrow$}}
& Epistemic uncertainty & 3.95 (2.01) & 2.49 (1.83) & 1.70 (1.61) & 0.83 (1.13) & 0.47 (0.79) & \textbf{0.22 (0.48)} \\
& Confidence & 3.95 (2.01) & \textbf{2.25 (1.89)} & \textbf{1.42 (1.67)} & \textbf{0.71 (1.26)} & \textbf{0.45 (0.95)} & 0.24 (0.58) \\
\midrule
\multirow{2}{*}{\textbf{Lesion coverage $\uparrow$}}
& Epistemic uncertainty & 1.000 (0.000) & \textbf{0.812 (0.075)} & 0.641 (0.124) & 0.396 (0.143) & 0.240 (0.123) & 0.105 (0.097) \\
& Confidence & 1.000 (0.000) & 0.804 (0.079) & \textbf{0.643 (0.119)} & \textbf{0.411 (0.131)} & \textbf{0.262 (0.121)} & \textbf{0.134 (0.092)} \\
\bottomrule
\end{tabular}
\label{tab:reject}
\end{table}

\paragraph{Gains are largest where the baseline is weakest} Across configurations, the Dice gain at $\varrho=0.21$ decreased with the no-rejection Dice (Spearman $r_{\mathrm{s}}=-0.61$, $p<10^{-5}$). Pooled Dice rose from 0.587 to 0.735 on $D_1$ and from 0.688 to 0.950 on $D_5$, the two datasets with normal images and the lowest baselines, but only from 0.803 to 0.862 on $D_2$.

\paragraph{Deferral concentrates on lesions} With epistemic ranking, 64\% of lesion pixels were retained at $\varrho=0.11$ and 40\% at $\varrho=0.21$ (Table~\ref{tab:reject}), so lesion pixels were deferred 3.4 and 2.9 times faster than under the proportional removal expected from random rejection. Uncertainty concentrates on lesions and their margins, where the largest calibration error also arises (Section~\ref{sec:res-calibration}) and where review is most needed. Deferred pixels should therefore route regions to expert review rather than be discarded from the output.

\paragraph{Epistemic ranking compared with confidence ranking} For the C2F model, ranking by predicted-class probability gave higher retained-pixel Dice than epistemic ranking at every budget (0.917 vs.\ 0.905 at $\varrho=0.21$; paired difference $-0.012$, $p=0.008$; epistemic ranking was higher in 15 of 49 configurations) and a lower error rate at small budgets (0.71\% vs.\ 0.83\% at $\varrho=0.21$, $p<10^{-3}$). The two rankings converged at larger budgets (Dice 0.907 vs.\ 0.891 at $\varrho=0.32$; 0.893 vs.\ 0.858 at 0.50, $p=0.19$), and epistemic ranking retained fewer lesion pixels at $\varrho=0.50$ (0.105 vs.\ 0.134, $p=0.015$). The MDN-derived epistemic uncertainty level thus provides an effective error ranking that closely tracks, but does not exceed, the predicted-class probability.

\subsection{Explainability Outputs}
\label{sec:res-xai}

\begin{figure}[!htbp]
    \centering
    \includegraphics[width=\figMainDash]{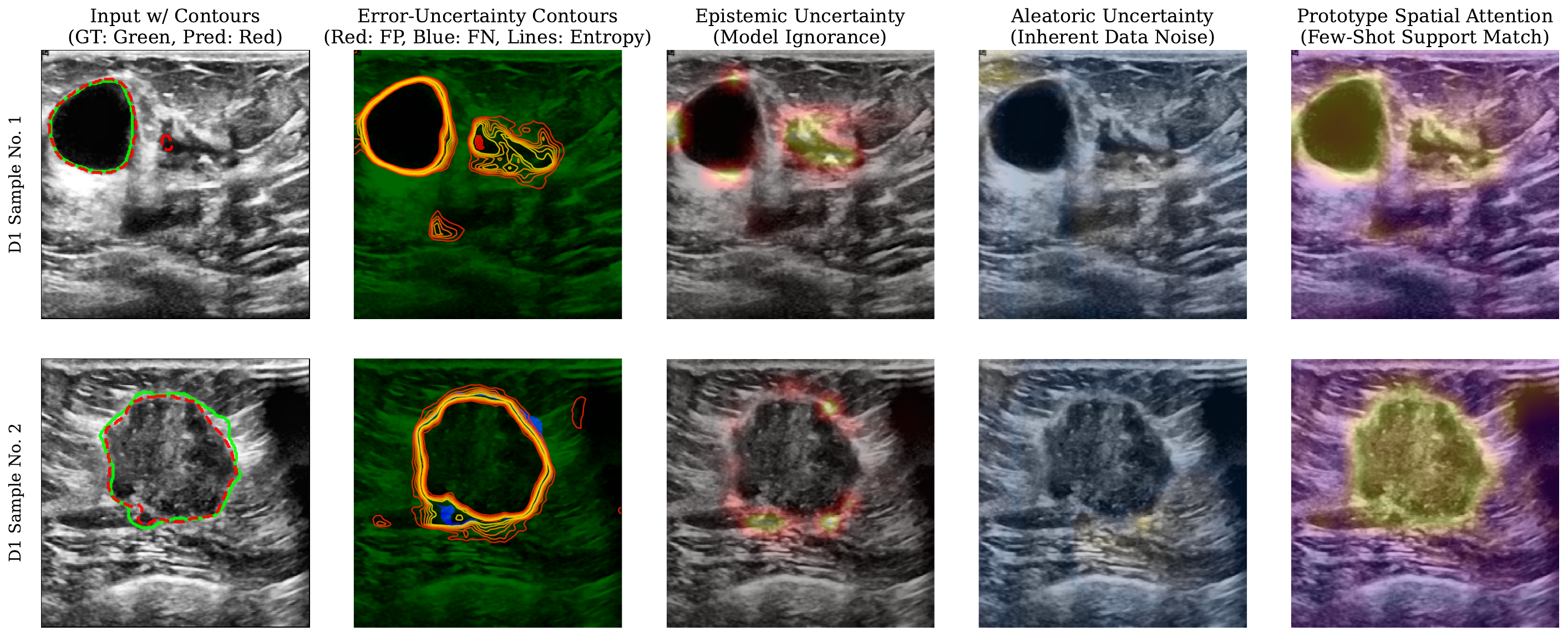}
    \caption{Explainability dashboard of the C2F model with the MaxViT-Tiny backbone for $D_1$. Each row is a test sample from the held-out (leave-one-domain-out) target dataset. Columns, left to right: input with ground-truth (green) and predicted (red) contours; error--uncertainty contours (red: false positive, blue: false negative, lines: predictive entropy); epistemic uncertainty; aleatoric uncertainty; prototype spatial attention (few-shot support match).}
    \label{fig:xai-dash}
\end{figure}

Fig.~\ref{fig:xai-dash} shows the explainability dashboard of the C2F model with the MaxViT-Tiny backbone for two test cases from the held-out target dataset $D_1$; the dashboards for $D_2$--$D_7$ are given in Supplementary Section~\ref{supp:dash}. Each row combines the input with reference and predicted contours, the error--uncertainty contours, the epistemic and aleatoric maps, and the prototype attention map. Together, these outputs provide complementary views of the model's predictions and their associated uncertainty.

The epistemic map indicates the regions that would be deferred at a given rejection budget, while the error--uncertainty overlay illustrates how these regions correspond to false-positive and false-negative pixels. Their spatial correspondence provides a qualitative indication of whether uncertainty identifies potentially unreliable predictions, rather than being distributed uniformly across the image. The aleatoric map offers a complementary view of regions associated with prediction variability, particularly around challenging lesion boundaries. The prototype attention map further links query predictions to the support evidence, helping visualize which regions contribute to prototype-based matching. Attention concentrated around relevant lesion structures would suggest meaningful support--query correspondence, whereas diffuse responses may indicate less distinctive matching evidence.

Taken together, these visualizations help interpret not only where the model predicts a lesion, but also where its predictions may be less reliable and how support information contributes to them. However, these observations are qualitative and do not establish clinical interpretability. These outputs are inspected qualitatively (Section~\ref{sec:limitations}).

Diagnostics of the mixture head, namely the mixture-prior specialization by image region and the lesion-level uncertainty of false-positive and true-positive predictions, are provided for all seven backbones in Supplementary Sections~\ref{supp:spec} and~\ref{supp:fp}.

\subsection{Quantitative Explainability and Uncertainty Audit Under Domain Shift}
\label{sec:res-audit}

The dashboards above are qualitative, so we quantified how far the uncertainty and explanation outputs transfer to unseen datasets with the audit of Section~\ref{sec:xai-audit}. Its values use lesion queries and a different episode set and are therefore not comparable with the episode-level Dice of Section~\ref{subsec:metrics} or the pooled-pixel values of Section~\ref{sec:uncertainty-eval}. The corresponding figures are given in Supplementary Sections~\ref{supp:audit-heads}--\ref{supp:audit-del}.

\textit{Accuracy neutrality replicates on identical episodes.} Mean Dice, averaged over backbones and held-out datasets, was 0.743 (Standard), 0.755 (MDN), and 0.750 (C2F), and HD95 was 25.0, 24.5, and 24.6 pixels (pixels at the evaluated resolution). The backbone again dominated: head-averaged Dice ranged from 0.653 (ResNet-18) to 0.808 (MaxViT-Tiny), whereas the spread among heads within a backbone was only 0.004 (MaxViT-Tiny) to 0.041 (ResNet-18). C2F$-$Standard ranged from $-0.006$ to $+0.019$ across backbones, and its 95\% image-level interval excluded zero only for ResNet-18 and ResNet-34 (both $+0.019$). Averaged over backbones, C2F exceeded Standard most on $D_5$ ($+0.048$; Standard Dice 0.594, the lowest of the seven datasets) and $D_2$ ($+0.026$), fell below it on $D_7$ ($-0.023$) and $D_6$ ($-0.012$), and did not change on $D_1$ ($-0.001$). The largest difference that remained significant after BH correction was ResNet-18 on $D_2$ ($+0.104$, adjusted $p<10^{-4}$), whereas the largest point difference, Swin-T on $D_5$ ($+0.174$), was not (adjusted $p=0.055$). Head effects therefore remained configuration-specific across held-out datasets (Supplementary Section~\ref{supp:audit-heads}).

\textit{Uncertainty ranks errors across unseen datasets.} Averaged over the 49 backbone--dataset configurations, the epistemic uncertainty level $\mathcal{U}_{\mathrm{e}}$ separated misclassified from correct pixels with an AUROC of 0.934 (MDN) and 0.929 (C2F) (Table~\ref{tab:auroc-audit}), and it exceeded 0.9 in 48 and 46 of 49 configurations (minimum 0.882 for EfficientNet-B0 on $D_1$ with MDN, and 0.859 for MaxViT-Tiny on $D_1$ with C2F). Backbone-level means varied little (0.929--0.942 for MDN, 0.919--0.936 for C2F), and the weakest dataset was $D_1$ (0.911 and 0.899; Supplementary Table~\ref{tabS:domain-auroc}). Softmax entropy, which every head provides, ranked errors slightly higher (0.952 and 0.949), and the epistemic uncertainty level was lower in most backbone--dataset--stratum cells (132 of 147 for MDN and 133 of 147 for C2F; BH-adjusted $p<0.05$). The epistemic uncertainty level therefore tracks, but does not exceed, a confidence baseline, in line with Section~\ref{sec:res-reject}; the contribution of the probabilistic model is that it additionally exposes mixture-derived and MC-dropout components. Error ranking was less reliable near lesion boundaries than in the full image, indicating that boundary-localized errors remain challenging for uncertainty-based assessment (Supplementary Section~\ref{supp:audit-pix}). The aleatoric uncertainty level alone was not informative about errors (Table~\ref{tab:auroc-audit}), consistent with its role of describing ambiguity in the image rather than predicting errors.

\begin{table}[!htbp]
\centering
\caption{Pixel error-detection AUROC ($\uparrow$, all pixels) of uncertainty levels and baselines, averaged over the 49 backbone--dataset configurations. Dashes: uncertainty measure not defined for the Standard head. Softmax entropy and the distance to the predicted contour are available to every head. Results for the edge band are given in Supplementary Table~\ref{tabS:strata}.}
\footnotesize
\setlength{\tabcolsep}{4pt}%
\begin{tabular}{@{}lccc@{}}
\toprule
\textbf{Uncertainty measure} & \textbf{Standard} & \textbf{MDN} & \textbf{C2F} \\
\midrule
Epistemic $\mathcal{U}_{\mathrm{e}}$ (MDN+MC) & -- & 0.934 & 0.929 \\
Epistemic, mixture only $\mathcal{U}_{\mathrm{m}}$ & -- & 0.932 & 0.927 \\
Epistemic, MC only $\mathcal{U}_{\mathrm{I}}$ & -- & 0.798 & 0.802 \\
Aleatoric $\mathcal{U}_{\mathrm{a}}$ & -- & 0.626 & 0.482 \\
MC predictive entropy & -- & 0.953 & 0.949 \\
Softmax entropy & 0.952 & 0.952 & 0.949 \\
Distance to predicted contour & 0.948 & 0.948 & 0.947 \\
\bottomrule
\end{tabular}
\label{tab:auroc-audit}
\end{table}

\paragraph{Image-level triage and false-positive detection} Image-level uncertainty showed a positive but modest association with segmentation quality (Table~\ref{tab:image-audit}). The Spearman correlation between mean uncertainty and $1-$Dice on lesion queries averaged 0.100 (MDN) and 0.135 (C2F) for $\mathcal{U}_{\mathrm{e}}$. The MC-dropout component $\mathcal{U}_{\mathrm{I}}$ alone reached 0.297 in the MDN model, with the interval above zero for all seven backbones. Uncertainty also identified lesion-free queries on which the model produced a false positive: in the two datasets with normal images ($D_1$, $D_5$), the AUROC was 0.971 (MDN) and 0.959 (C2F) for $\mathcal{U}_{\mathrm{e}}$ and 0.987 and 0.990 for $\mathcal{U}_{\mathrm{I}}$. Deferring 20\% of the query images recovered 10--22\% of the oracle Dice gain. These results suggest that image-level uncertainty captures complementary information about segmentation quality and false-positive behaviour, although its ability to improve image-level selection remains more limited than pixel-wise deferral. In particular, the MC-dropout component provided the most consistent image-level association with segmentation quality in the MDN model.

\begin{table}[!htbp]
\centering
\caption{Image-level triage and deferral on the audit episodes, averaged over the seven backbones. $\rho$: Spearman correlation of mean uncertainty with $1-$Dice on lesion queries (pooled $z$). FP AUROC: detection of false-positive predictions on lesion-free queries ($D_1$, $D_5$). Gain: Dice gain of deferring 20\% of the query images, and its fraction of the oracle gain. $\mathcal{U}_{\mathrm{e}}$: epistemic (MDN+MC); $\mathcal{U}_{\mathrm{I}}$: MC dropout only.}
\footnotesize
\setlength{\tabcolsep}{4pt}%
\begin{tabular}{@{}llcccc@{}}
\toprule
\textbf{Head} & \textbf{Uncertainty measure} & $\bm{\rho}$ & \textbf{FP AUROC} & \textbf{Gain @20\%} & \textbf{Oracle fraction} \\
\midrule
Standard & Softmax entropy & 0.159 & 0.957 & 0.008 & 0.09 \\
\midrule
\multirow{3}{*}{MDN} & $\mathcal{U}_{\mathrm{e}}$ & 0.100 & 0.971 & 0.010 & 0.10 \\
 & $\mathcal{U}_{\mathrm{I}}$ & \textbf{0.297} & 0.987 & \textbf{0.022} & \textbf{0.22} \\
 & Softmax entropy & 0.083 & 0.955 & 0.009 & 0.09 \\
\midrule
\multirow{3}{*}{C2F} & $\mathcal{U}_{\mathrm{e}}$ & 0.135 & 0.959 & 0.013 & 0.13 \\
 & $\mathcal{U}_{\mathrm{I}}$ & 0.145 & \textbf{0.990} & 0.015 & 0.15 \\
 & Softmax entropy & 0.137 & 0.962 & 0.009 & 0.10 \\
\midrule
All heads & Oracle (worst-first) & -- & -- & 0.104--0.105 & 1.00 \\
\bottomrule
\end{tabular}
\label{tab:image-audit}
\end{table}

\paragraph{Prototype attention as a descriptive explanation} In a deletion test of the C2F model, removing the pixels with the highest prototype attention lowered the lesion score more than random removal in a subset of the backbones, without a consistent dependence on the attention order (Supplementary Section~\ref{supp:audit-del}). The prototype attention maps should therefore be read as a descriptive view of support--query correspondence, not as a causal explanation of the prediction.

\section{Discussion}
\label{sec:discussion}

\subsection{What Uncertainty Adds to Segmentation}
\label{sec:disc-types}

The central finding is that accuracy and reliability are separable. Replacing a deterministic head with an MDN or adding a coarse locator left mean Dice unchanged (pooled differences $\le0.010$, Friedman $p=0.65$), and the backbone explained most of the variation (0.135 vs.\ at most 0.034 within a backbone). The probabilistic head is therefore accuracy-neutral while providing a decomposable representation of predictive uncertainty that can support pixel-wise reliability assessment. It exposes a pixel-wise uncertainty level that ranks errors well enough to cut the pixel error rate 4.7-fold when 21\% of pixels are deferred, and it tended to improve several of the weakest configurations, such as ResNet-18 on $D_2$ and Swin-V2-T on $D_5$.

The epistemic uncertainty level closely tracked, but did not exceed, the predicted-class probability of the same model as an error ranking. The deferral benefit therefore reflects acting on a well-ordered confidence level, which the MDN provides together with an aleatoric--epistemic decomposition for inspection.

The independent audit supports these conclusions under domain shift. The backbone still set the accuracy, head effects remained configuration-specific, and the epistemic uncertainty level ranked pixel errors with an AUROC above 0.9 in 46--48 of 49 backbone--dataset configurations, so the separability of accuracy and reliability was not specific to one episode set. Although softmax entropy provided a slightly stronger overall ranking of pixel-wise errors, the probabilistic model additionally exposes mixture-derived and MC-dropout uncertainty components, enabling a more detailed examination of predictive variability under domain shift. The contribution of the probabilistic head is therefore a pixel-wise, decomposable, and reviewable uncertainty level in an accuracy-neutral model.

\subsection{Benefits of Uncertainty-Guided Review in Medical Imaging}

For potential clinical use, the value of uncertainty lies in triage. Deferring 11--21\% of pixels lowered the retained-pixel error rate 2.3- to 4.7-fold (3.95\% to 1.70\% and 0.83\%), so a reviewer can concentrate on a small fraction of the image that carries most of the error. The benefit was largest on the weakest datasets, where retained-pixel Dice rose by 0.148 ($D_1$) and 0.262 ($D_5$), compared with 0.059 on $D_2$. Uncertainty may therefore serve as a candidate quality-control indicator when a model meets an unfamiliar scanner or case mix, which is precisely the setting in which a deterministic output offers no warning; this remains to be confirmed in prospective reader studies.

The same results show how uncertainty should be used. Deferred pixels were predominantly lesion pixels (about 60\% of lesion pixels at $\varrho=0.21$), which is where calibration error is largest and where review matters most. Uncertainty should therefore direct a reviewer to uncertain regions rather than filter output automatically. Operating budgets are model-specific (Dice peaked at $\varrho=0.50$ in 24 of 49 configurations), so a fixed budget should be validated locally.

Explainability adds a complementary benefit. Prototype matching ties each assignment to a specific support example, and the epistemic and aleatoric maps show where the model is unsure, so disagreement between model and reviewer can be examined rather than merely observed.

\subsection{Calibration, Dataset Effects, and Reliability Considerations}

Three reliability considerations emerged. First, global calibration hid lesion miscalibration: the lesion ECE of the predicted-class probability (0.121) was about eight times its all-pixel ECE (0.016), and the descriptive epistemic score showed the same pattern (0.115 vs.\ 0.026), so a confidence of 0.9 on a lesion pixel cannot be read at face value, and subset-specific calibration should be reported. Second, the high-confidence stratum was not uniformly reliable. Its AUC fell below 0.9 in 10 of 48 configurations, mostly where lesion pixels were rare, so a low-uncertainty label does not guarantee a correct lesion boundary. Third, the backbone sets the ceiling, and the head cannot compensate for an unsuitable encoder: ResNet-18 had the weakest accuracy (0.638), the highest lesion ECE (0.196 and 0.233), and the smallest retained-pixel Dice at $\varrho=0.21$ (0.829).

The lower Dice of the two datasets with lesion-free images ($D_1$, $D_5$) is consistent with a class-prior mismatch between source and target datasets.

\subsection{Limitations}
\label{sec:limitations}

The study is retrospective and uses seven datasets of different size, the smallest being $D_4$ and $D_6$ (163--232 images); prospective reader studies are the natural next step to quantify the effect of uncertainty-guided review on reader time and accuracy. The calibration and selective-prediction analyses cover the C2F model, which provides the full epistemic uncertainty level; extending them to the Standard and MDN heads would isolate the effect of probabilistic modelling on reliability. Backbone--dataset configurations share data, so $p$-values indicate consistency across configurations rather than independent replication, the BH correction operates within the supplied test families, and the weak-configuration subset of Section~\ref{sec:res-heads} is subject to regression to the mean. The explanation outputs were assessed qualitatively, without clinician evaluation, and the aleatoric--epistemic separation was not validated; controlled tests against annotation ambiguity measured with multiple raters, together with reader studies, would address both. The class-prior account of $D_1$ and $D_5$ and the behaviour of the residual networks on $D_2$ remain to be tested directly. The complementary audit uses lesion queries and a separate episode set, so its values cannot be compared directly with the pooled-pixel values of Section~\ref{sec:res-reject}, and its image-level deferral and the pixel-level deferral act on different units. The prototype-attention analysis provides descriptive evidence of support--query correspondence, but further validation is needed to establish its causal relevance to the segmentation decisions. Finally, the main-text figures focus on the MaxViT-Tiny backbone, with all other backbones provided in the Supplementary Material.

\section{Conclusion}
\label{sec:conclusion}

Accuracy and reliability are separable in cross-dataset few-shot breast ultrasound segmentation. Using a probabilistic few-shot framework with a matched deterministic head as a testbed, we found that mean accuracy depended on the backbone and not on the probabilistic head, whose effects were configuration-specific and largest where the deterministic head performed poorly. The uncertainty level made errors reviewable: deferring 21\% of pixels lowered pixel error 4.7-fold and helped most on the weakest dataset. Deferral concentrated on lesions, where calibration error was also highest, and epistemic ranking closely tracked confidence ranking. Uncertainty and explanation outputs are therefore best used to direct expert review to lesion regions, and prospective validation with radiologists is the next step.

\backmatter

\bmhead{Data and Code Availability Statement}
The multi-center breast ultrasound datasets analyzed during the current study are publicly available and can be accessed through their respective repositories. Specifically, the BUSI dataset ($D_1$) is available at \url{https://www.kaggle.com/datasets/aryashah2k/breast-ultrasound-images-dataset}. The BUS Synthetic dataset ($D_2$) can be accessed via Mendeley Data at \url{https://data.mendeley.com/datasets/r4phtn49r7/1}. The BUET BUSD dataset ($D_3$) is provided at \url{https://www.kaggle.com/datasets/jarintasnim090/buet-breast-ultrasound-data}. The QAMEBI database ($D_4$) can be downloaded directly from \url{https://qamebi.com/breast-ultrasound-images-database/}. The BUS-UCLM dataset ($D_5$) is hosted on Mendeley Data and is available at \url{https://data.mendeley.com/datasets/7fvgj4jsp7/1}. Finally, the UDIAT ($D_6$) and BUS-BRA ($D_7$) datasets can be accessed at \url{https://www.kaggle.com/datasets/ayush02102001/udiat-segmentation-dataset} and \url{https://www.kaggle.com/datasets/nazmulxdxd/bus-bra-dataset}, respectively. The source code is available on \href{https://github.com/amingolnari/FewShotMDN}{GitHub}.

\bmhead{Declaration of Competing Interest}

The authors declare that they have no known competing financial interests or personal relationships that could have appeared to influence the work reported in this paper.

\bmhead{Declaration of Generative AI in Scientific Writing}
During preparation of this work, the authors used Claude Sonnet 5.5 to improve the English language, correct grammar, and enhance the overall flow of the text. After using this tool, the authors reviewed and edited the content as needed and they take full responsibility for the final content of the publication.

\bmhead{Authorship Contribution Statement}

\textbf{Amin Golnari:} Conceptualization, Methodology, Software, Visualization, Writing -- Original Draft, Writing -- Review \& Editing. (Co-first author). \textbf{Sahar Askari:} Conceptualization, Methodology, Software, Writing -- Original Draft, Writing -- Review \& Editing. (Co-first author). \textbf{Saeid Sanei:} Supervision, Writing -- Review \& Editing.

\bibliography{references}

\clearpage
\section*{Supplementary Material}
\label{sec:supp}
\addcontentsline{toc}{section}{Supplementary Material}
\setcounter{secnumdepth}{3}%
\setcounter{subsection}{0}
\setcounter{figure}{0}
\renewcommand{\thesubsection}{S\arabic{subsection}}
\renewcommand{\thefigure}{S\arabic{figure}}
\setcounter{table}{0}
\renewcommand{\thetable}{S\arabic{table}}
\providecommand{\theHsubsection}{}\renewcommand{\theHsubsection}{S\arabic{subsection}}
\providecommand{\theHfigure}{}\renewcommand{\theHfigure}{S\arabic{figure}}
\providecommand{\theHtable}{}\renewcommand{\theHtable}{S\arabic{table}}

\subsection{MDN Component Specialization}
\label{supp:spec}

\begin{figure}[!htbp]
    \centering
    \includegraphics[width=\figSuppWide]{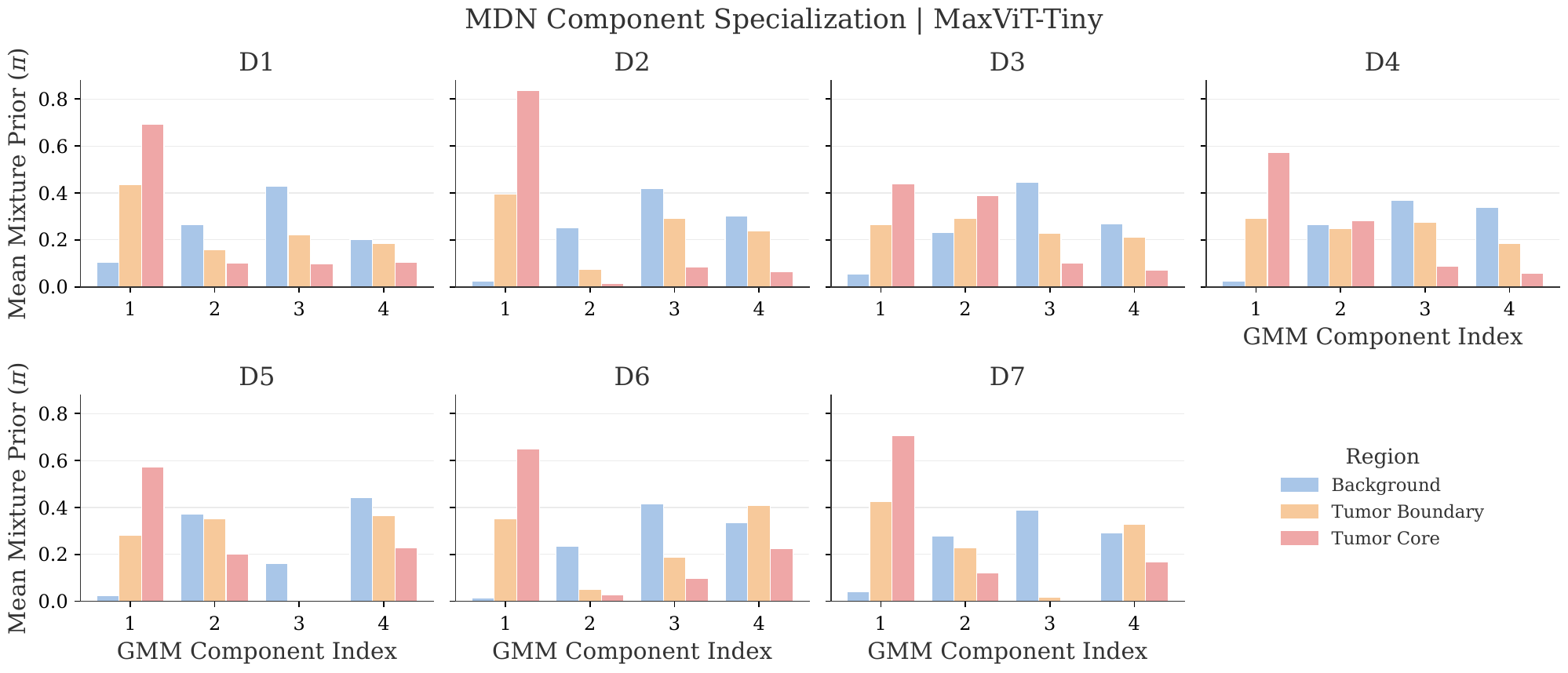}
    \caption{MDN component specialization for MaxViT-Tiny.}
    \label{figS:spec-maxvit_t}
\end{figure}

\begin{figure}[!htbp]
    \centering
    \includegraphics[width=\figSuppWide]{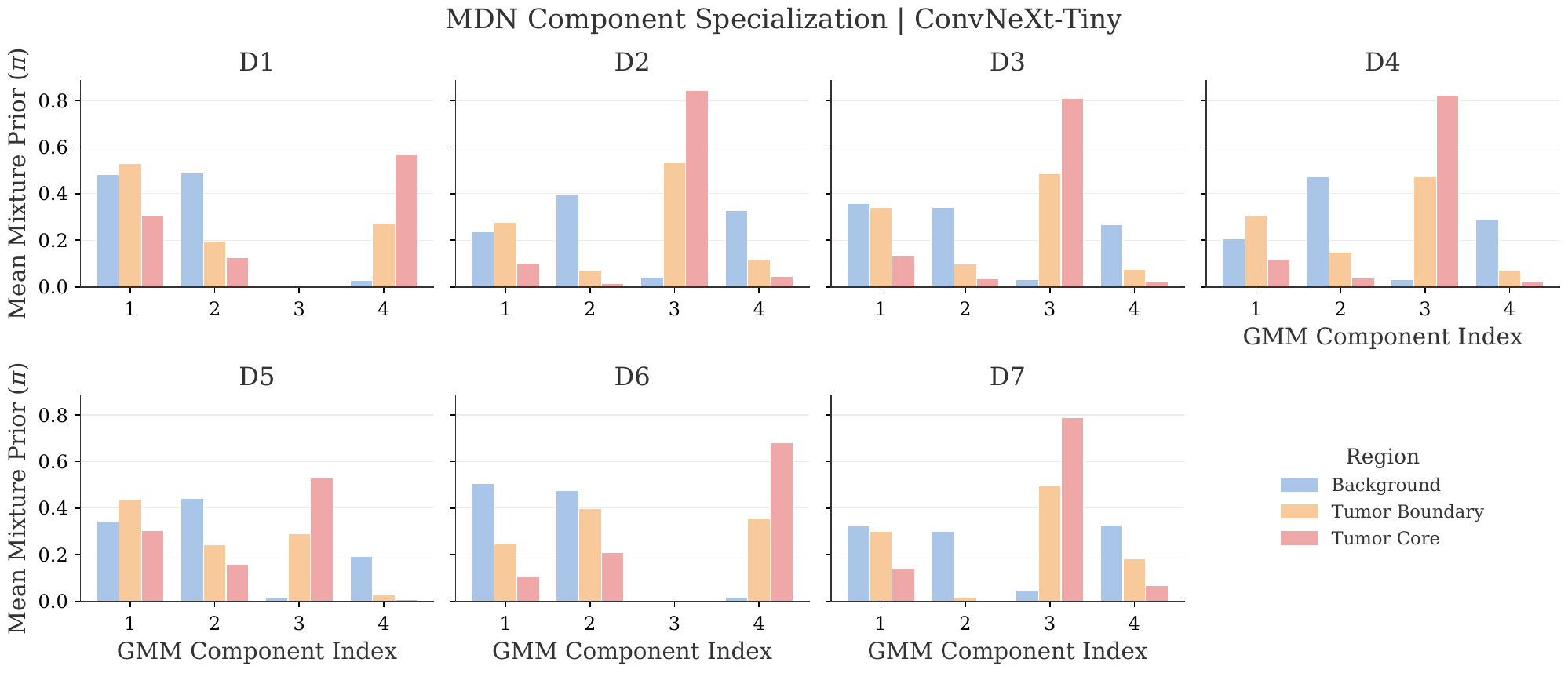}
    \caption{MDN component specialization for ConvNeXt-Tiny.}
    \label{figS:spec-convnext_tiny}
\end{figure}

\begin{figure}[!htbp]
    \centering
    \includegraphics[width=\figSuppWide]{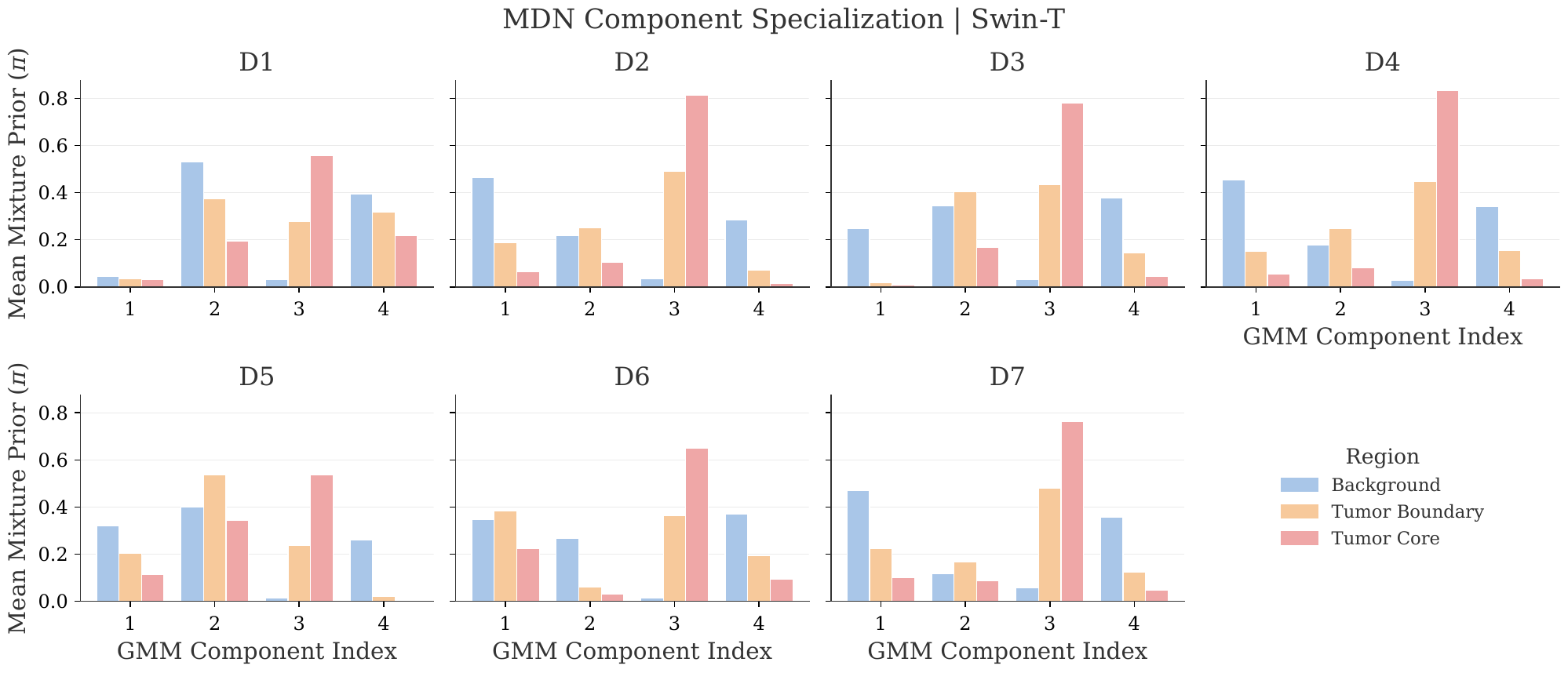}
    \caption{MDN component specialization for Swin-T.}
    \label{figS:spec-swin_t}
\end{figure}

\begin{figure}[!htbp]
    \centering
    \includegraphics[width=\figSuppWide]{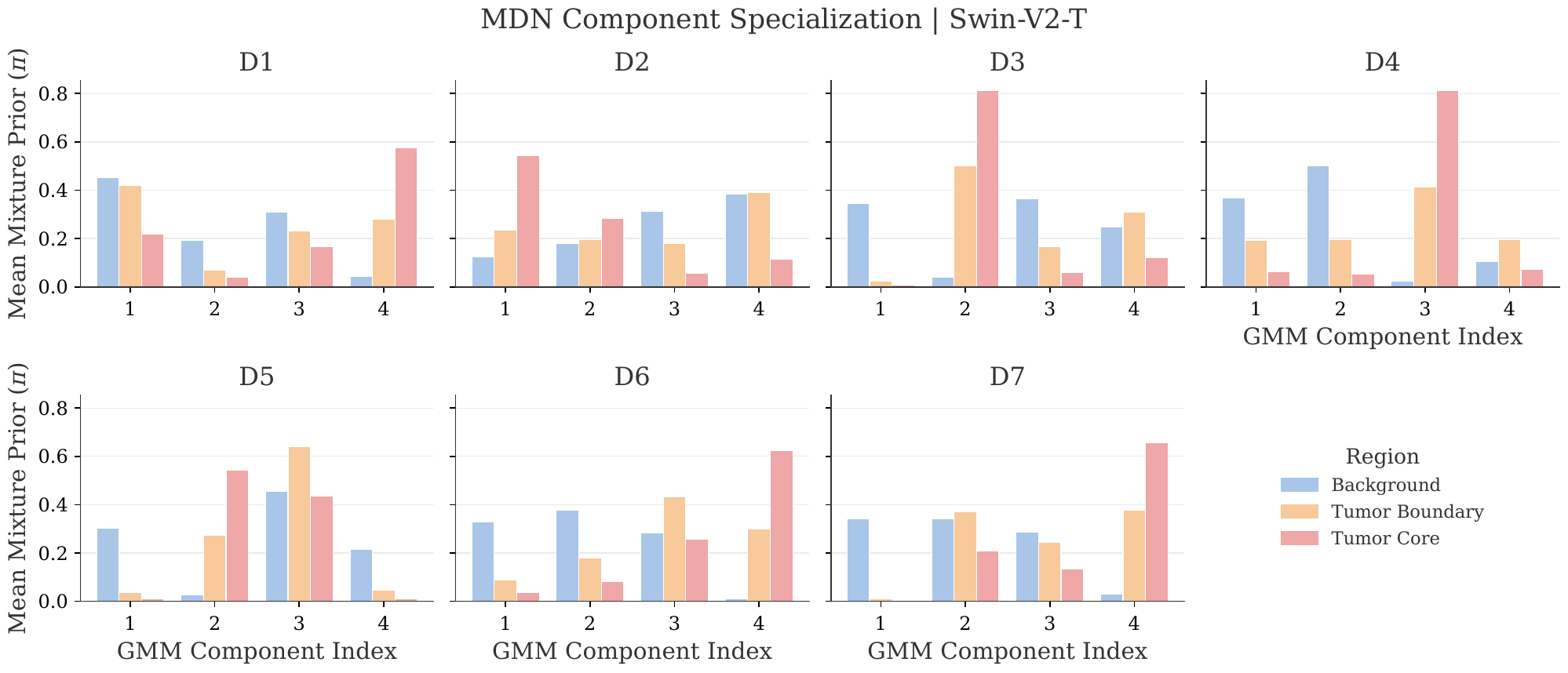}
    \caption{MDN component specialization for Swin-V2-T.}
    \label{figS:spec-swin_v2_t}
\end{figure}

\begin{figure}[!htbp]
    \centering
    \includegraphics[width=\figSuppWide]{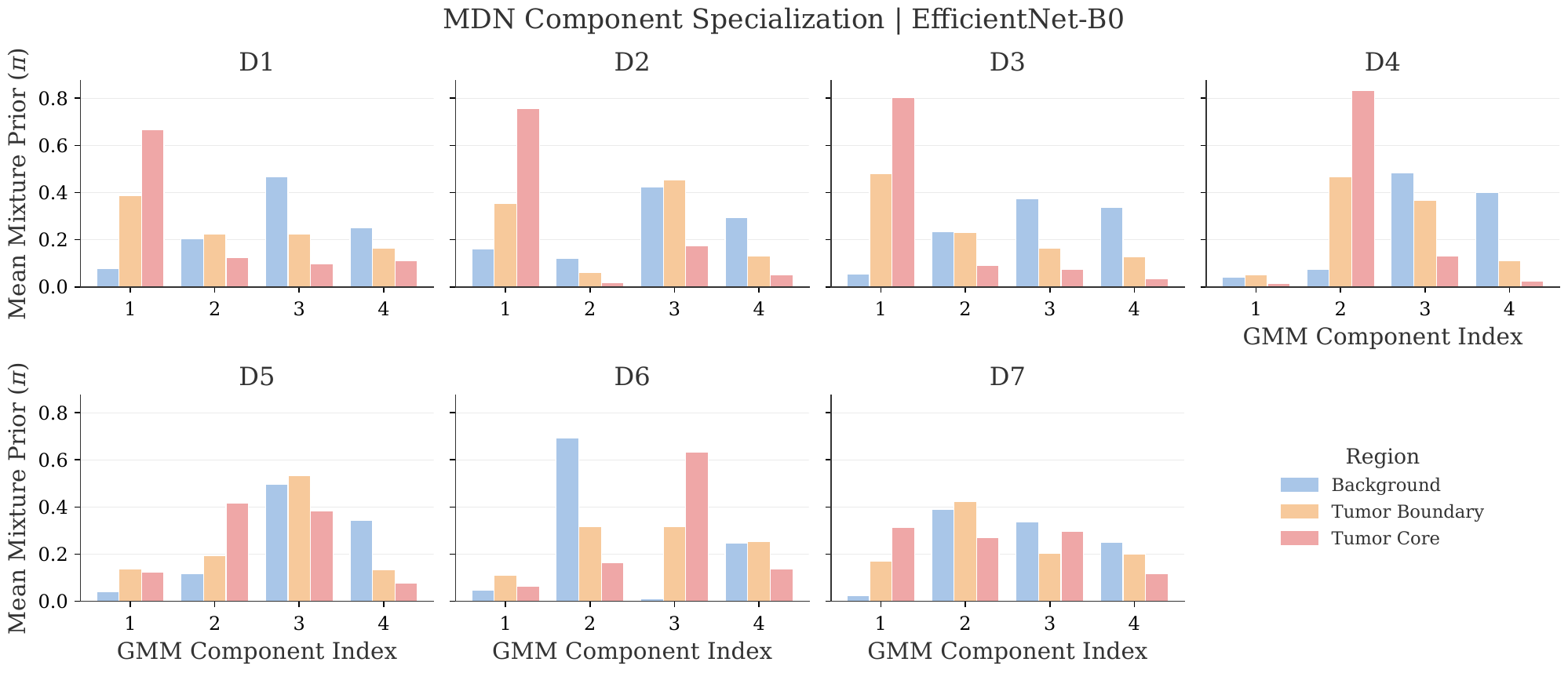}
    \caption{MDN component specialization for EfficientNet-B0.}
    \label{figS:spec-efficientnet_b0}
\end{figure}

\begin{figure}[!htbp]
    \centering
    \includegraphics[width=\figSuppWide]{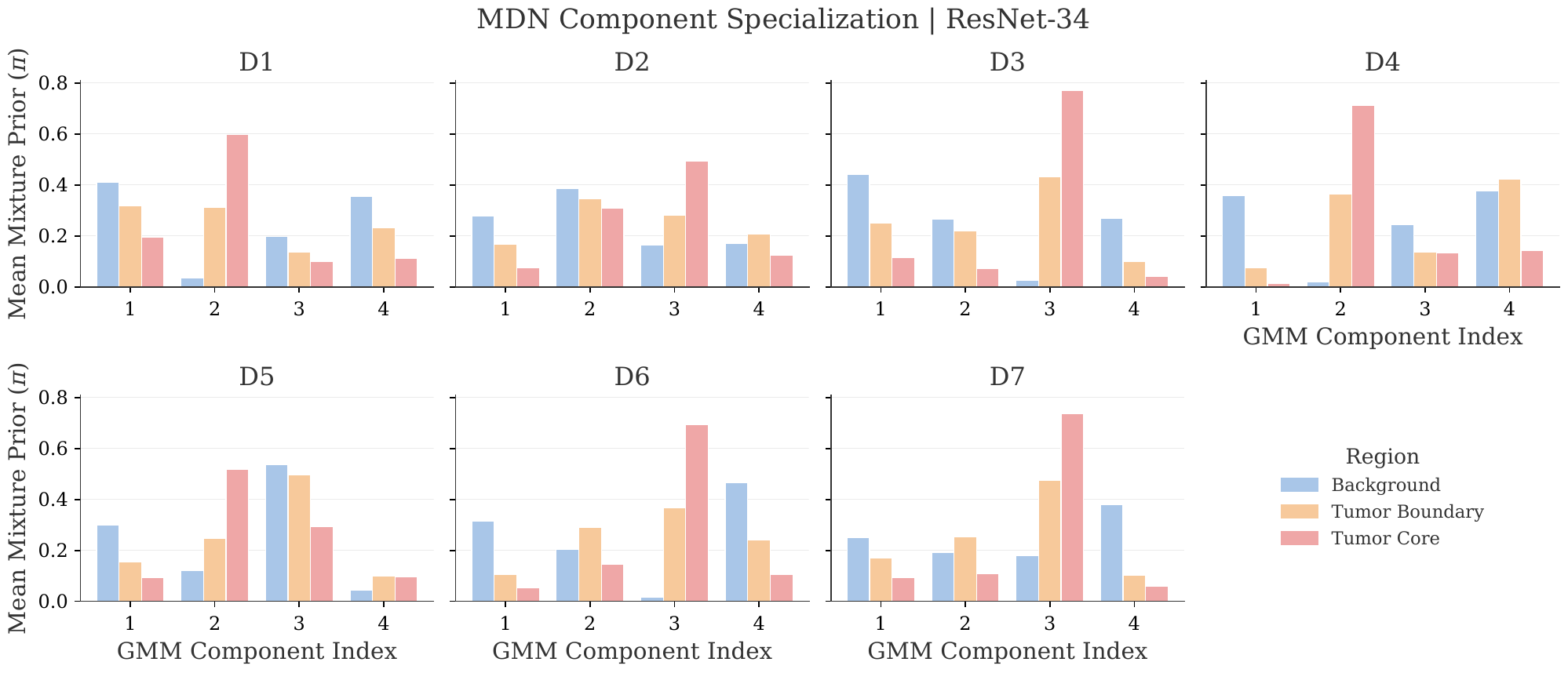}
    \caption{MDN component specialization for ResNet-34.}
    \label{figS:spec-resnet34}
\end{figure}

\begin{figure}[!htbp]
    \centering
    \includegraphics[width=\figSuppWide]{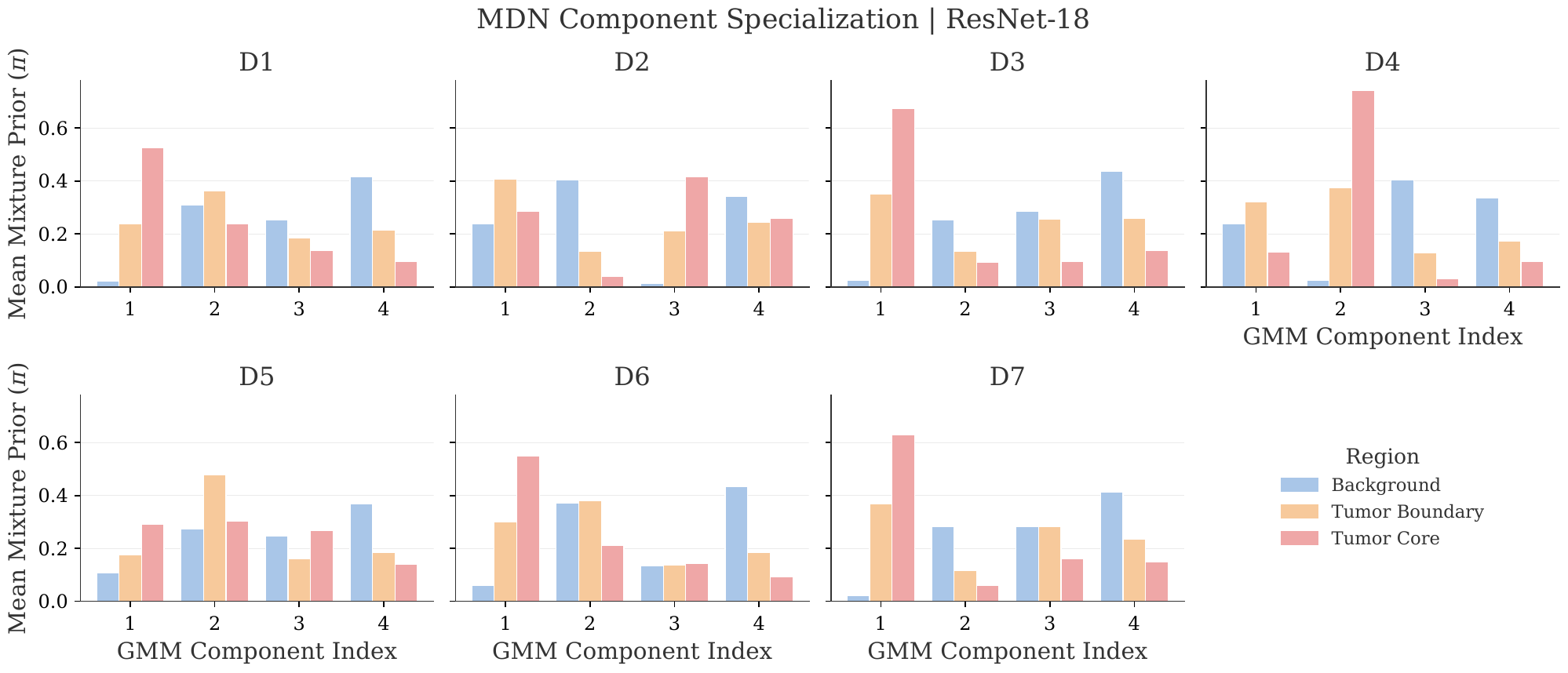}
    \caption{MDN component specialization for ResNet-18.}
    \label{figS:spec-resnet18}
\end{figure}

Mean mixture prior of each GMM component of the C2F model in background, tumour-boundary, and tumour-core regions, one panel per target dataset, for all seven backbones (Figs.~\ref{figS:spec-maxvit_t}--\ref{figS:spec-resnet18}).

\subsection{Reliability Diagrams}
\label{supp:reliability}

\begin{figure}[!htbp]
    \centering
    \begin{subfigure}[t]{\figSuppHalf}
        \centering
        \includegraphics[width=\linewidth]{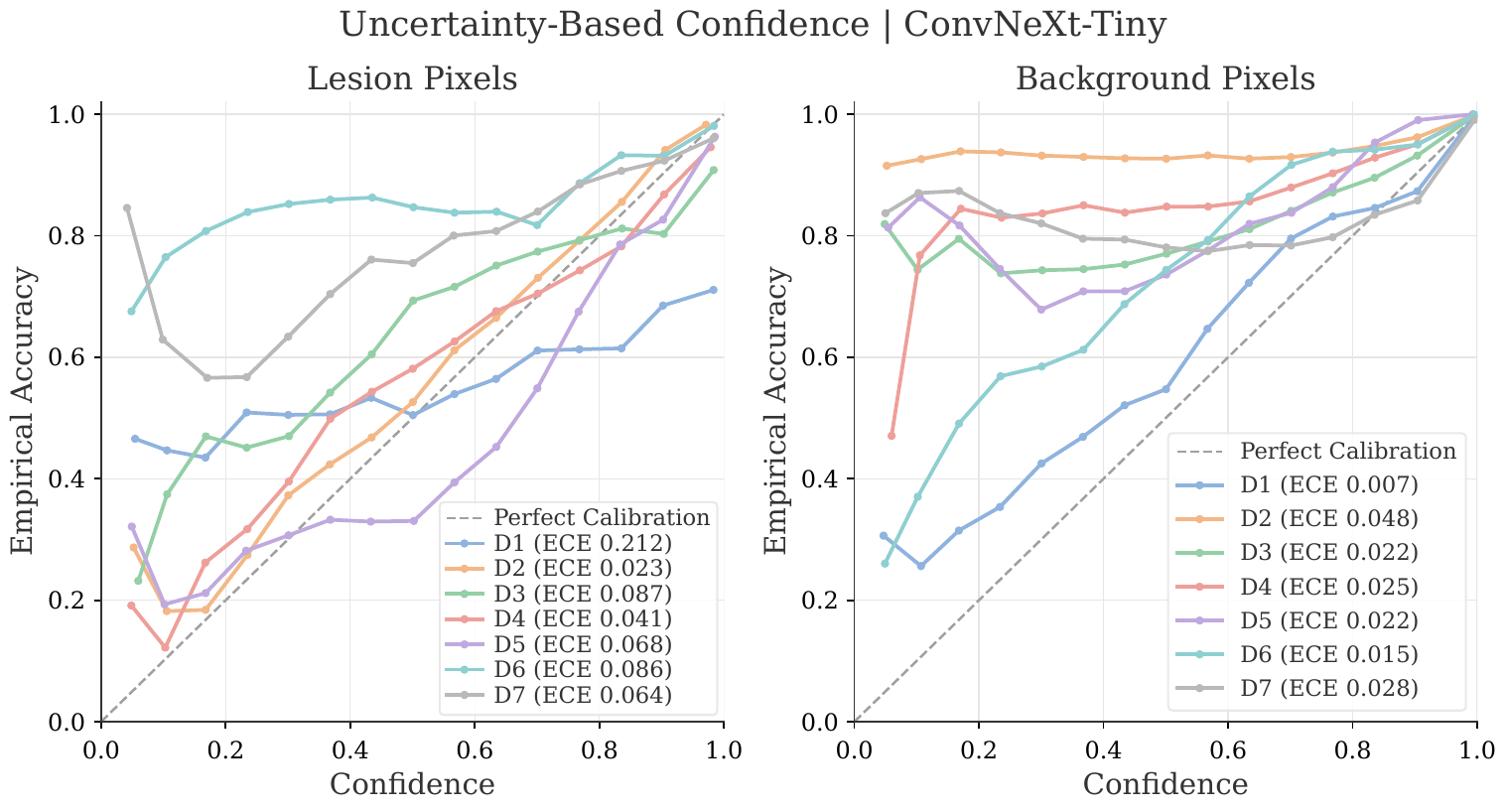}
        \caption{Uncertainty-based confidence}
    \end{subfigure}\quad
    \begin{subfigure}[t]{\figSuppHalf}
        \centering
        \includegraphics[width=\linewidth]{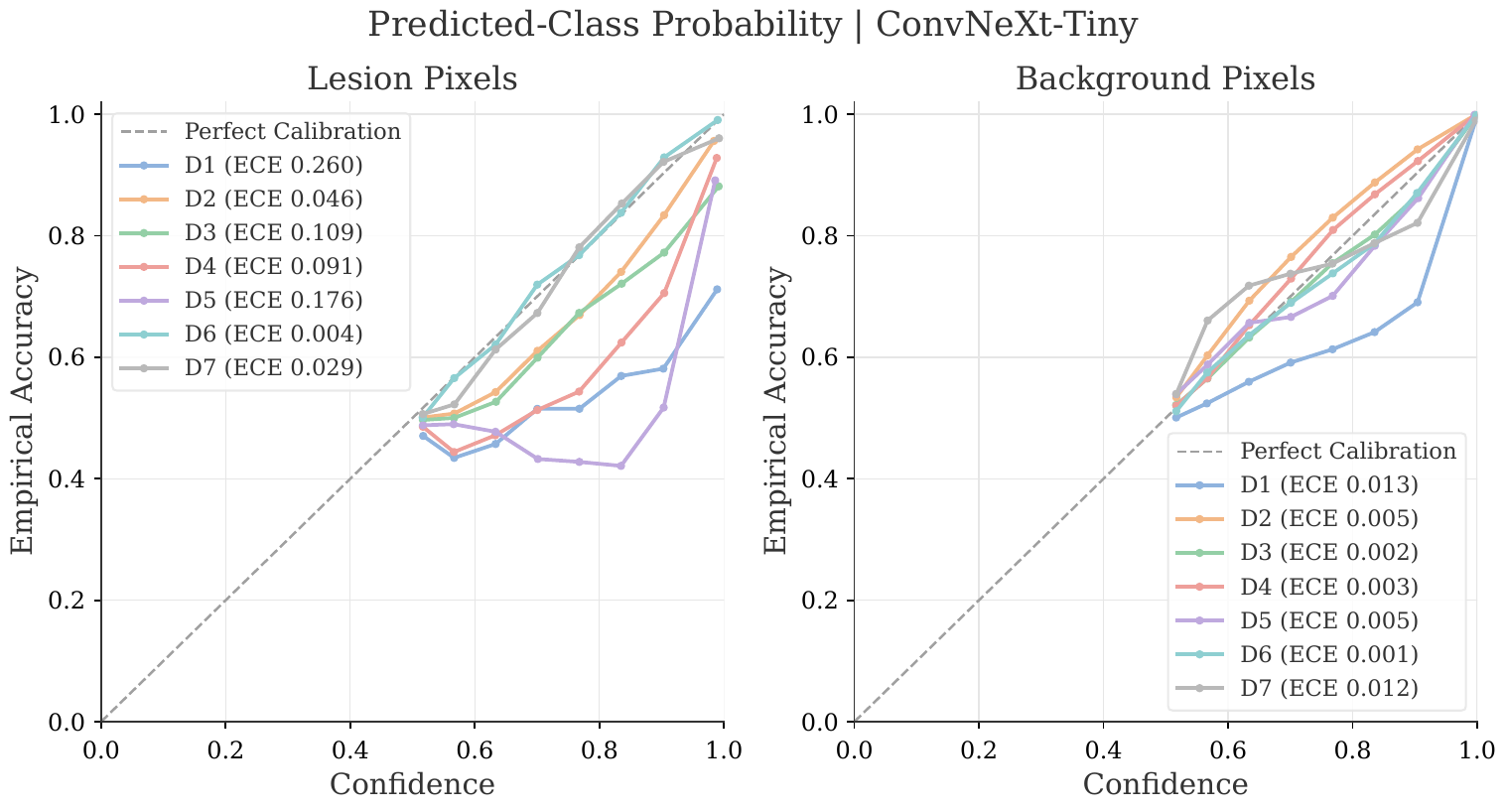}
        \caption{Predicted-class probability}
    \end{subfigure}
    \caption{Reliability diagrams for ConvNeXt-Tiny.}
    \label{figS:rel-convnext_tiny}
\end{figure}

\begin{figure}[!htbp]
    \centering
    \begin{subfigure}[t]{\figSuppHalf}
        \centering
        \includegraphics[width=\linewidth]{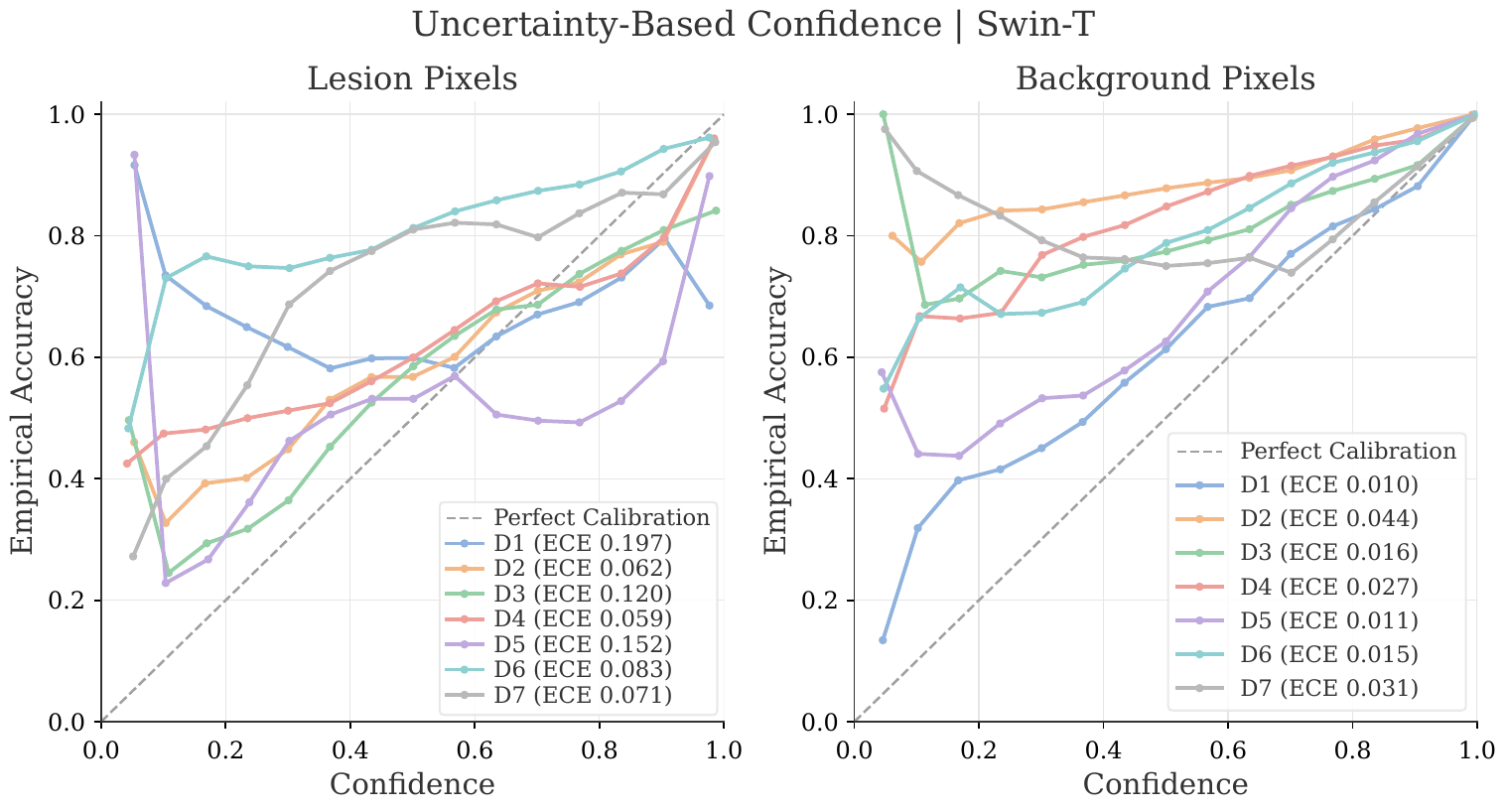}
        \caption{Uncertainty-based confidence}
    \end{subfigure}\quad
    \begin{subfigure}[t]{\figSuppHalf}
        \centering
        \includegraphics[width=\linewidth]{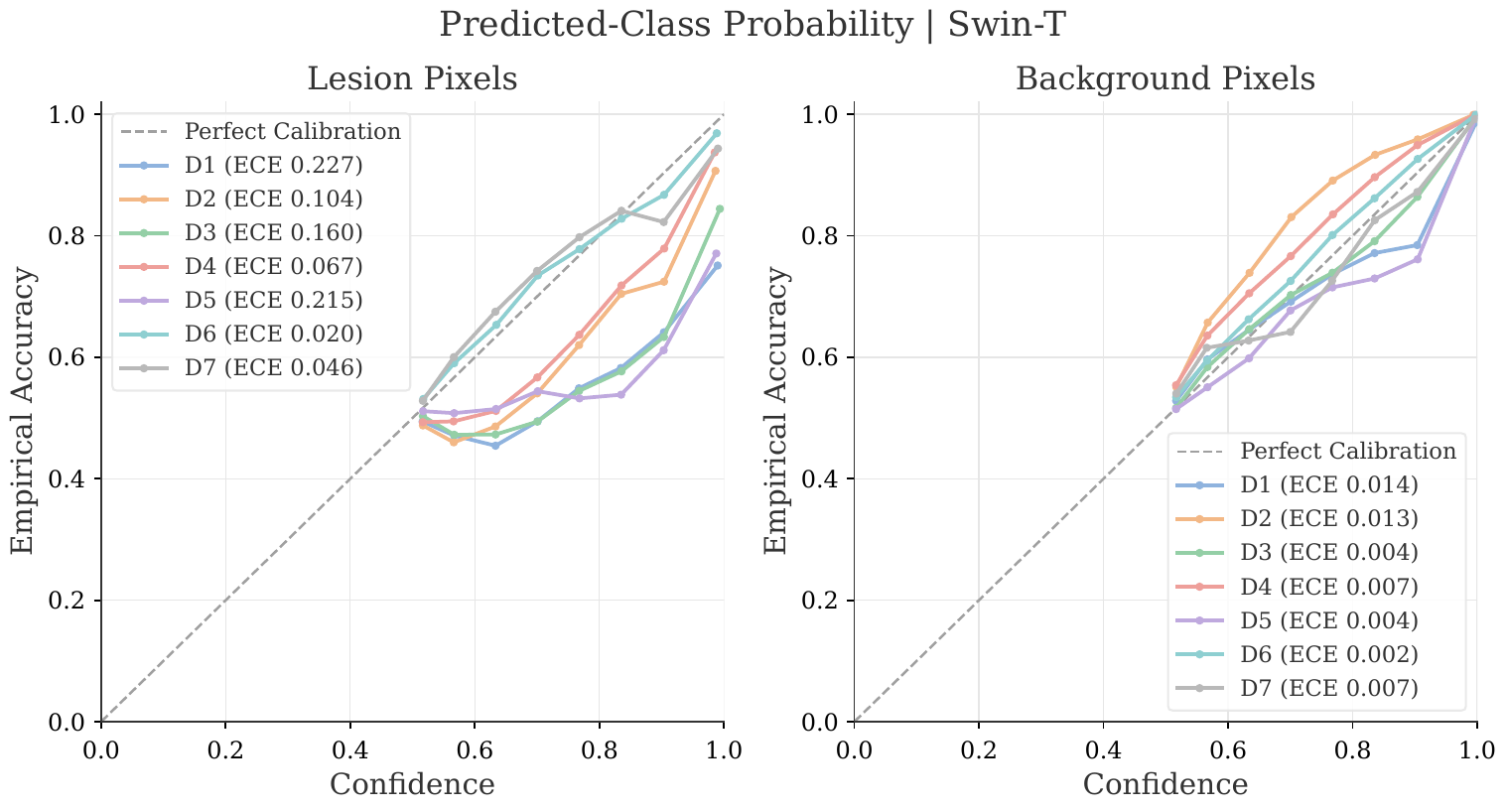}
        \caption{Predicted-class probability}
    \end{subfigure}
    \caption{Reliability diagrams for Swin-T.}
    \label{figS:rel-swin_t}
\end{figure}

\begin{figure}[!htbp]
    \centering
    \begin{subfigure}[t]{\figSuppHalf}
        \centering
        \includegraphics[width=\linewidth]{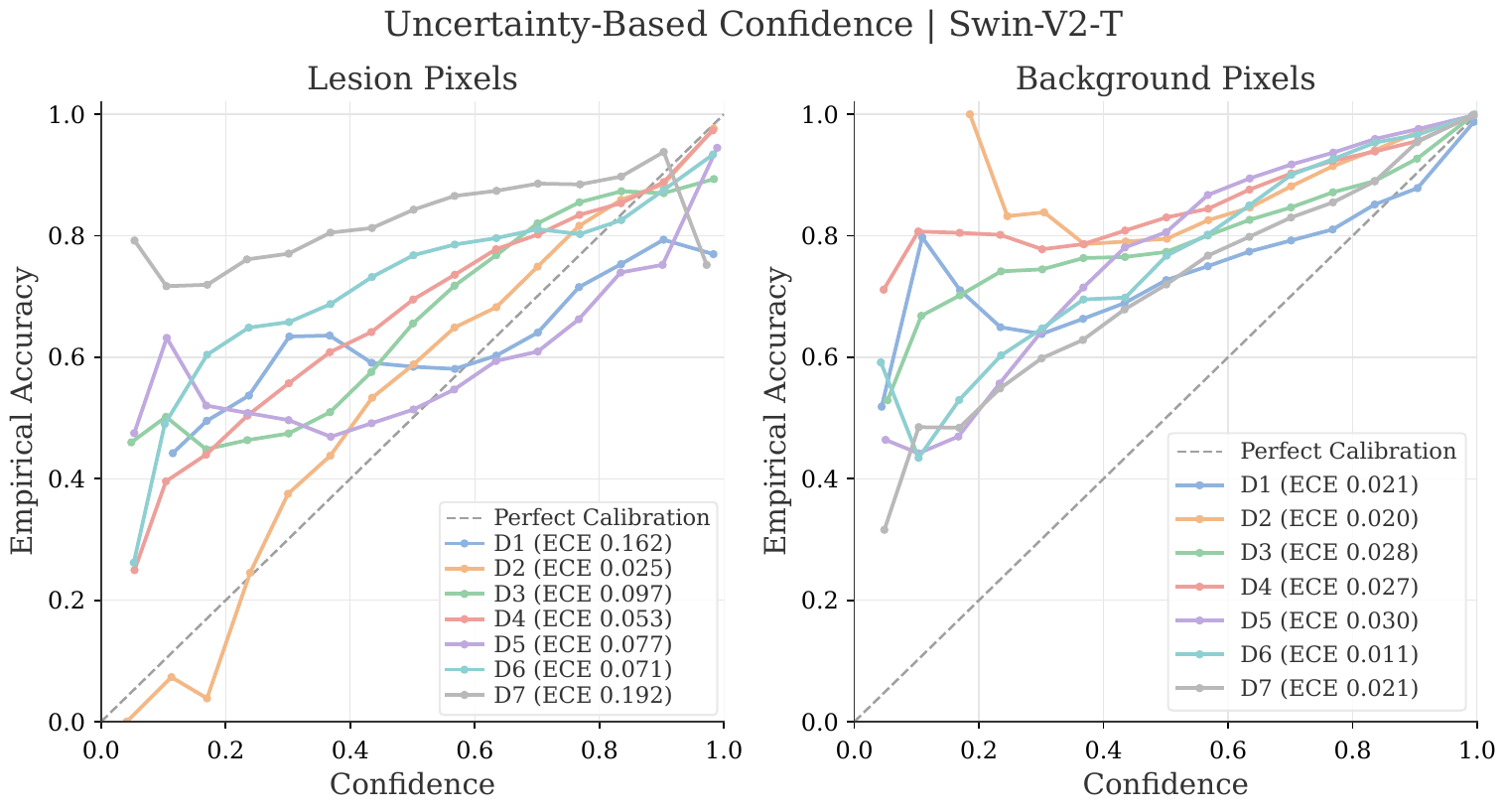}
        \caption{Uncertainty-based confidence}
    \end{subfigure}\quad
    \begin{subfigure}[t]{\figSuppHalf}
        \centering
        \includegraphics[width=\linewidth]{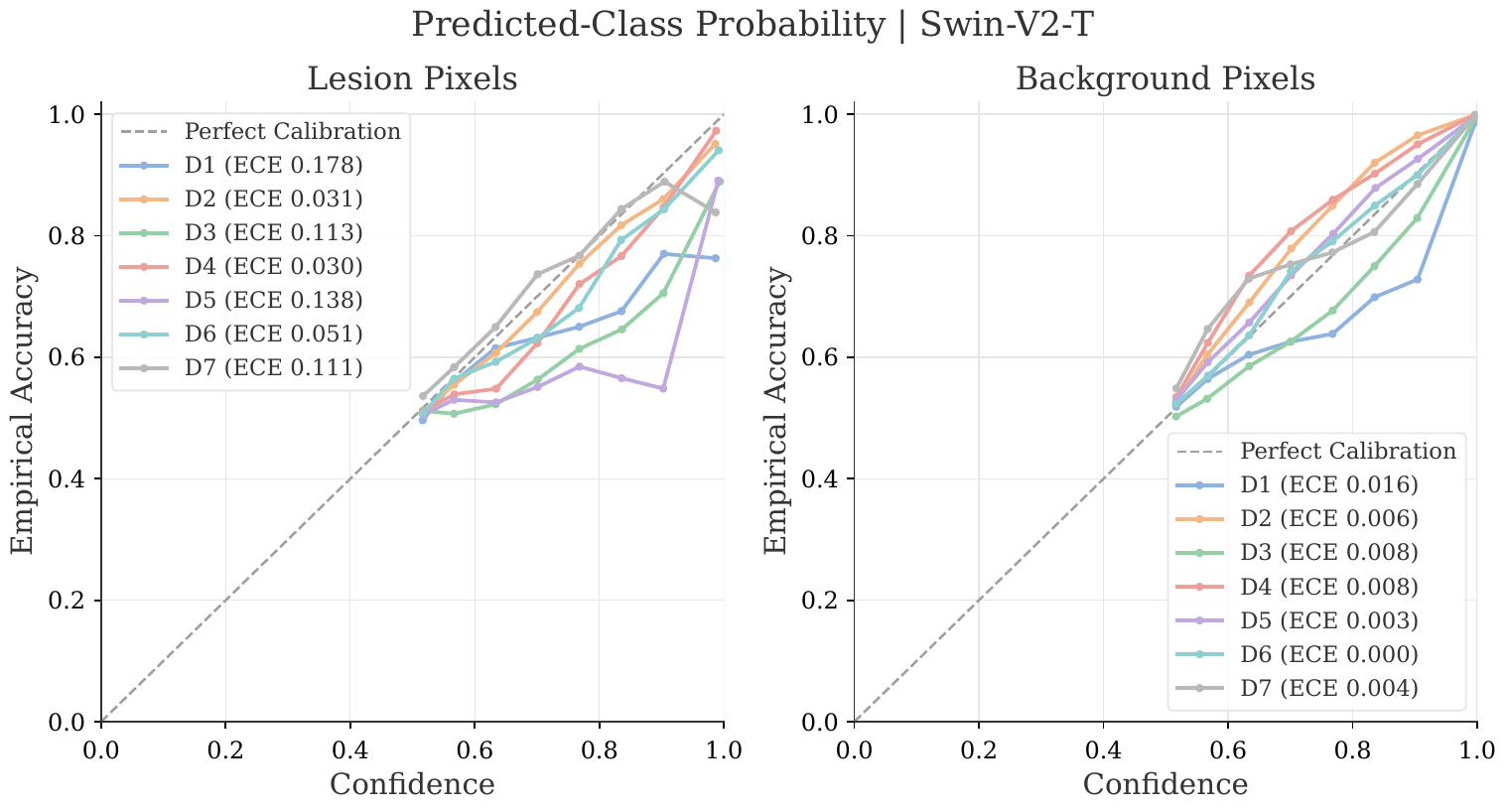}
        \caption{Predicted-class probability}
    \end{subfigure}
    \caption{Reliability diagrams for Swin-V2-T.}
    \label{figS:rel-swin_v2_t}
\end{figure}

\begin{figure}[!htbp]
    \centering
    \begin{subfigure}[t]{\figSuppHalf}
        \centering
        \includegraphics[width=\linewidth]{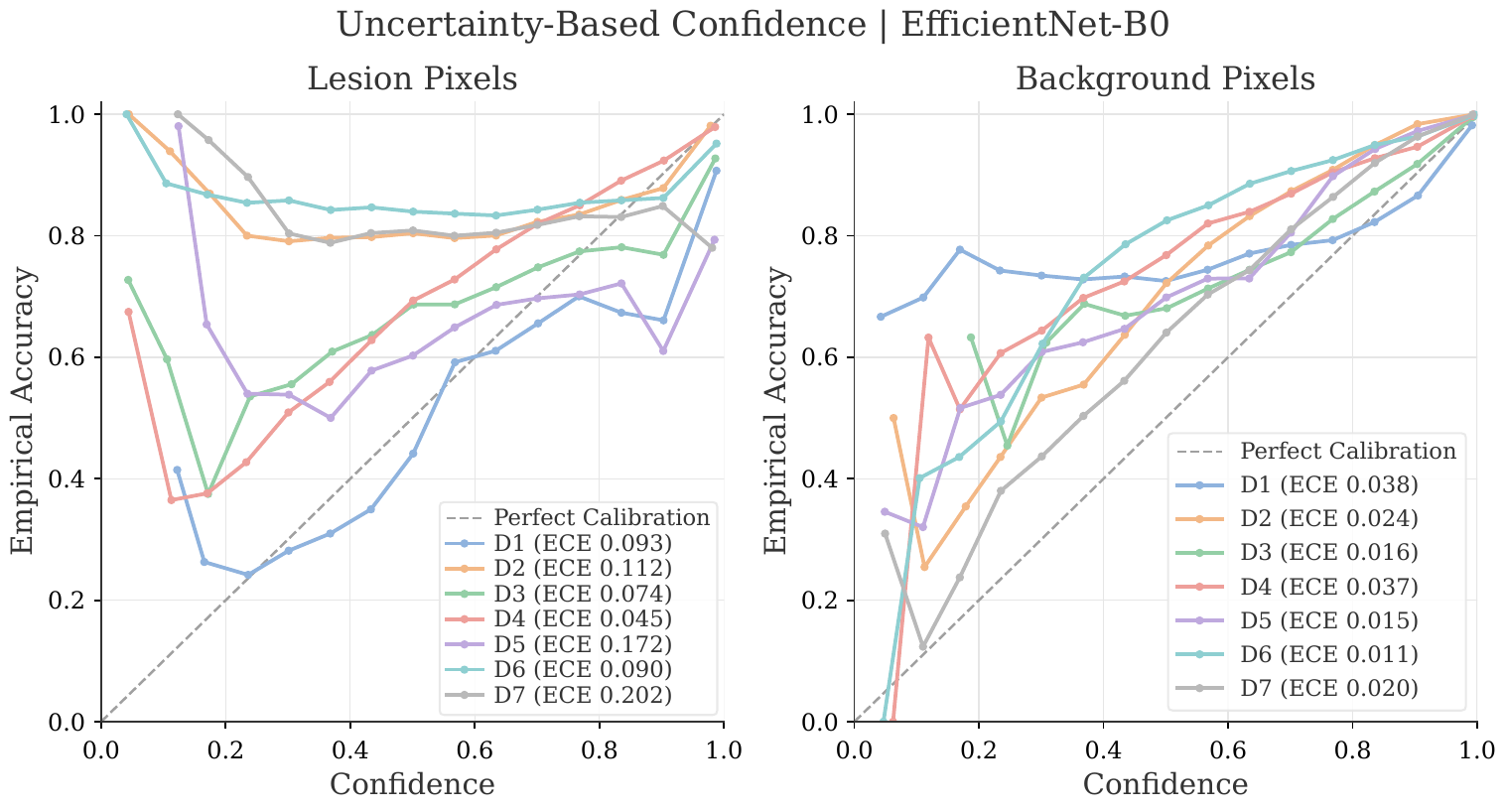}
        \caption{Uncertainty-based confidence}
    \end{subfigure}\quad
    \begin{subfigure}[t]{\figSuppHalf}
        \centering
        \includegraphics[width=\linewidth]{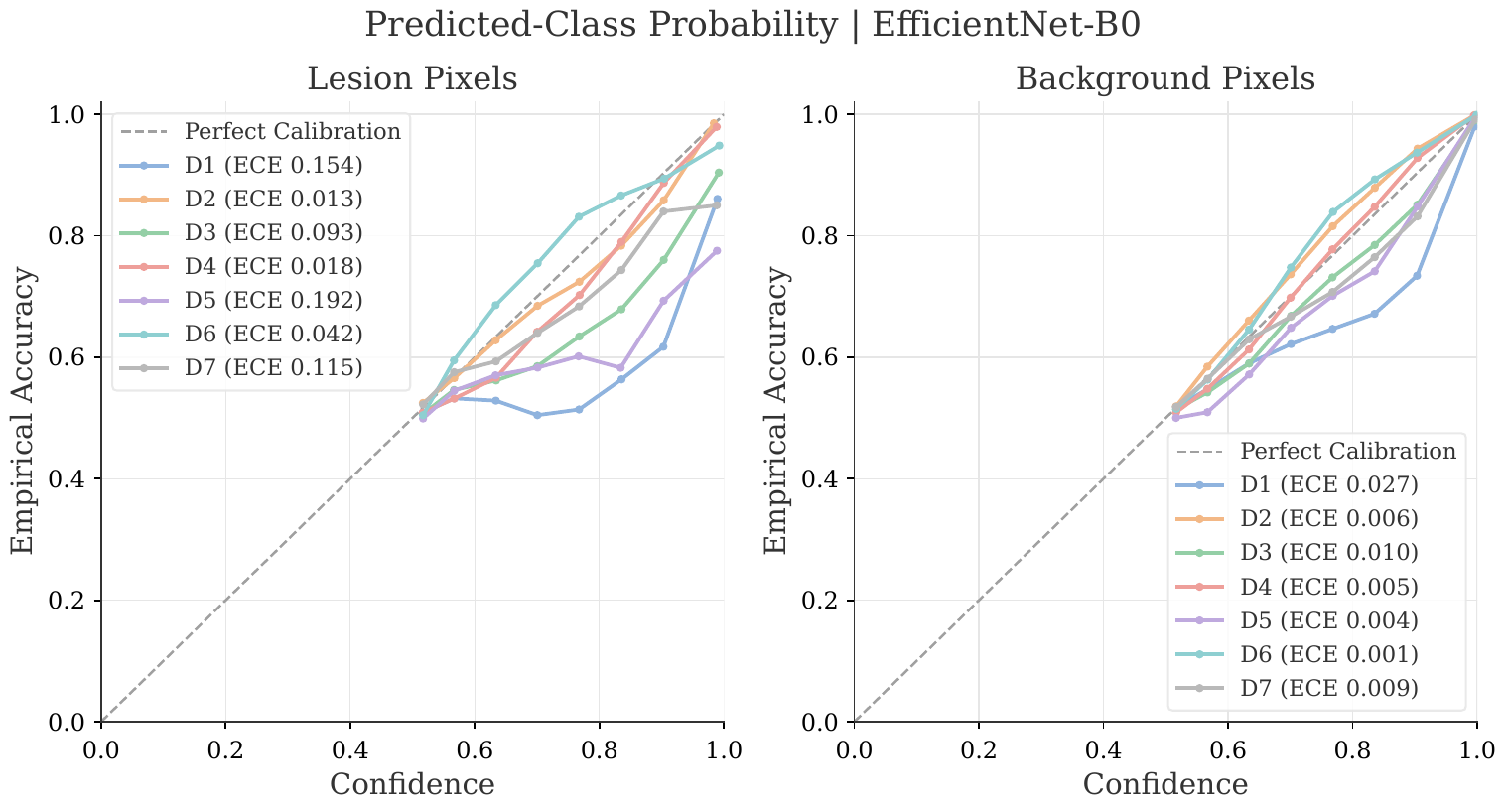}
        \caption{Predicted-class probability}
    \end{subfigure}
    \caption{Reliability diagrams for EfficientNet-B0.}
    \label{figS:rel-efficientnet_b0}
\end{figure}

\begin{figure}[!htbp]
    \centering
    \begin{subfigure}[t]{\figSuppHalf}
        \centering
        \includegraphics[width=\linewidth]{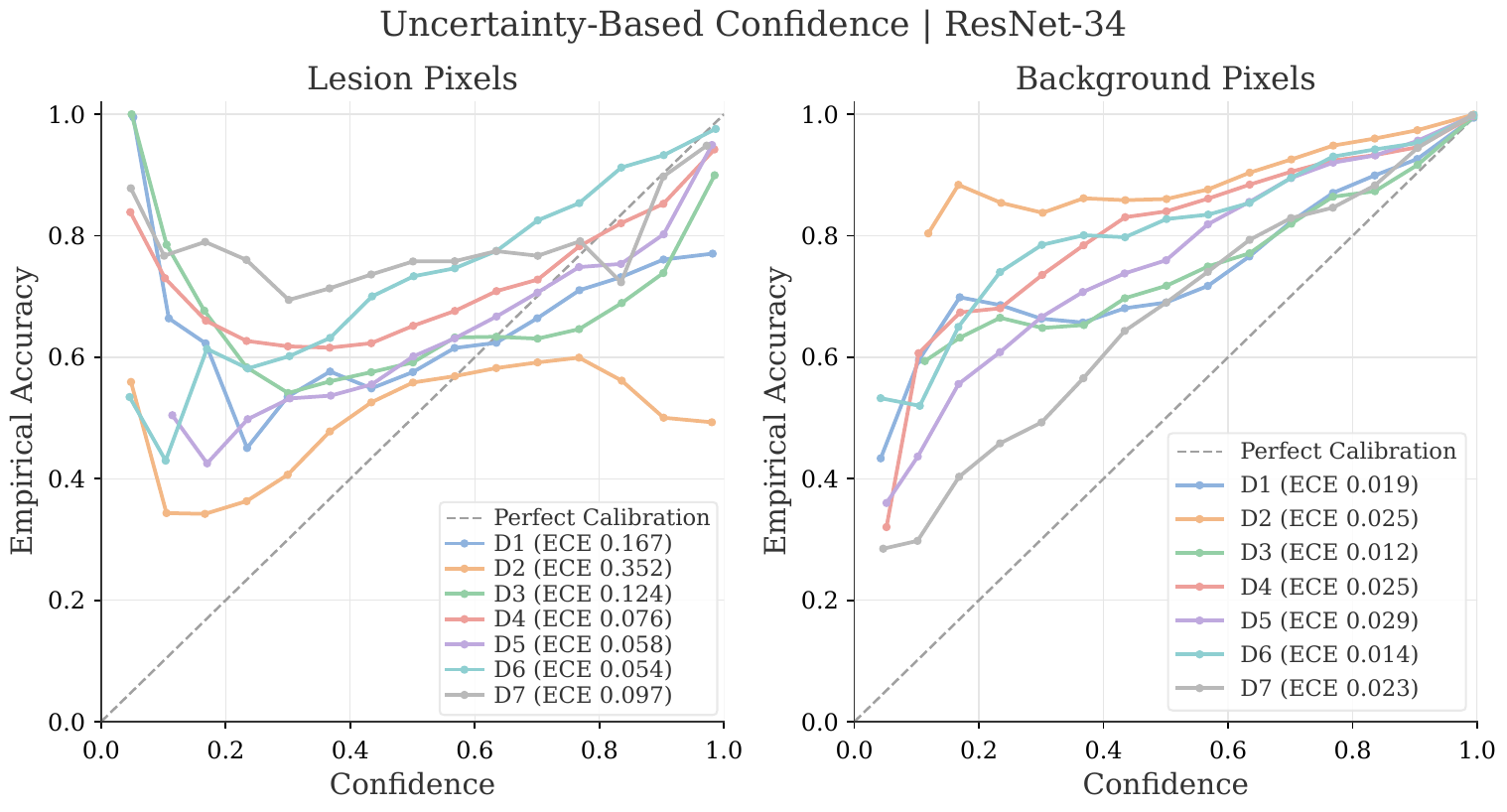}
        \caption{Uncertainty-based confidence}
    \end{subfigure}\quad
    \begin{subfigure}[t]{\figSuppHalf}
        \centering
        \includegraphics[width=\linewidth]{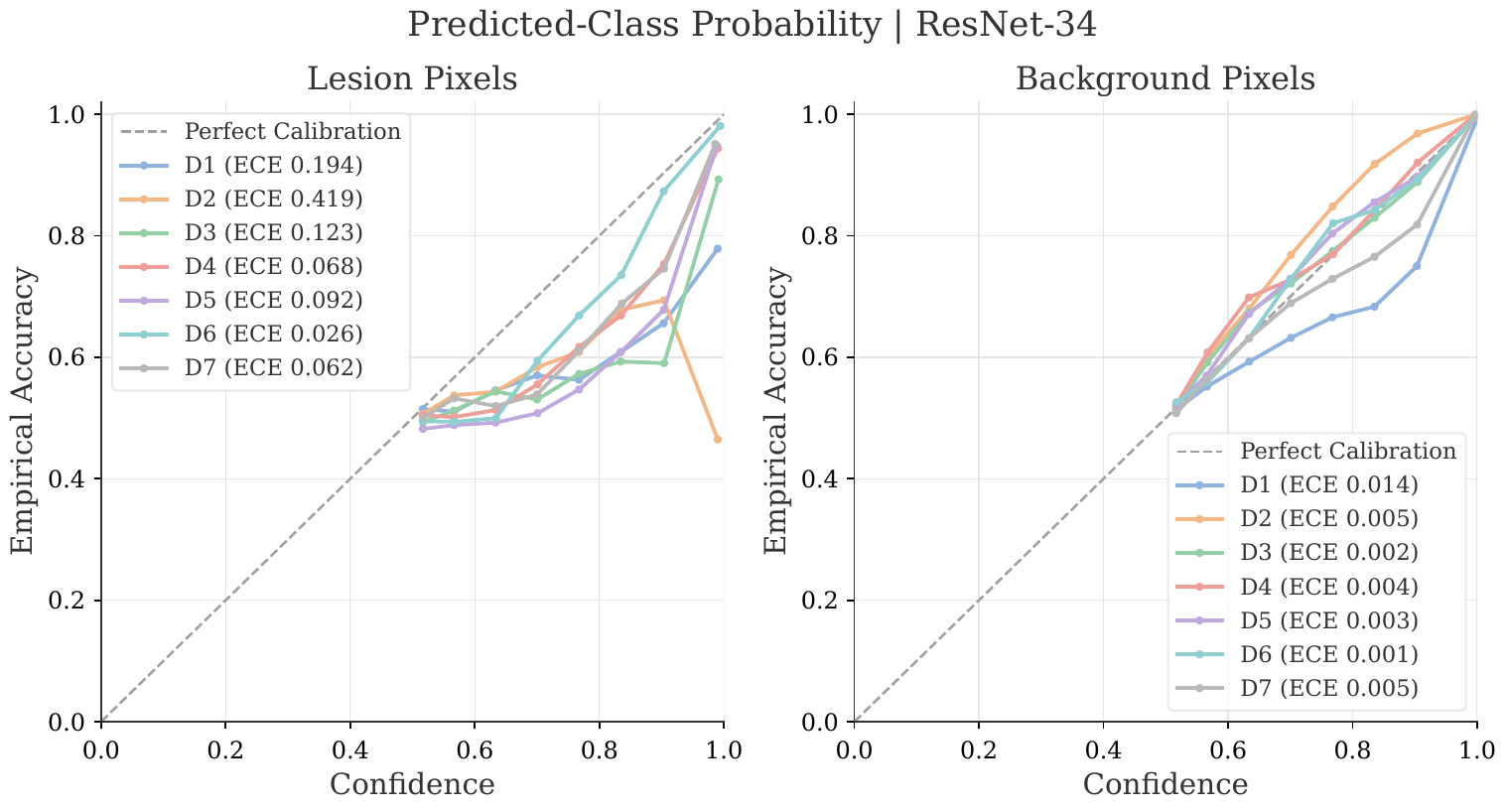}
        \caption{Predicted-class probability}
    \end{subfigure}
    \caption{Reliability diagrams for ResNet-34.}
    \label{figS:rel-resnet34}
\end{figure}

\begin{figure}[!htbp]
    \centering
    \begin{subfigure}[t]{\figSuppHalf}
        \centering
        \includegraphics[width=\linewidth]{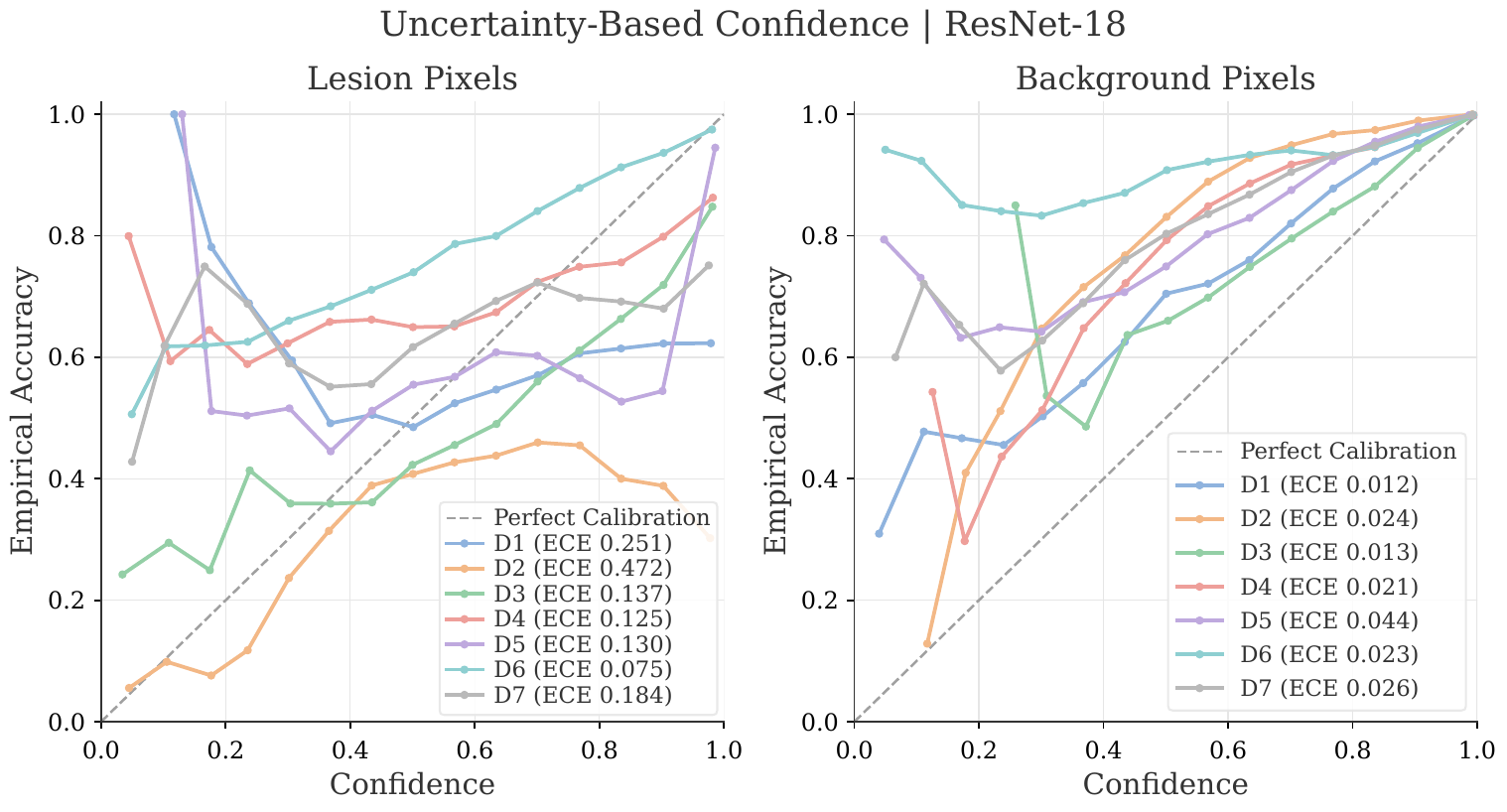}
        \caption{Uncertainty-based confidence}
    \end{subfigure}\quad
    \begin{subfigure}[t]{\figSuppHalf}
        \centering
        \includegraphics[width=\linewidth]{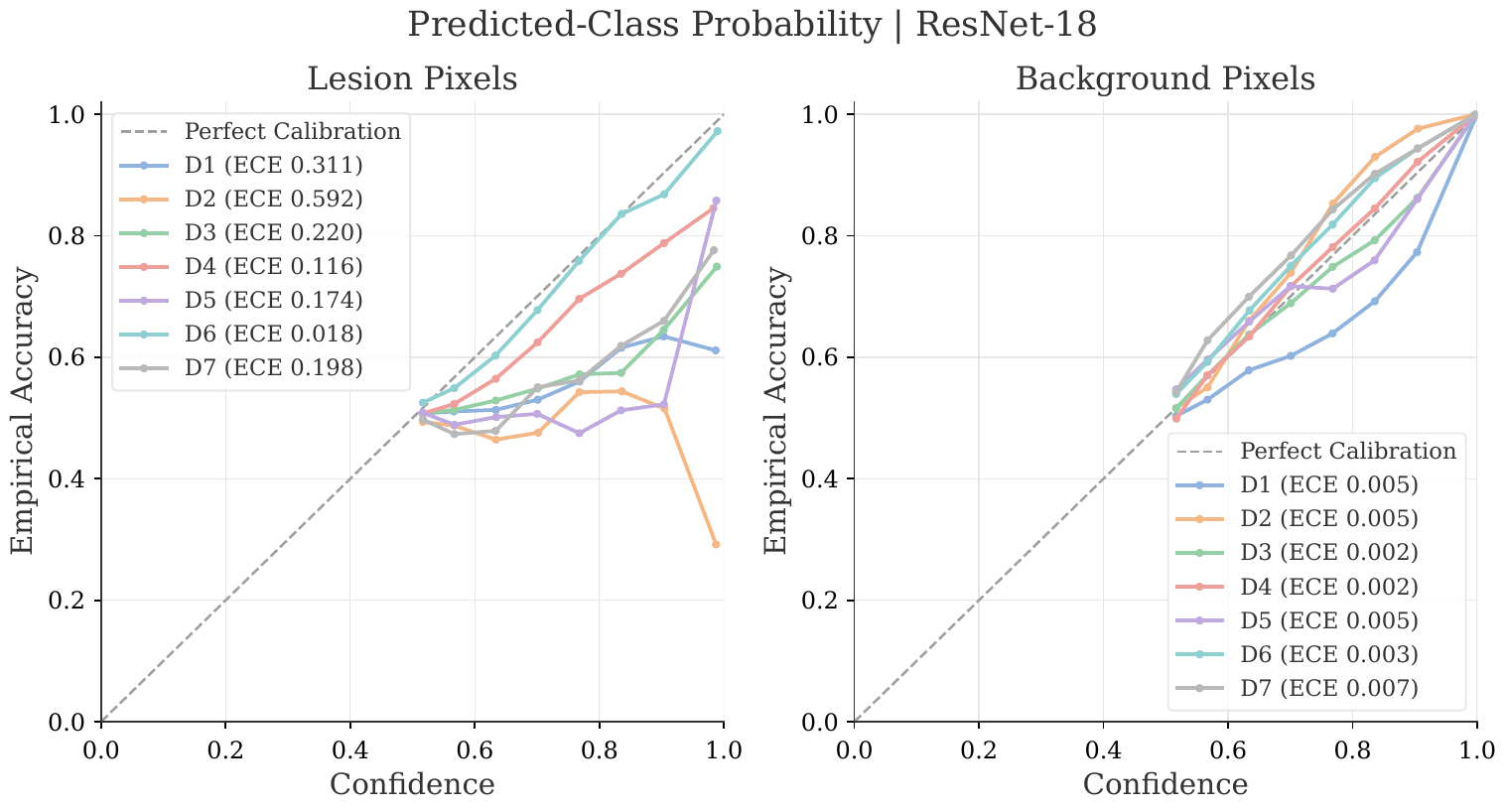}
        \caption{Predicted-class probability}
    \end{subfigure}
    \caption{Reliability diagrams for ResNet-18.}
    \label{figS:rel-resnet18}
\end{figure}

Reliability diagrams of the C2F model for lesion and background pixels with both confidence scores, for the six backbones not shown in Fig.~\ref{fig:calibration} (Figs.~\ref{figS:rel-convnext_tiny}--\ref{figS:rel-resnet18}).

\subsection{Uncertainty-Based Rejection Curves}
\label{supp:rejection}

\begin{figure}[!htbp]
    \centering
    \begin{subfigure}[t]{0.24\linewidth}
        \centering
        \includegraphics[width=\linewidth]{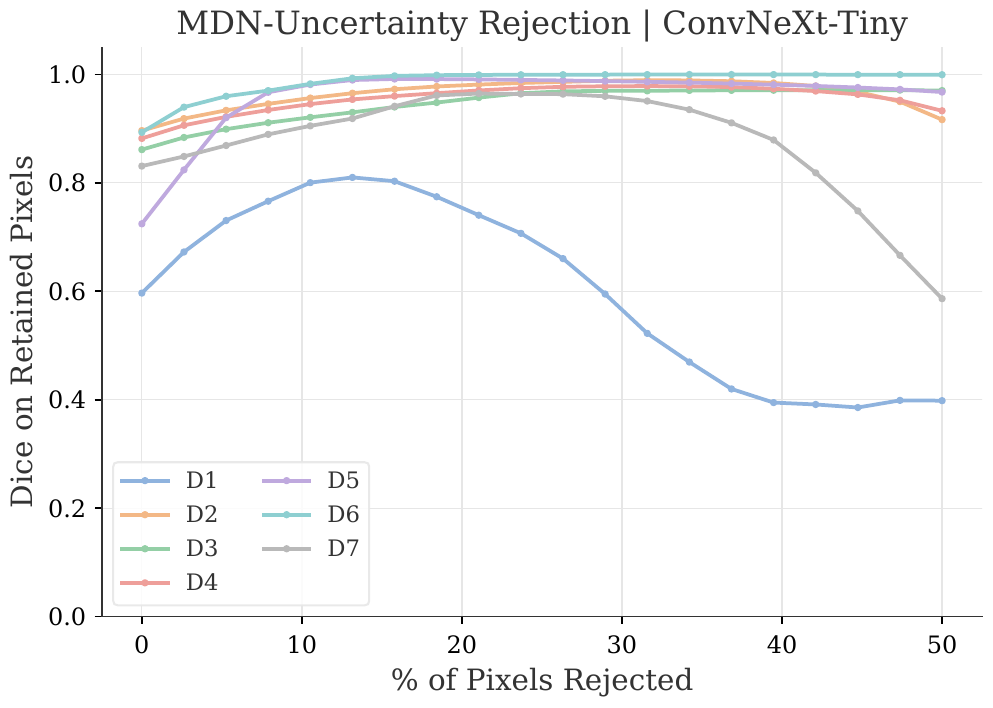}
        \caption{Epistemic-uncertainty ranking: Dice}
    \end{subfigure}\hfill
    \begin{subfigure}[t]{0.24\linewidth}
        \centering
        \includegraphics[width=\linewidth]{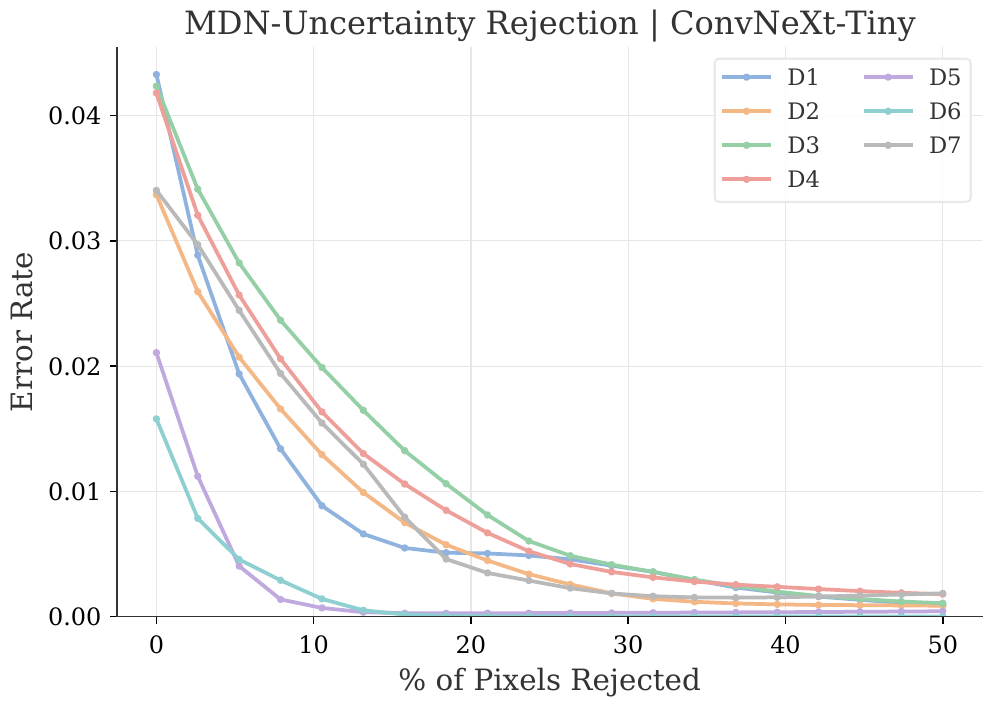}
        \caption{Epistemic-uncertainty ranking: error rate}
    \end{subfigure}\hfill
    \begin{subfigure}[t]{0.24\linewidth}
        \centering
        \includegraphics[width=\linewidth]{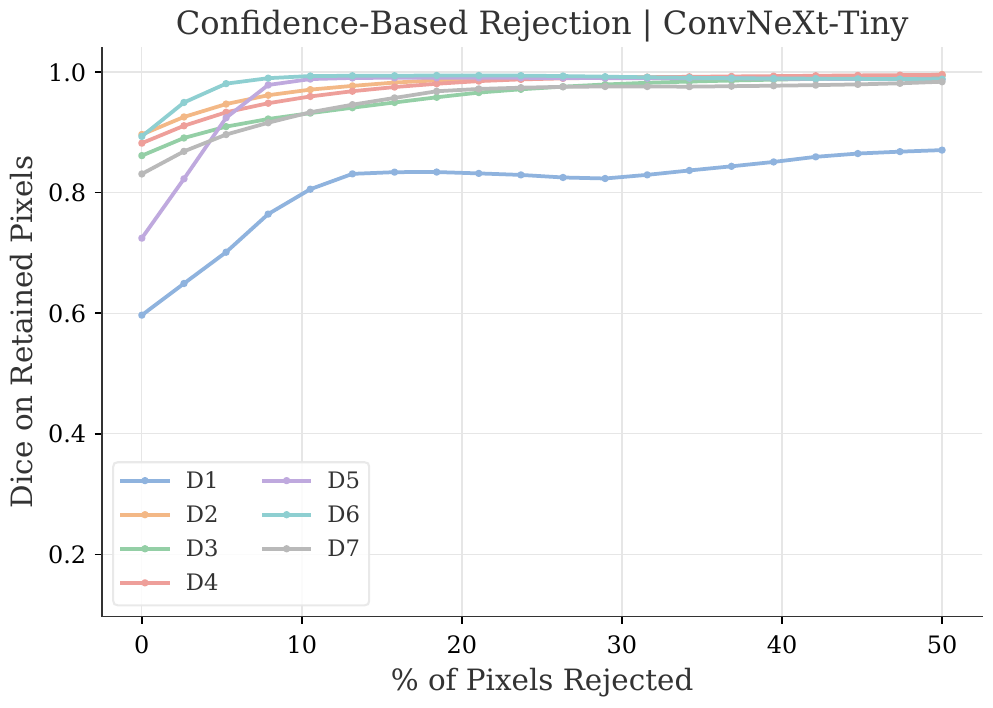}
        \caption{Confidence ranking: Dice}
    \end{subfigure}\hfill
    \begin{subfigure}[t]{0.24\linewidth}
        \centering
        \includegraphics[width=\linewidth]{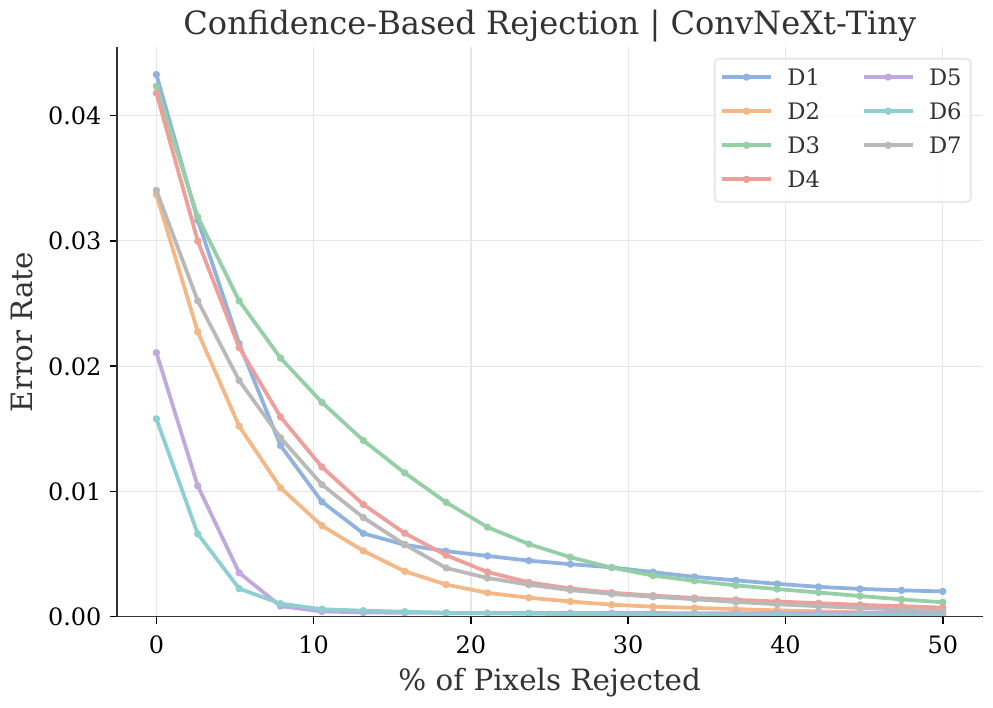}
        \caption{Confidence ranking: error rate}
    \end{subfigure}
    \caption{Uncertainty-based rejection curves for ConvNeXt-Tiny.}
    \label{figS:rej-convnext_tiny}
\end{figure}

\begin{figure}[!htbp]
    \centering
    \begin{subfigure}[t]{0.24\linewidth}
        \centering
        \includegraphics[width=\linewidth]{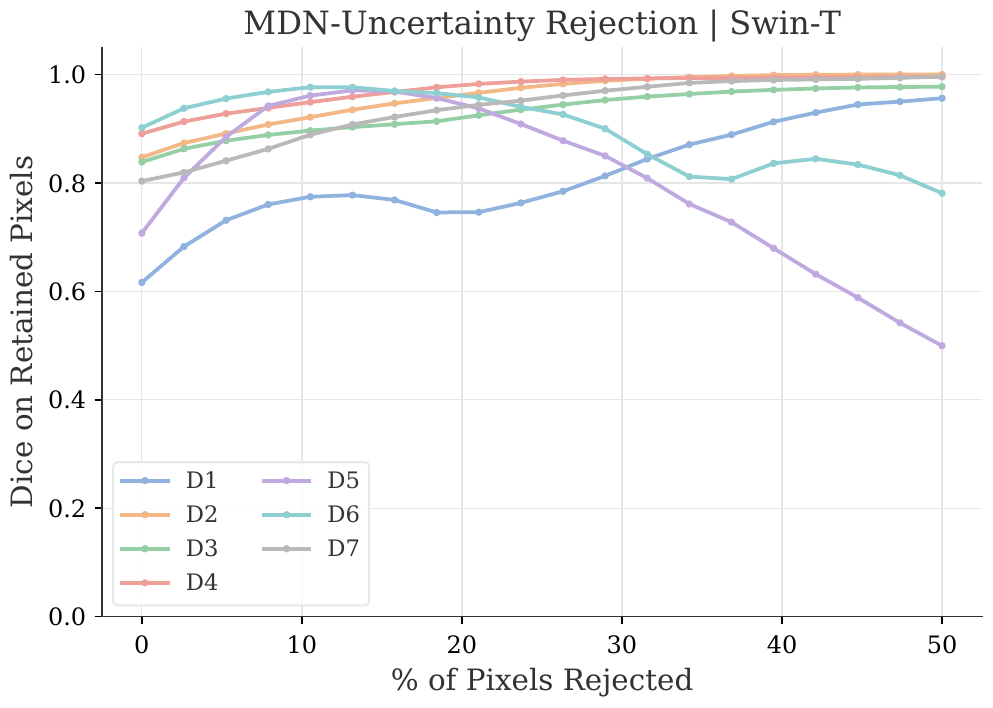}
        \caption{Epistemic-uncertainty ranking: Dice}
    \end{subfigure}\hfill
    \begin{subfigure}[t]{0.24\linewidth}
        \centering
        \includegraphics[width=\linewidth]{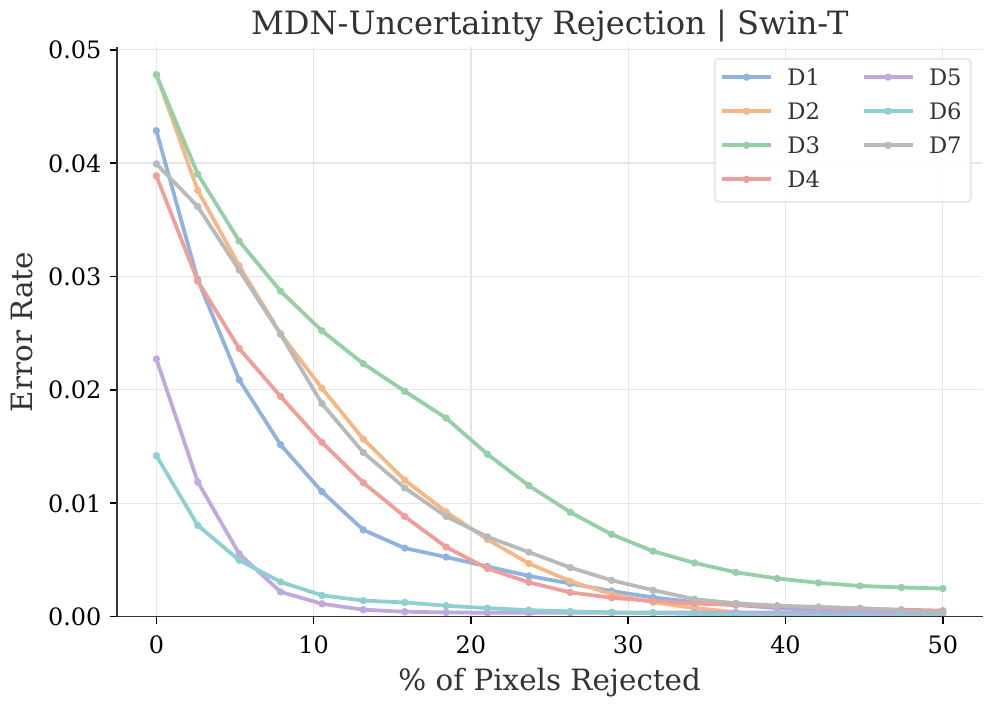}
        \caption{Epistemic-uncertainty ranking: error rate}
    \end{subfigure}\hfill
    \begin{subfigure}[t]{0.24\linewidth}
        \centering
        \includegraphics[width=\linewidth]{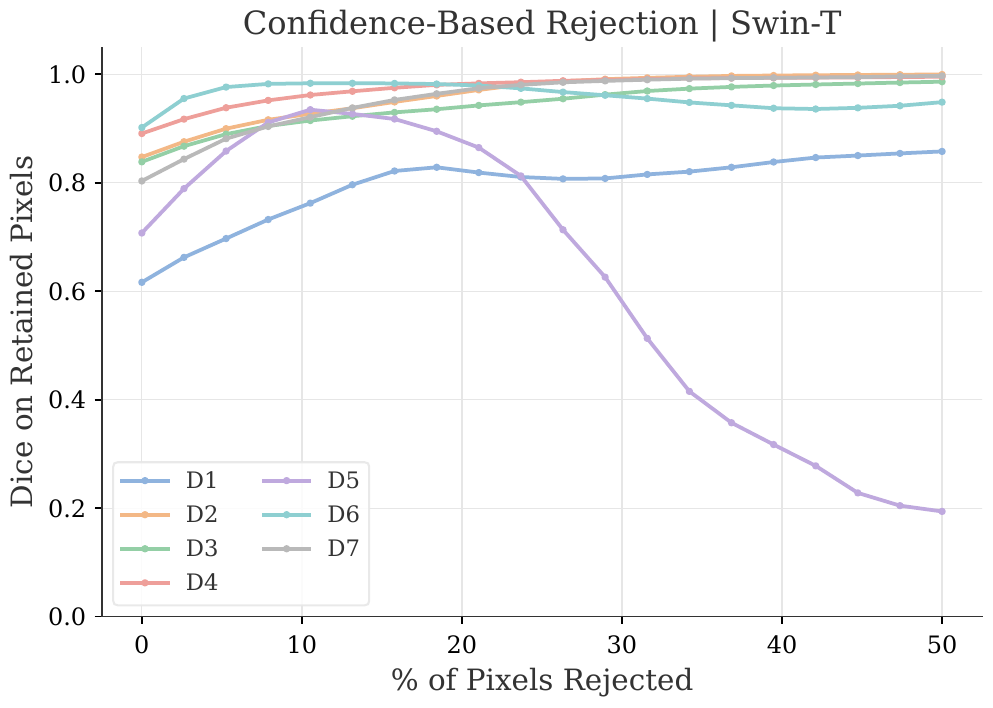}
        \caption{Confidence ranking: Dice}
    \end{subfigure}\hfill
    \begin{subfigure}[t]{0.24\linewidth}
        \centering
        \includegraphics[width=\linewidth]{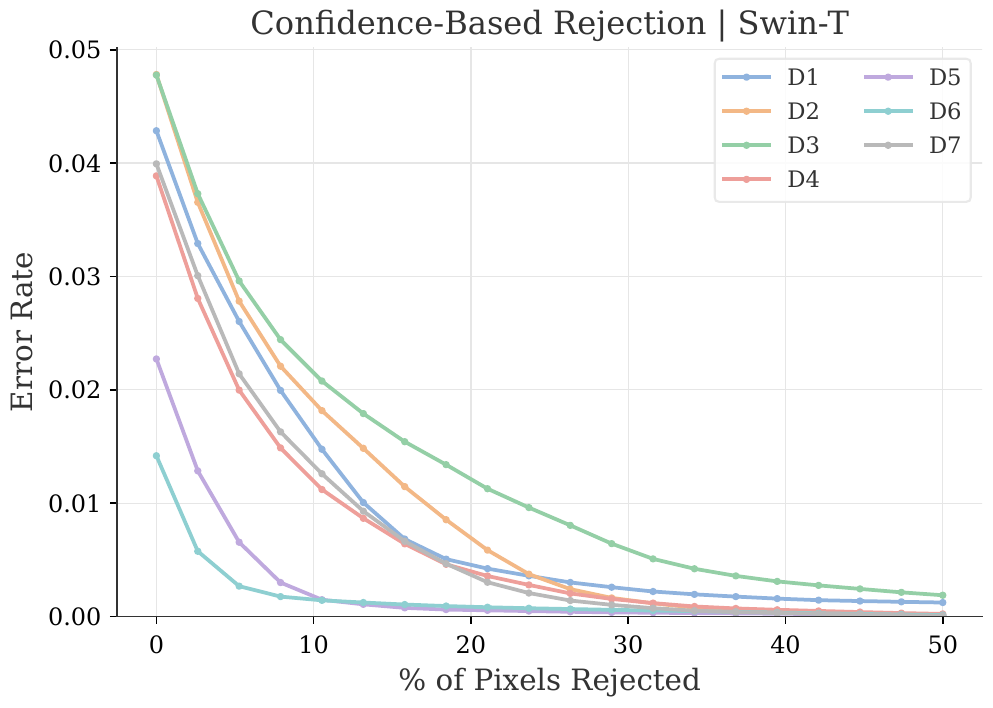}
        \caption{Confidence ranking: error rate}
    \end{subfigure}
    \caption{Uncertainty-based rejection curves for Swin-T.}
    \label{figS:rej-swin_t}
\end{figure}

\begin{figure}[!htbp]
    \centering
    \begin{subfigure}[t]{0.24\linewidth}
        \centering
        \includegraphics[width=\linewidth]{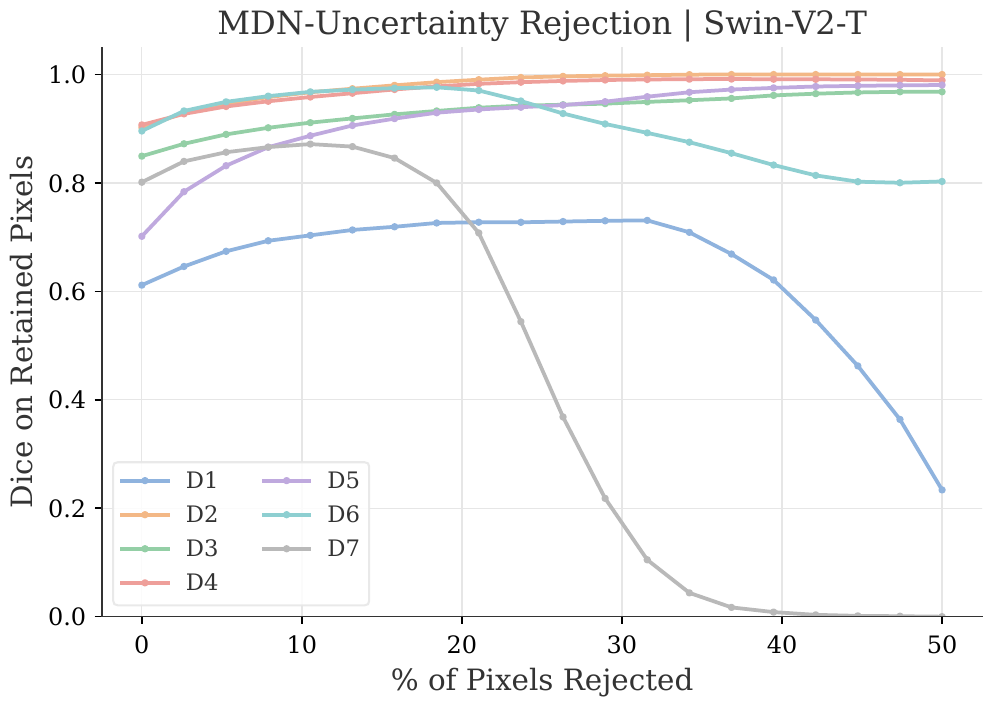}
        \caption{Epistemic-uncertainty ranking: Dice}
    \end{subfigure}\hfill
    \begin{subfigure}[t]{0.24\linewidth}
        \centering
        \includegraphics[width=\linewidth]{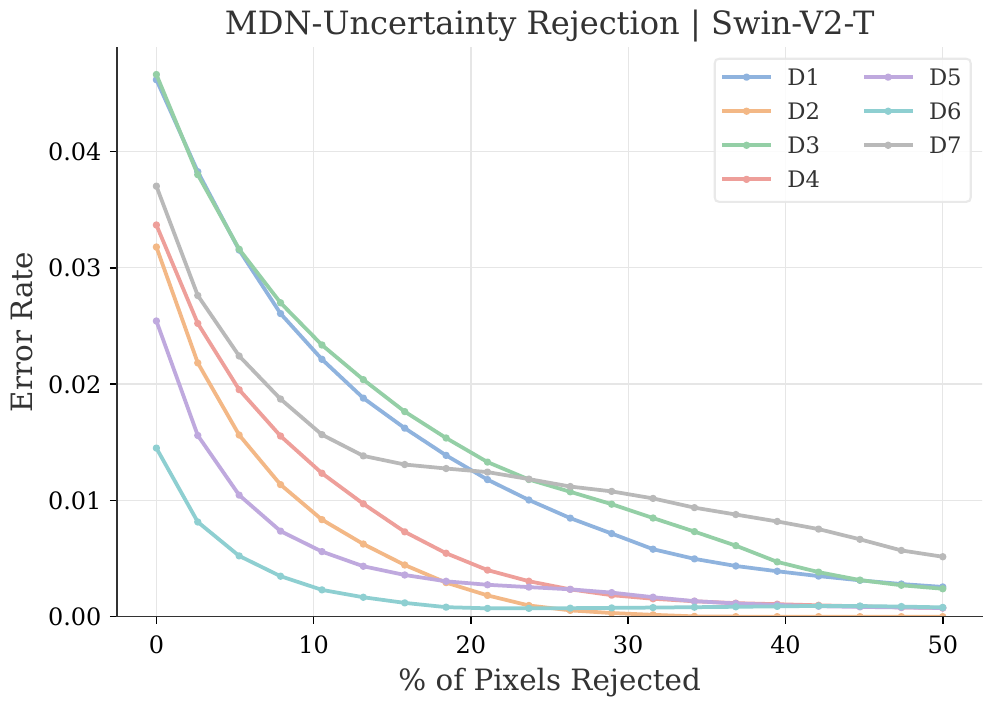}
        \caption{Epistemic-uncertainty ranking: error rate}
    \end{subfigure}\hfill
    \begin{subfigure}[t]{0.24\linewidth}
        \centering
        \includegraphics[width=\linewidth]{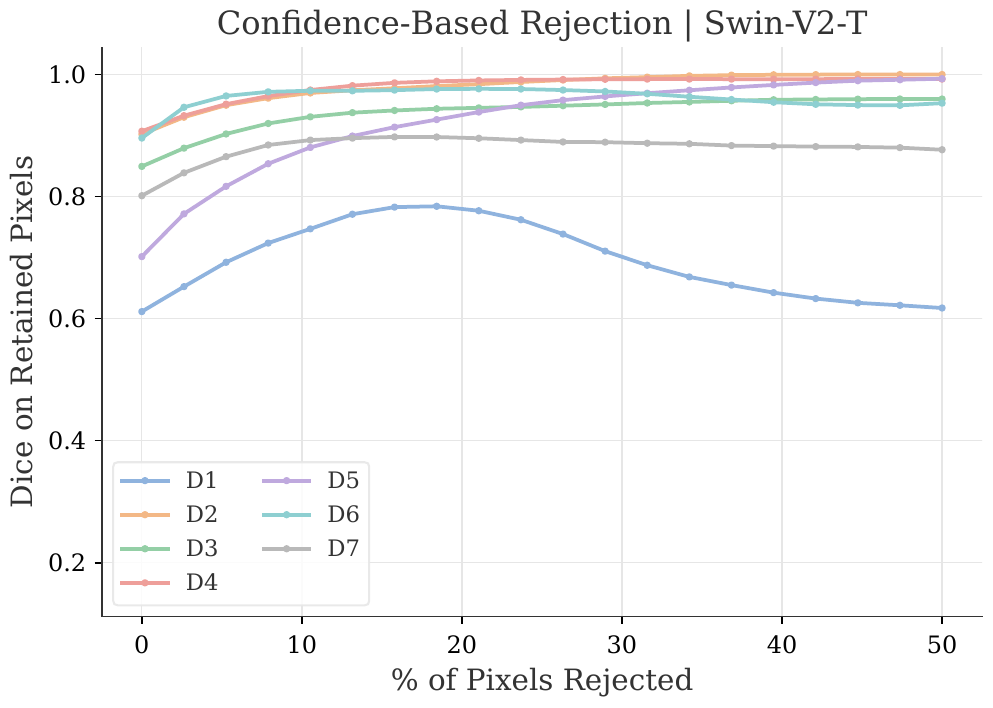}
        \caption{Confidence ranking: Dice}
    \end{subfigure}\hfill
    \begin{subfigure}[t]{0.24\linewidth}
        \centering
        \includegraphics[width=\linewidth]{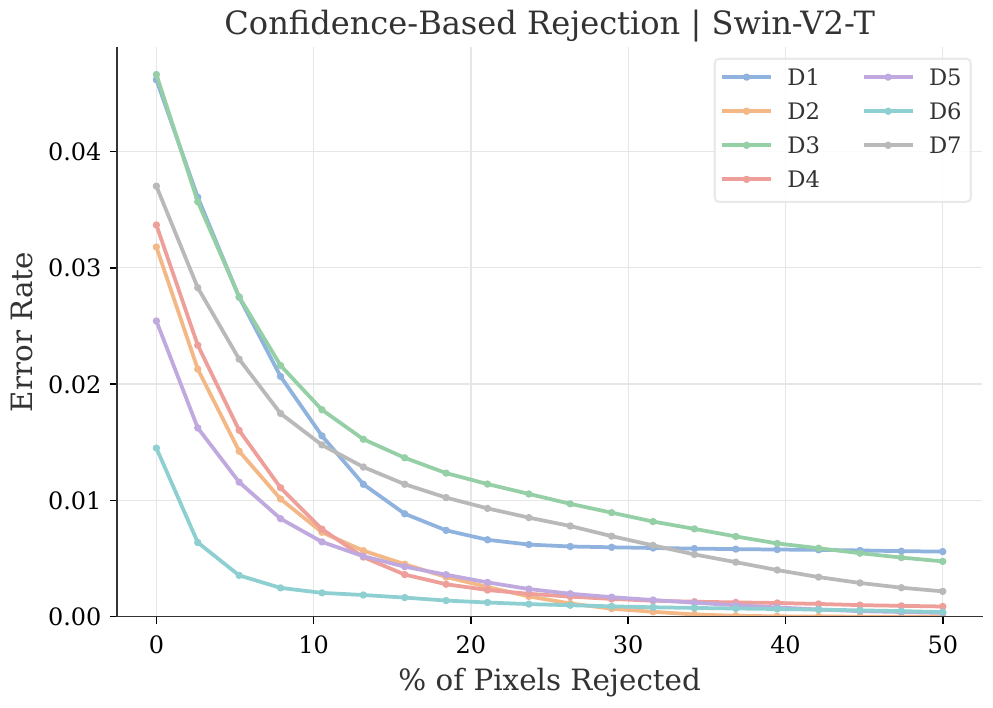}
        \caption{Confidence ranking: error rate}
    \end{subfigure}
    \caption{Uncertainty-based rejection curves for Swin-V2-T.}
    \label{figS:rej-swin_v2_t}
\end{figure}

\begin{figure}[!htbp]
    \centering
    \begin{subfigure}[t]{0.24\linewidth}
        \centering
        \includegraphics[width=\linewidth]{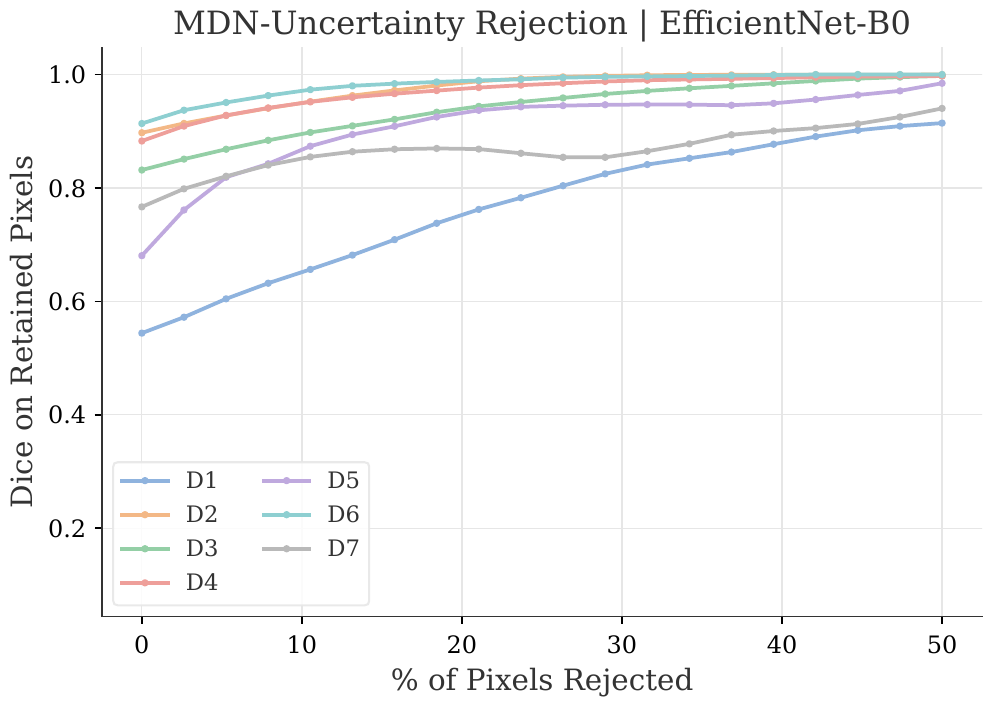}
        \caption{Epistemic-uncertainty ranking: Dice}
    \end{subfigure}\hfill
    \begin{subfigure}[t]{0.24\linewidth}
        \centering
        \includegraphics[width=\linewidth]{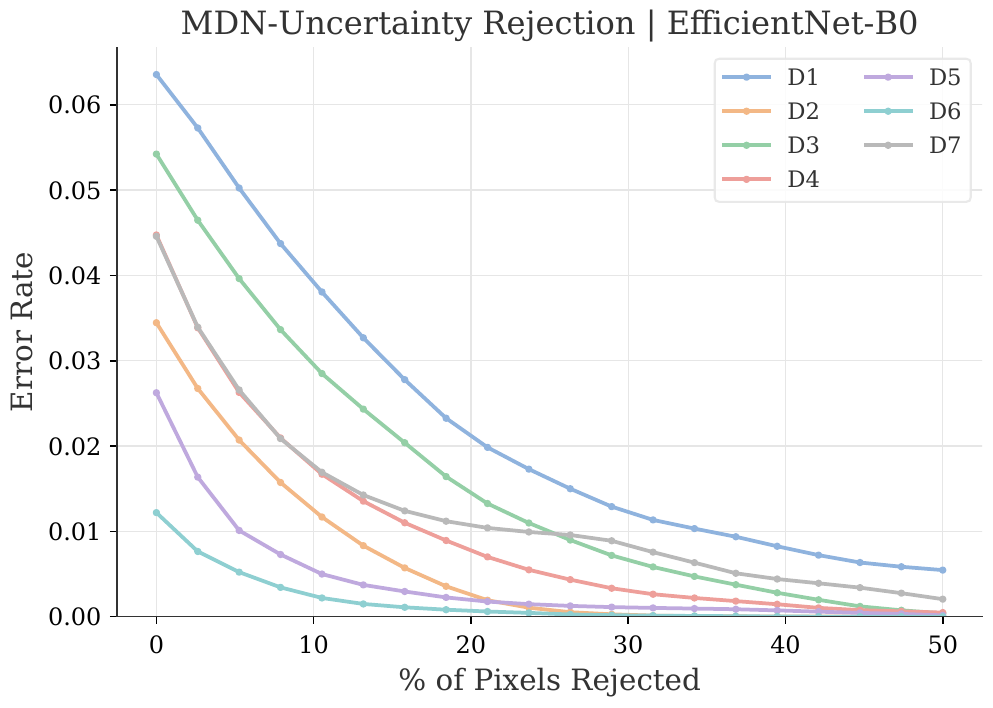}
        \caption{Epistemic-uncertainty ranking: error rate}
    \end{subfigure}\hfill
    \begin{subfigure}[t]{0.24\linewidth}
        \centering
        \includegraphics[width=\linewidth]{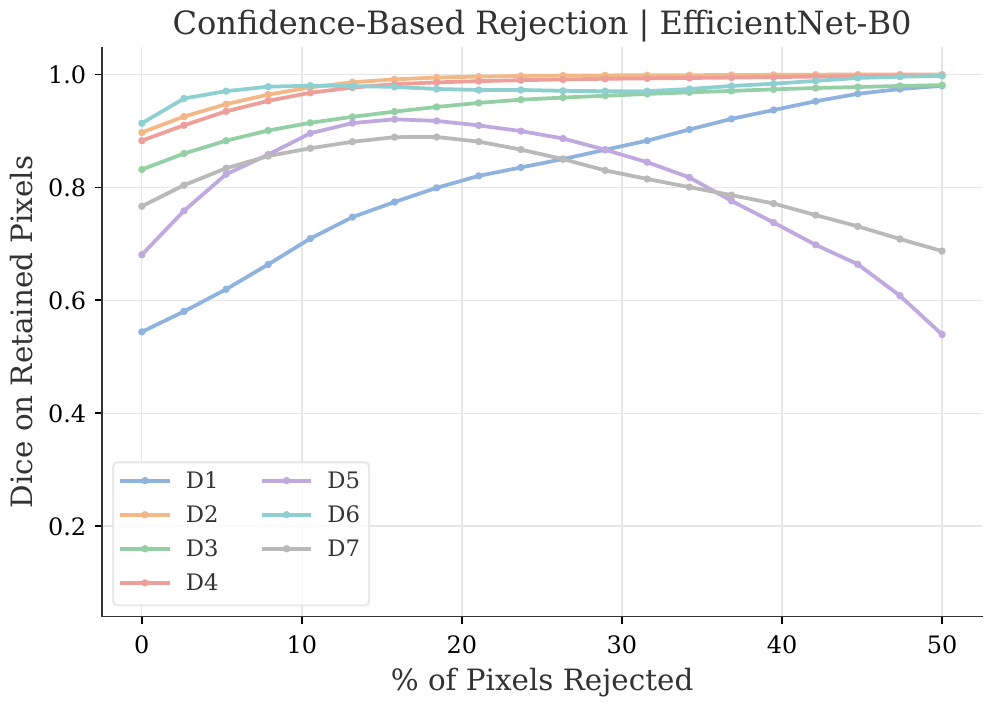}
        \caption{Confidence ranking: Dice}
    \end{subfigure}\hfill
    \begin{subfigure}[t]{0.24\linewidth}
        \centering
        \includegraphics[width=\linewidth]{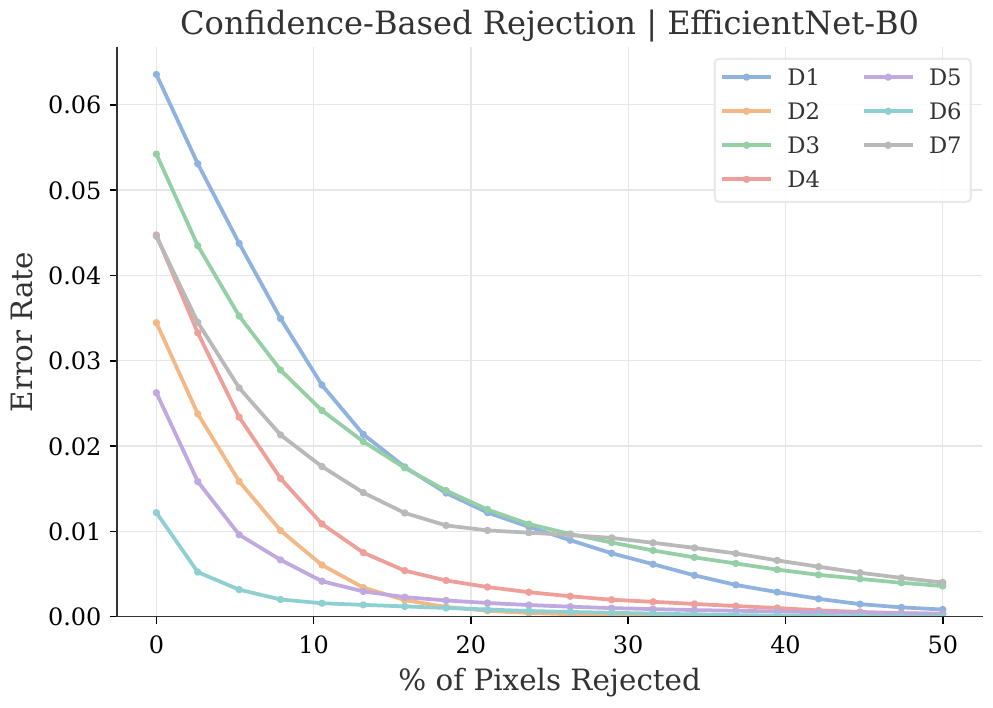}
        \caption{Confidence ranking: error rate}
    \end{subfigure}
    \caption{Uncertainty-based rejection curves for EfficientNet-B0.}
    \label{figS:rej-efficientnet_b0}
\end{figure}

\begin{figure}[!htbp]
    \centering
    \begin{subfigure}[t]{0.24\linewidth}
        \centering
        \includegraphics[width=\linewidth]{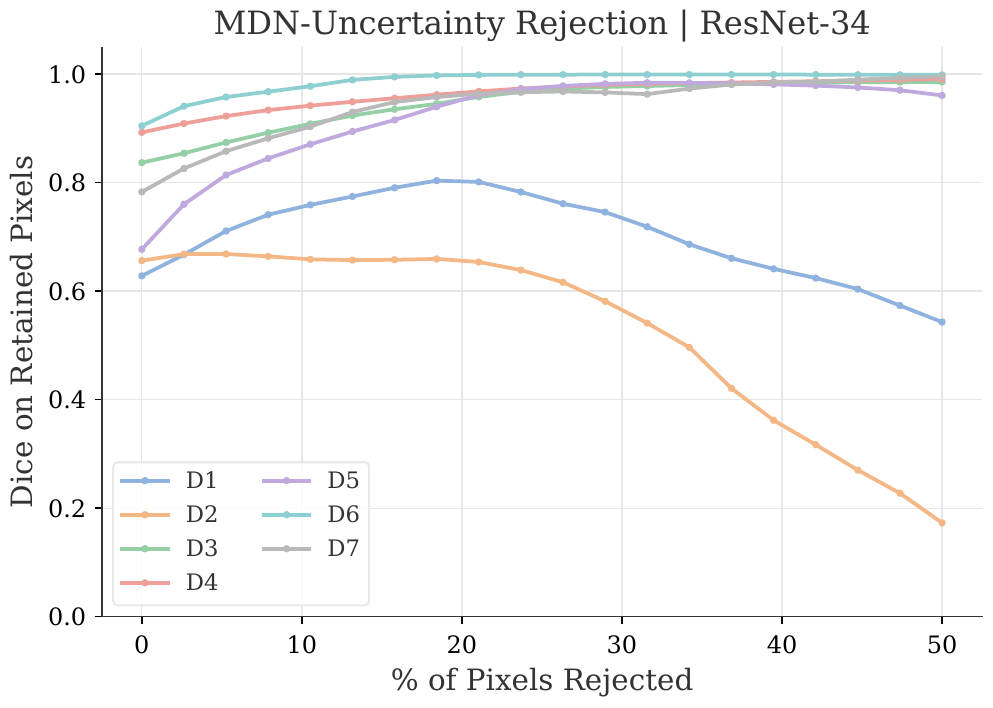}
        \caption{Epistemic-uncertainty ranking: Dice}
    \end{subfigure}\hfill
    \begin{subfigure}[t]{0.24\linewidth}
        \centering
        \includegraphics[width=\linewidth]{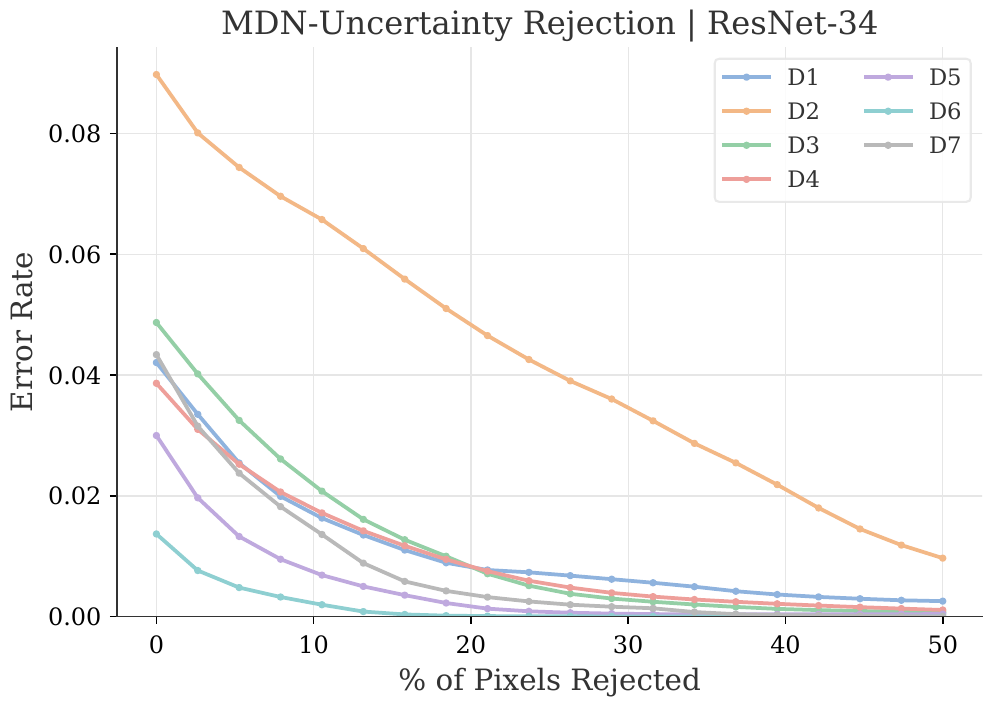}
        \caption{Epistemic-uncertainty ranking: error rate}
    \end{subfigure}\hfill
    \begin{subfigure}[t]{0.24\linewidth}
        \centering
        \includegraphics[width=\linewidth]{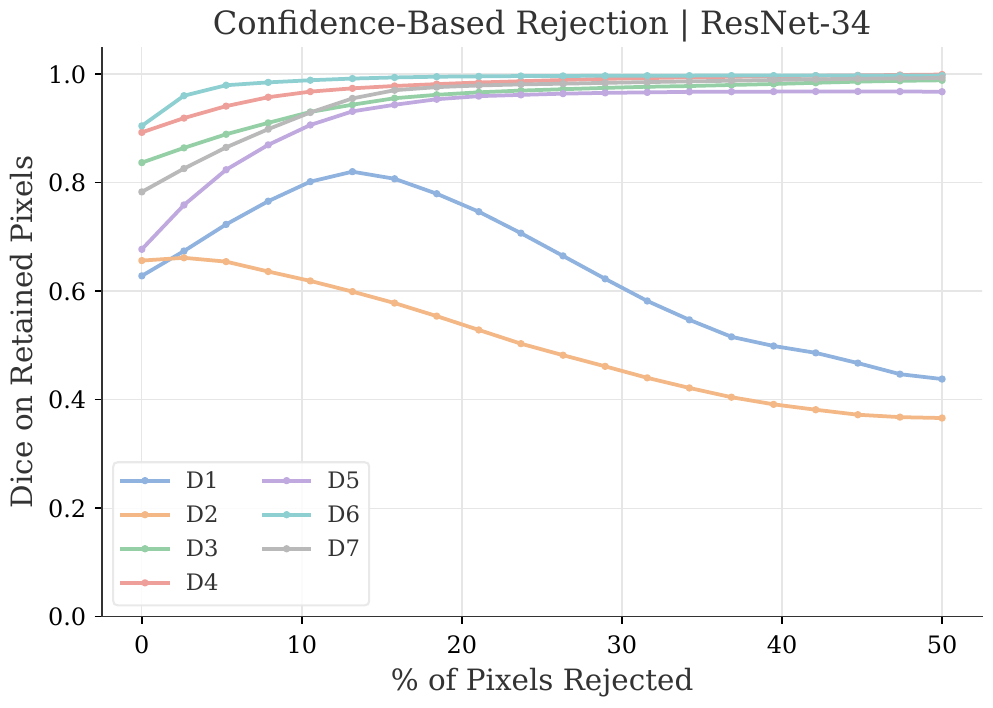}
        \caption{Confidence ranking: Dice}
    \end{subfigure}\hfill
    \begin{subfigure}[t]{0.24\linewidth}
        \centering
        \includegraphics[width=\linewidth]{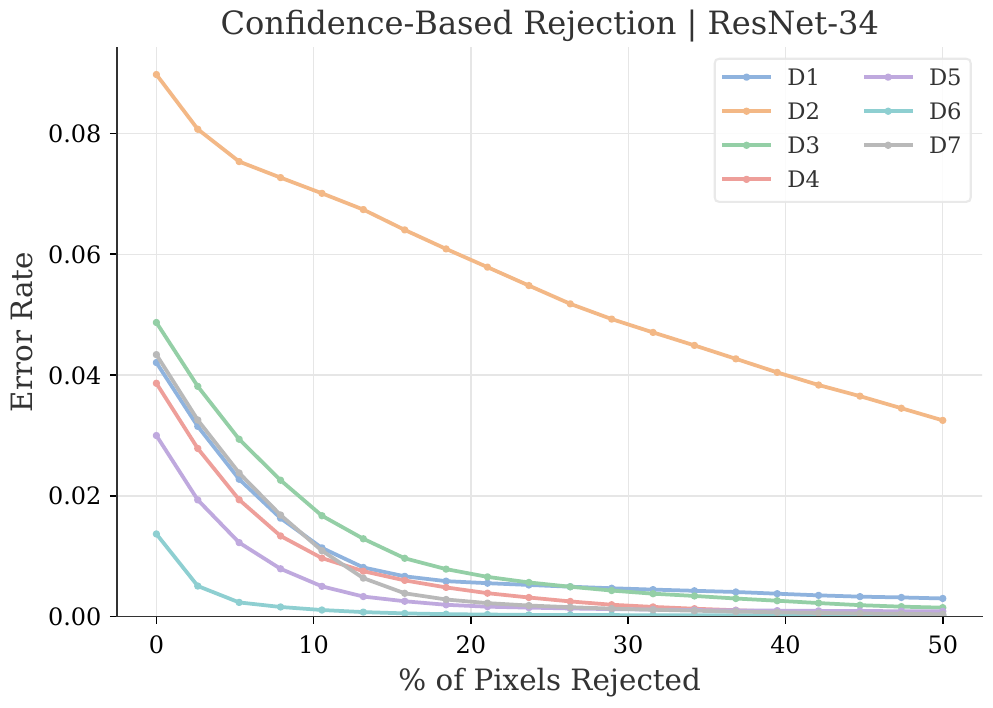}
        \caption{Confidence ranking: error rate}
    \end{subfigure}
    \caption{Uncertainty-based rejection curves for ResNet-34.}
    \label{figS:rej-resnet34}
\end{figure}

\begin{figure}[!htbp]
    \centering
    \begin{subfigure}[t]{0.24\linewidth}
        \centering
        \includegraphics[width=\linewidth]{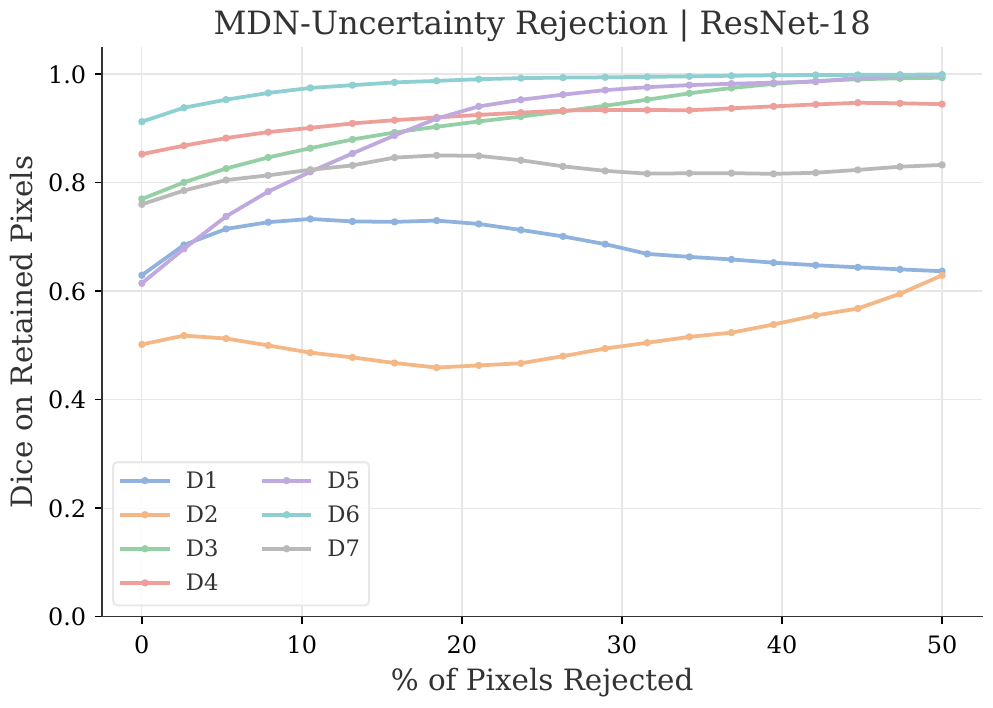}
        \caption{Epistemic-uncertainty ranking: Dice}
    \end{subfigure}\hfill
    \begin{subfigure}[t]{0.24\linewidth}
        \centering
        \includegraphics[width=\linewidth]{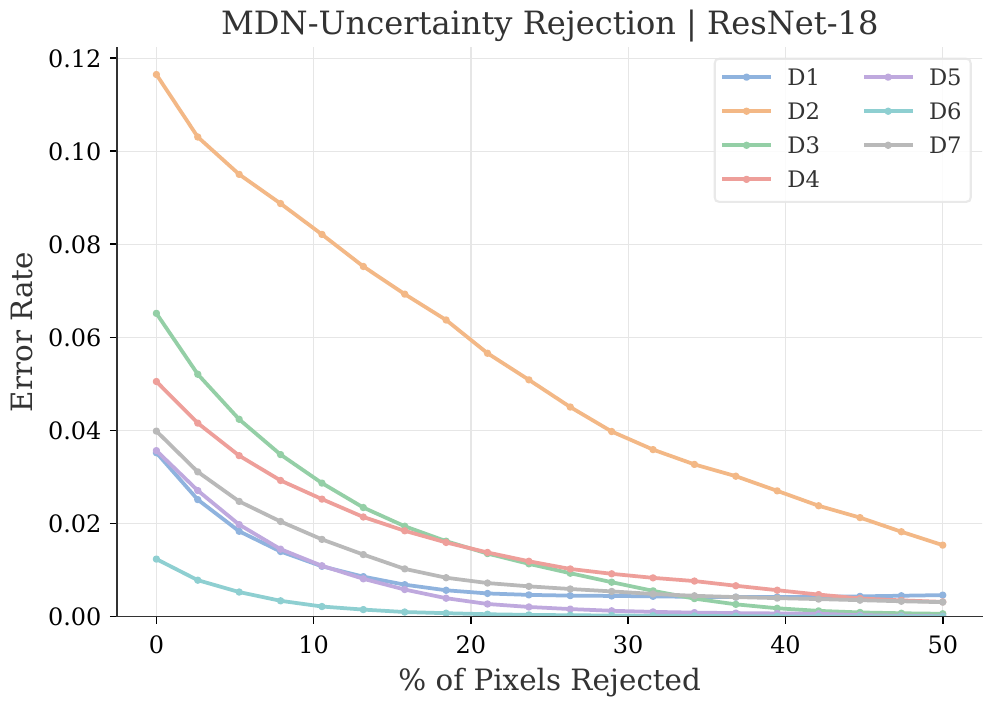}
        \caption{Epistemic-uncertainty ranking: error rate}
    \end{subfigure}\hfill
    \begin{subfigure}[t]{0.24\linewidth}
        \centering
        \includegraphics[width=\linewidth]{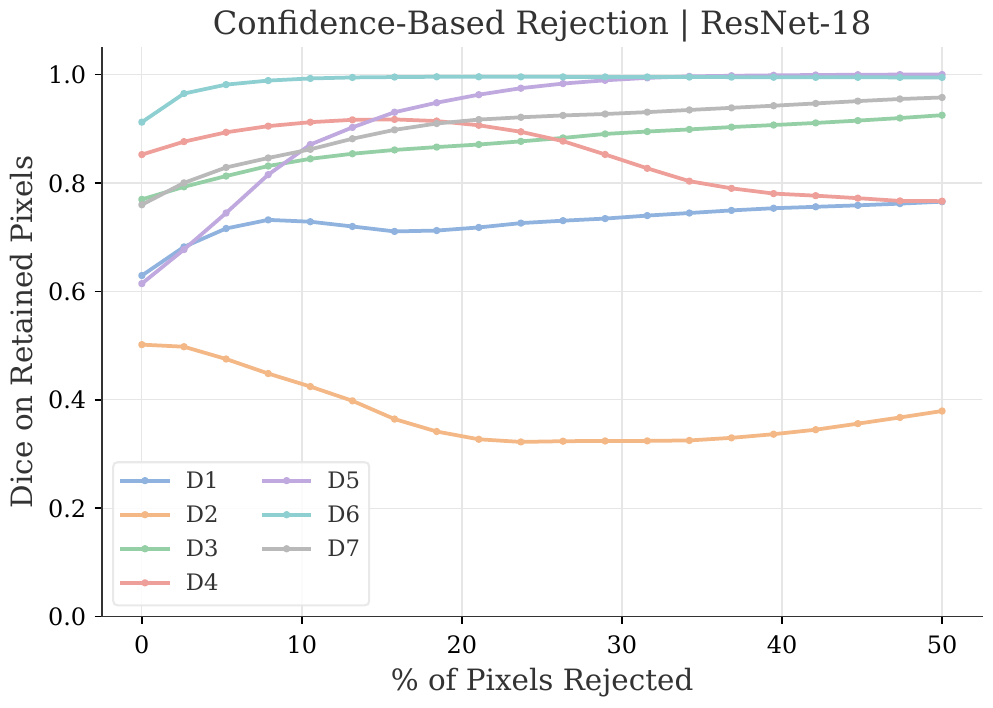}
        \caption{Confidence ranking: Dice}
    \end{subfigure}\hfill
    \begin{subfigure}[t]{0.24\linewidth}
        \centering
        \includegraphics[width=\linewidth]{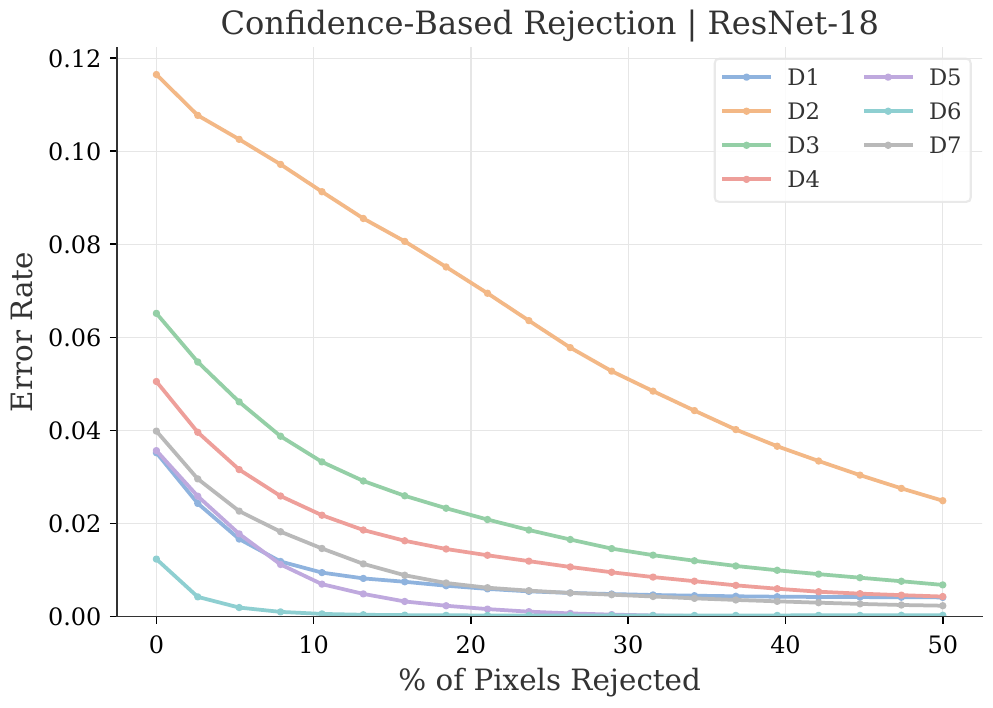}
        \caption{Confidence ranking: error rate}
    \end{subfigure}
    \caption{Uncertainty-based rejection curves for ResNet-18.}
    \label{figS:rej-resnet18}
\end{figure}

Retained-pixel Dice and pixel error rate of the C2F model against the percentage of pixels rejected, ranked by epistemic uncertainty or by predicted-class probability, for the six backbones not shown in Fig.~\ref{fig:reject} (Figs.~\ref{figS:rej-convnext_tiny}--\ref{figS:rej-resnet18}).

\subsection{LODO XAI Dashboards}
\label{supp:dash}

\begin{figure}[!htbp]
    \centering
    \includegraphics[width=\figSuppDash]{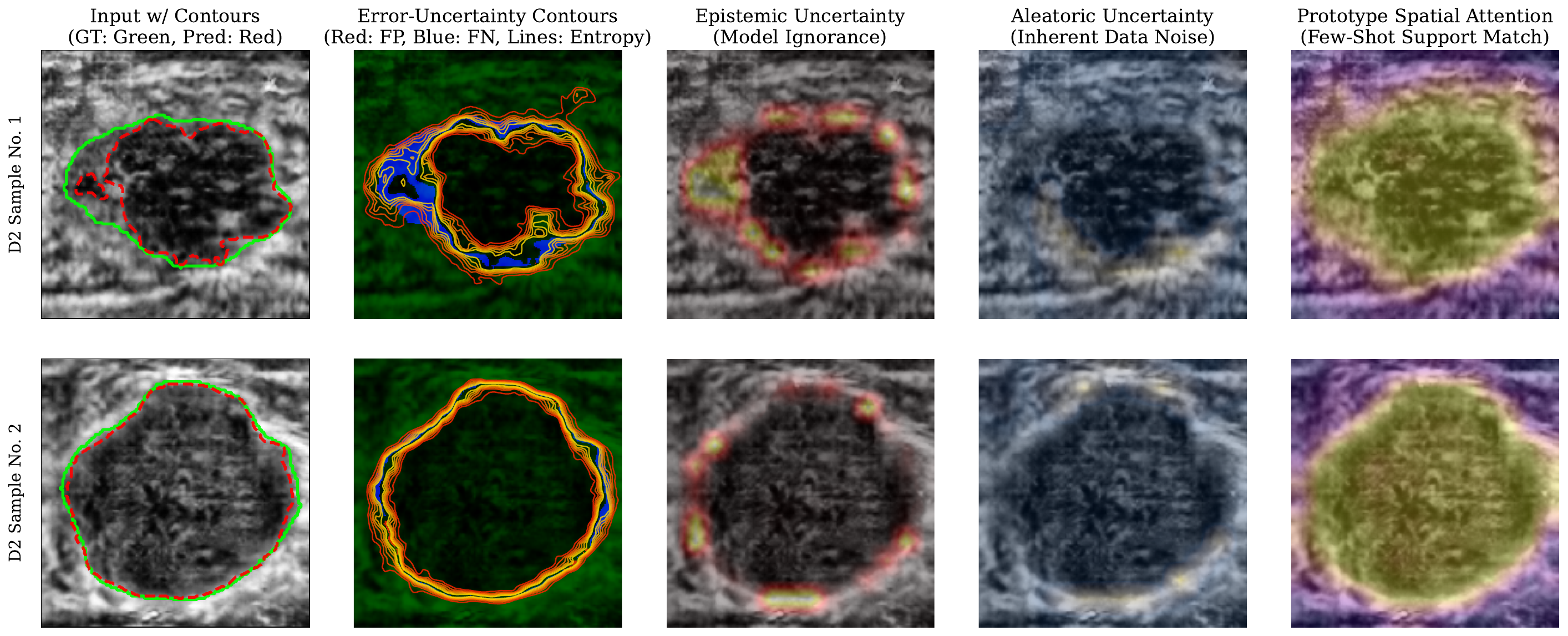}
    \caption{LODO XAI dashboard for $D_2$ (MaxViT-Tiny); layout as in Fig.~\ref{fig:xai-dash}.}
    \label{figS:dash-d2}
\end{figure}

\begin{figure}[!htbp]
    \centering
    \includegraphics[width=\figSuppDash]{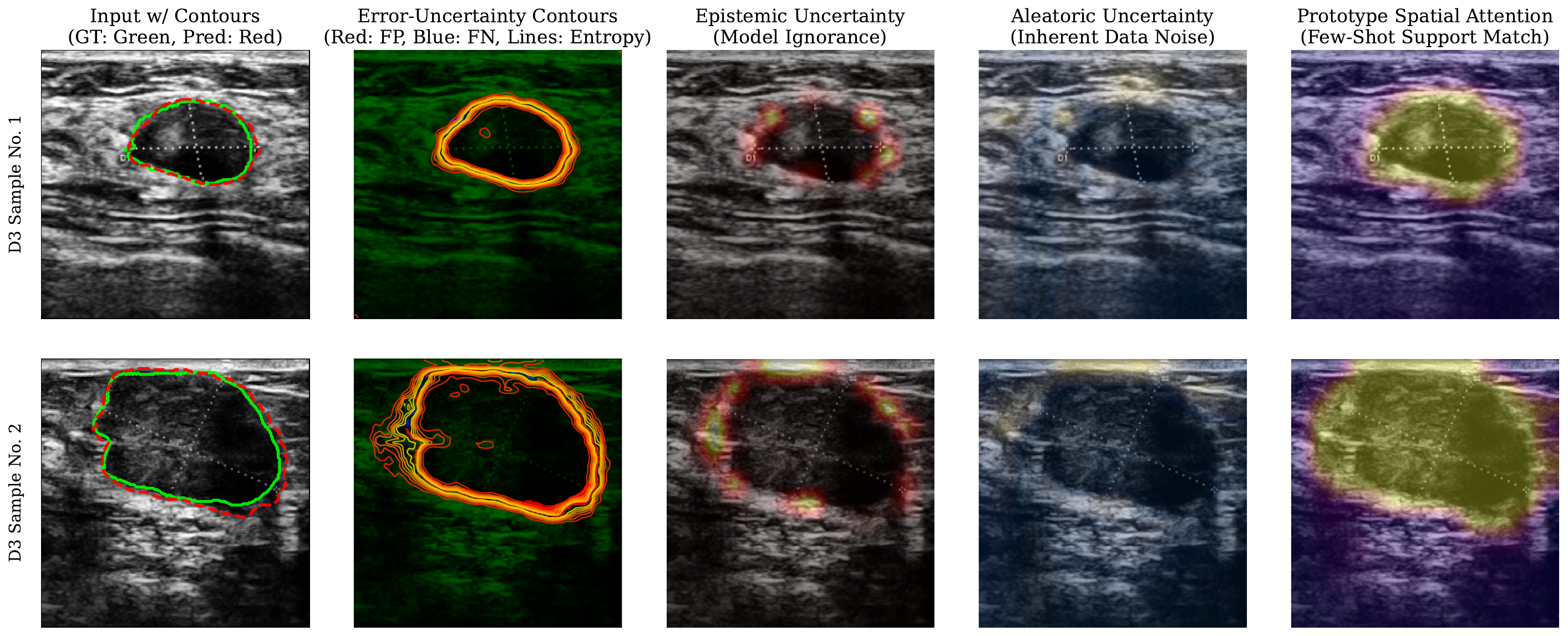}
    \caption{LODO XAI dashboard for $D_3$ (MaxViT-Tiny); layout as in Fig.~\ref{fig:xai-dash}.}
    \label{figS:dash-d3}
\end{figure}

\begin{figure}[!htbp]
    \centering
    \includegraphics[width=\figSuppDash]{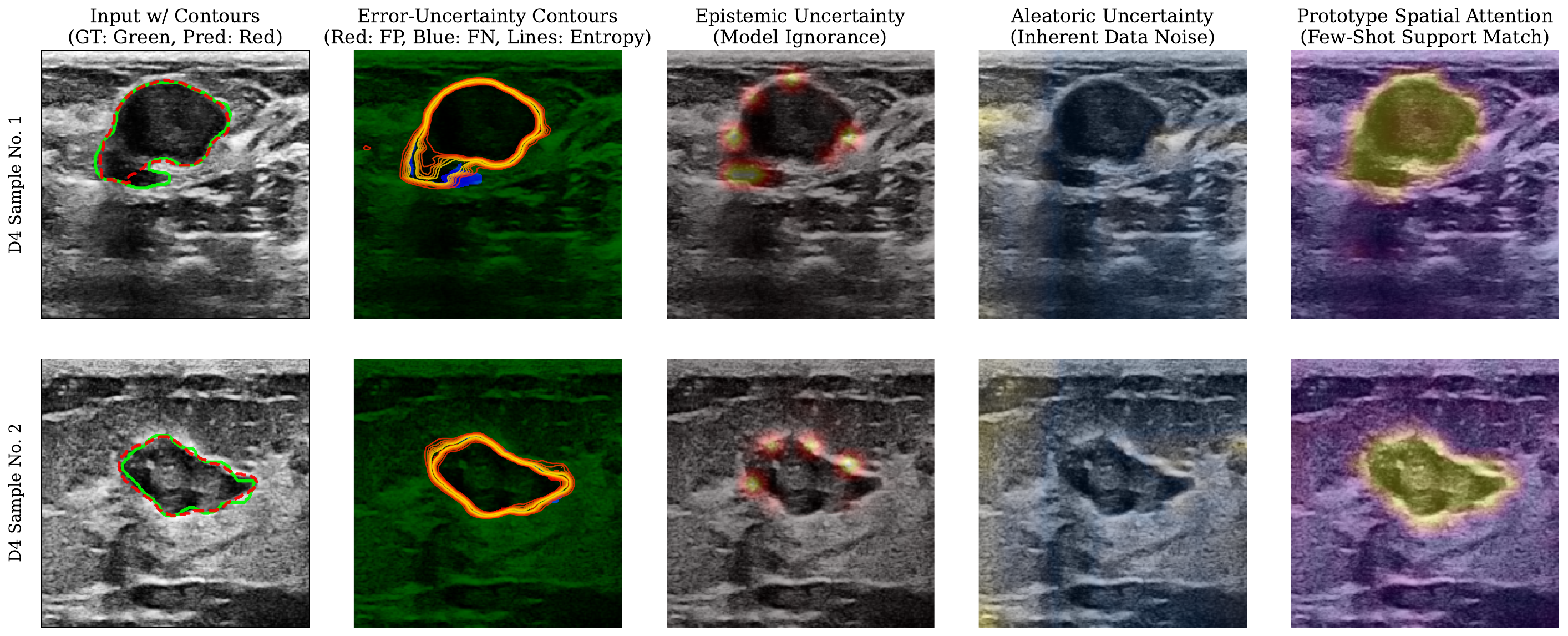}
    \caption{LODO XAI dashboard for $D_4$ (MaxViT-Tiny); layout as in Fig.~\ref{fig:xai-dash}.}
    \label{figS:dash-d4}
\end{figure}

\begin{figure}[!htbp]
    \centering
    \includegraphics[width=\figSuppDash]{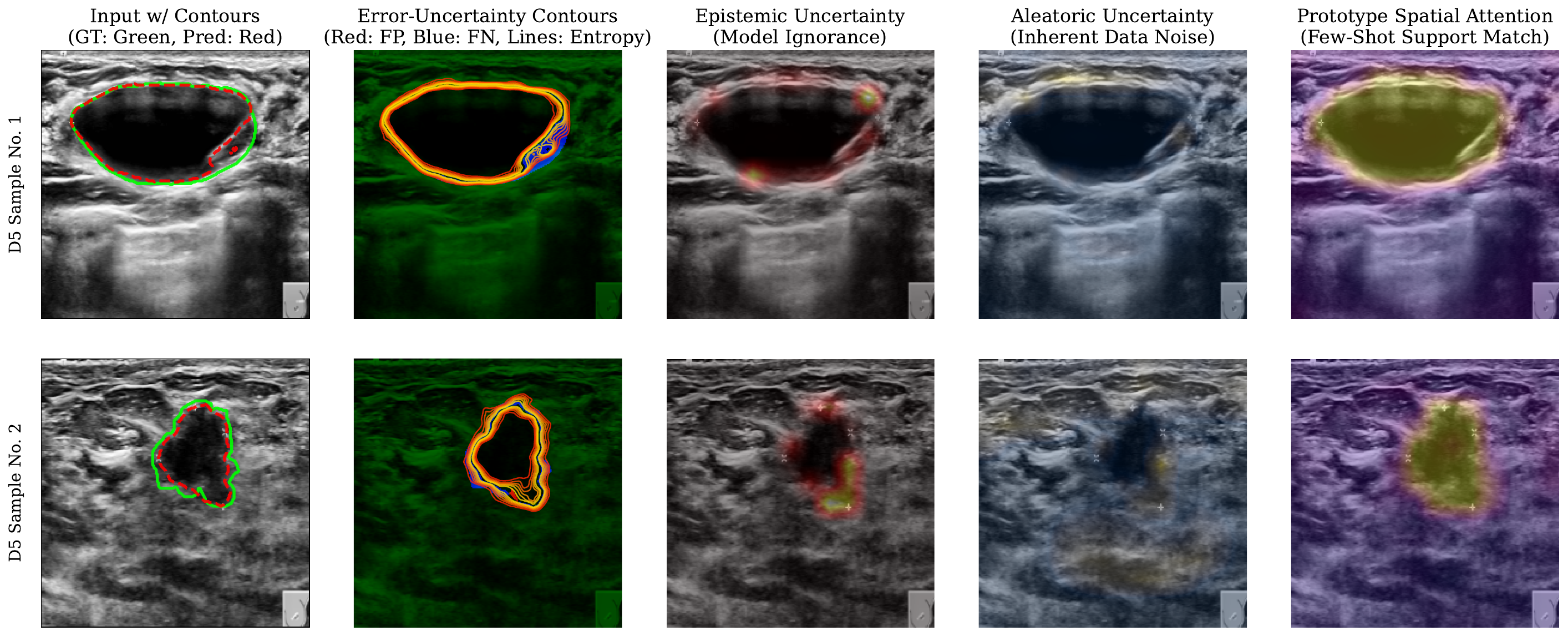}
    \caption{LODO XAI dashboard for $D_5$ (MaxViT-Tiny); layout as in Fig.~\ref{fig:xai-dash}.}
    \label{figS:dash-d5}
\end{figure}

\begin{figure}[!htbp]
    \centering
    \includegraphics[width=\figSuppDash]{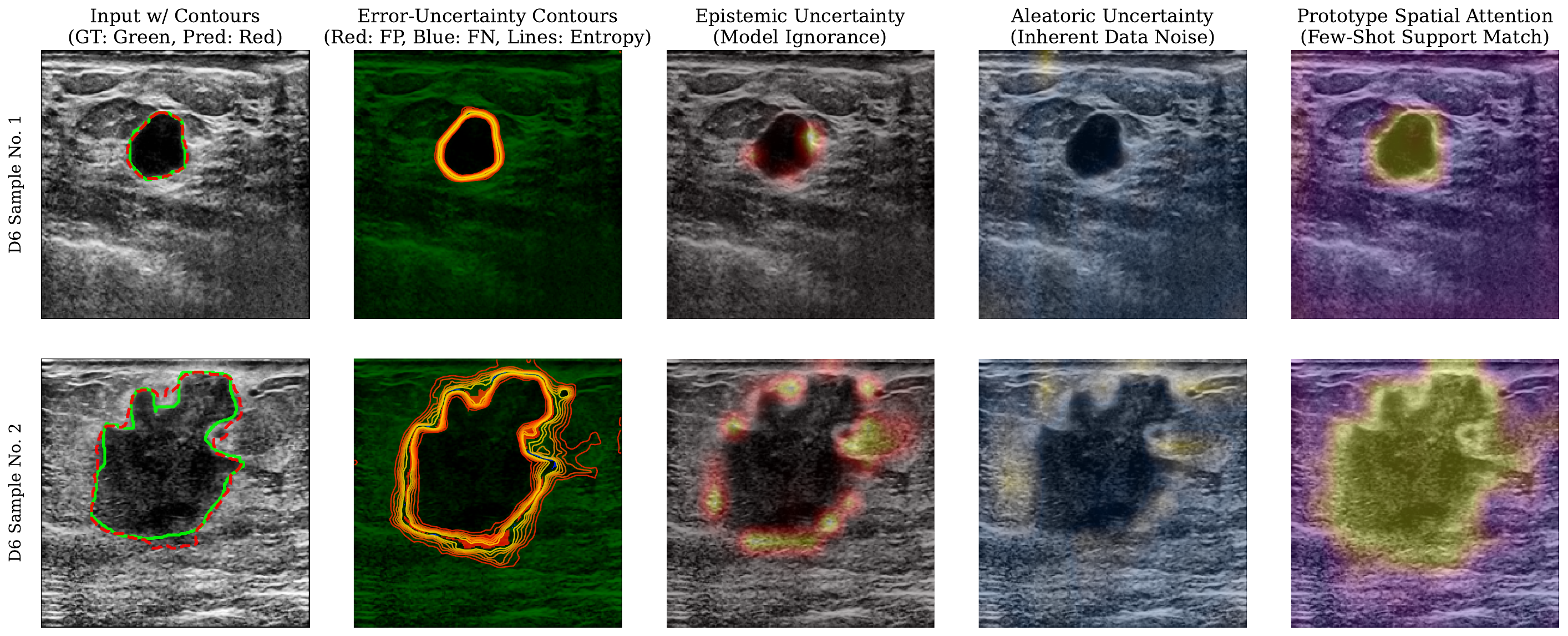}
    \caption{LODO XAI dashboard for $D_6$ (MaxViT-Tiny); layout as in Fig.~\ref{fig:xai-dash}.}
    \label{figS:dash-d6}
\end{figure}

\begin{figure}[!htbp]
    \centering
    \includegraphics[width=\figSuppDash]{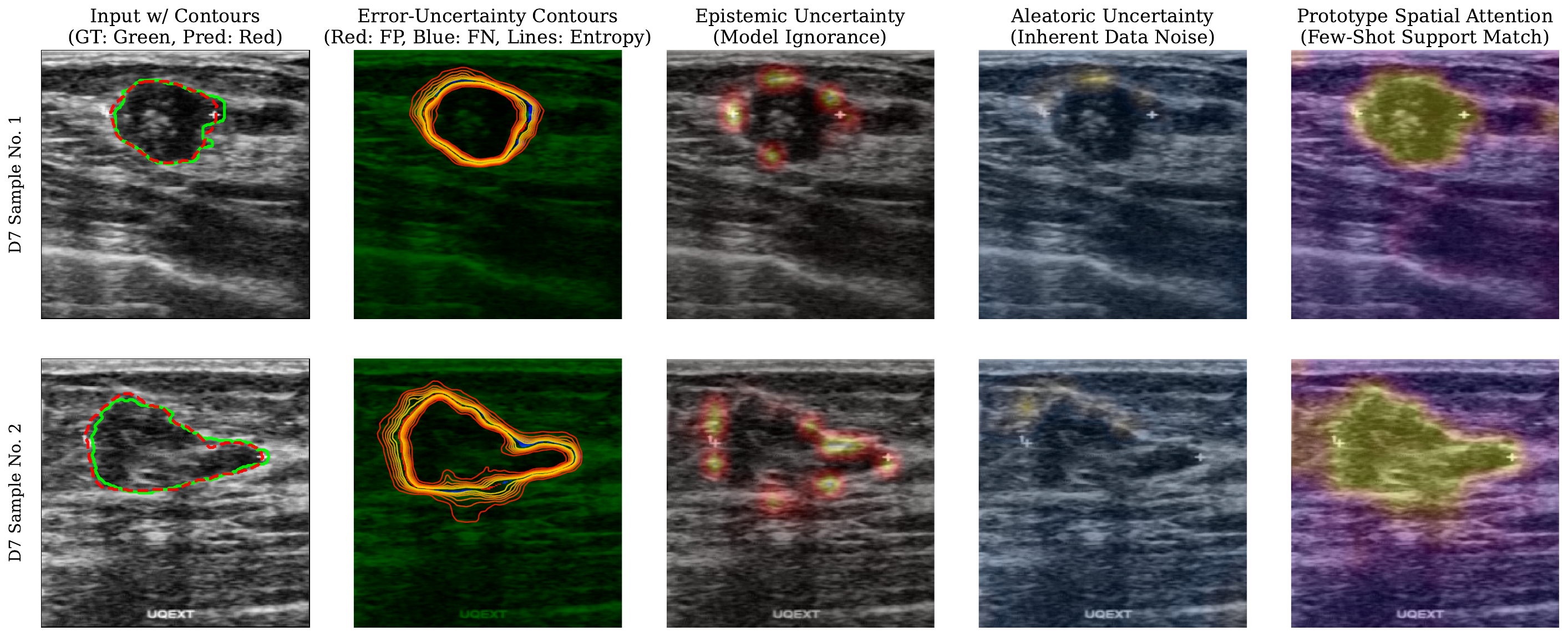}
    \caption{LODO XAI dashboard for $D_7$ (MaxViT-Tiny); layout as in Fig.~\ref{fig:xai-dash}.}
    \label{figS:dash-d7}
\end{figure}

Explainability dashboards of the C2F model with the MaxViT-Tiny backbone for the held-out target datasets $D_2$--$D_7$, two test samples per dataset, in the layout of Fig.~\ref{fig:xai-dash} (Figs.~\ref{figS:dash-d2}--\ref{figS:dash-d7}).

\subsection{Lesion-Level False-Positive Analysis}
\label{supp:fp}

\begin{figure}[!htbp]
    \centering
    \begin{subfigure}[t]{\figSuppThird}
        \centering
        \includegraphics[width=\linewidth]{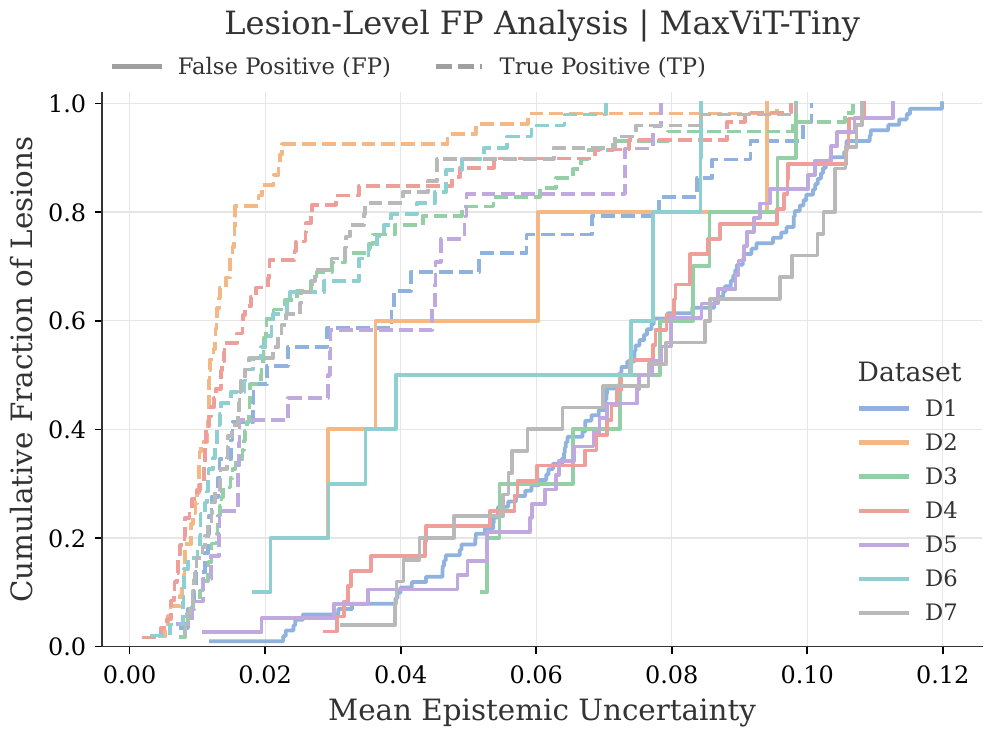}
        \caption{MaxViT-Tiny}
    \end{subfigure}\quad
    \begin{subfigure}[t]{\figSuppThird}
        \centering
        \includegraphics[width=\linewidth]{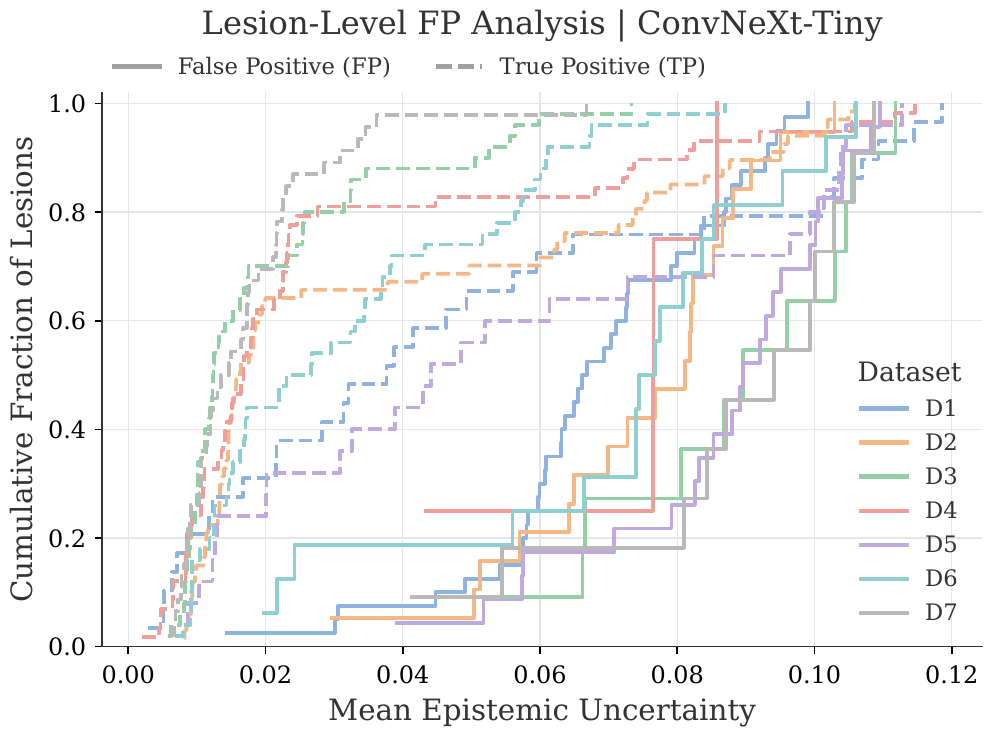}
        \caption{ConvNeXt-Tiny}
    \end{subfigure}\quad
    \begin{subfigure}[t]{\figSuppThird}
        \centering
        \includegraphics[width=\linewidth]{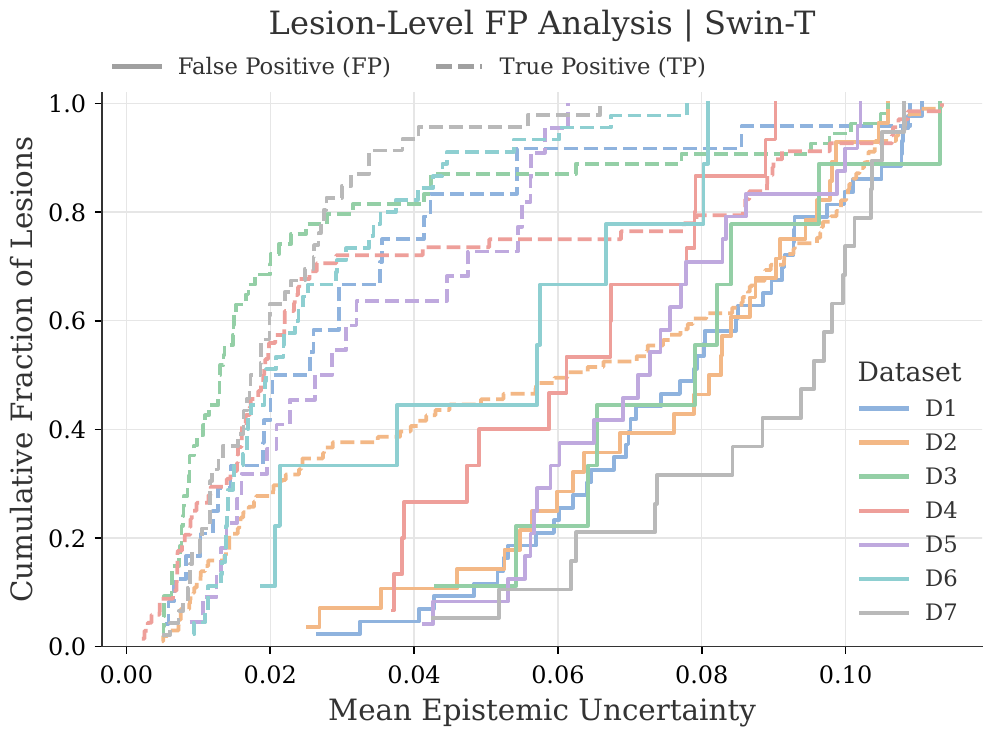}
        \caption{Swin-T}
    \end{subfigure}

    \vspace{0.4em}
    \begin{subfigure}[t]{\figSuppThird}
        \centering
        \includegraphics[width=\linewidth]{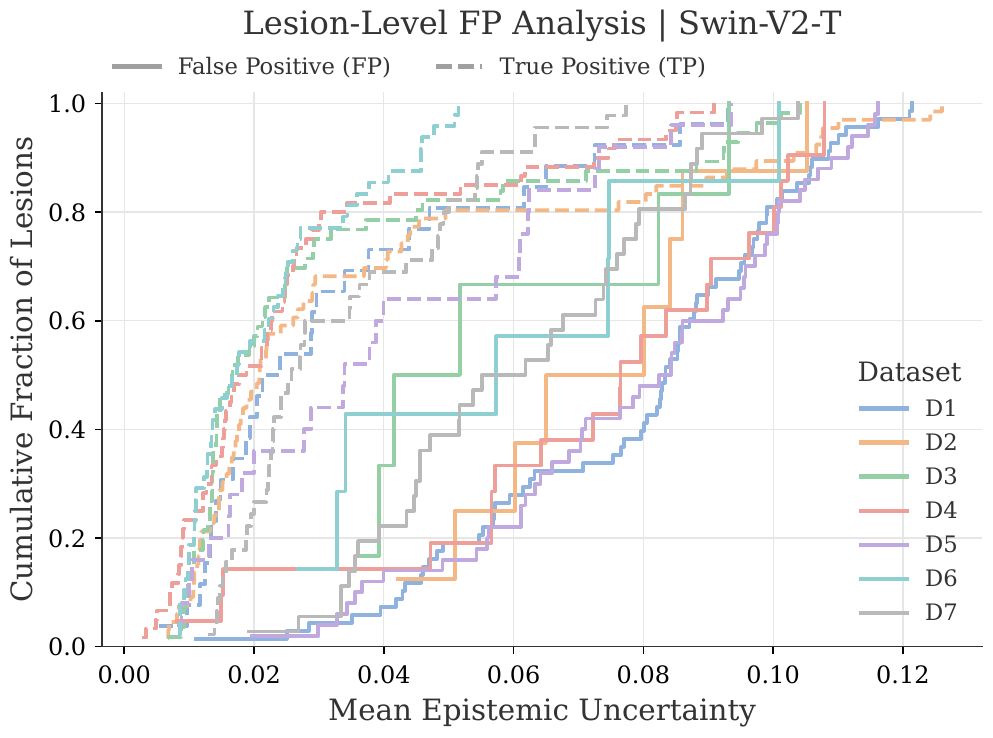}
        \caption{Swin-V2-T}
    \end{subfigure}\quad
    \begin{subfigure}[t]{\figSuppThird}
        \centering
        \includegraphics[width=\linewidth]{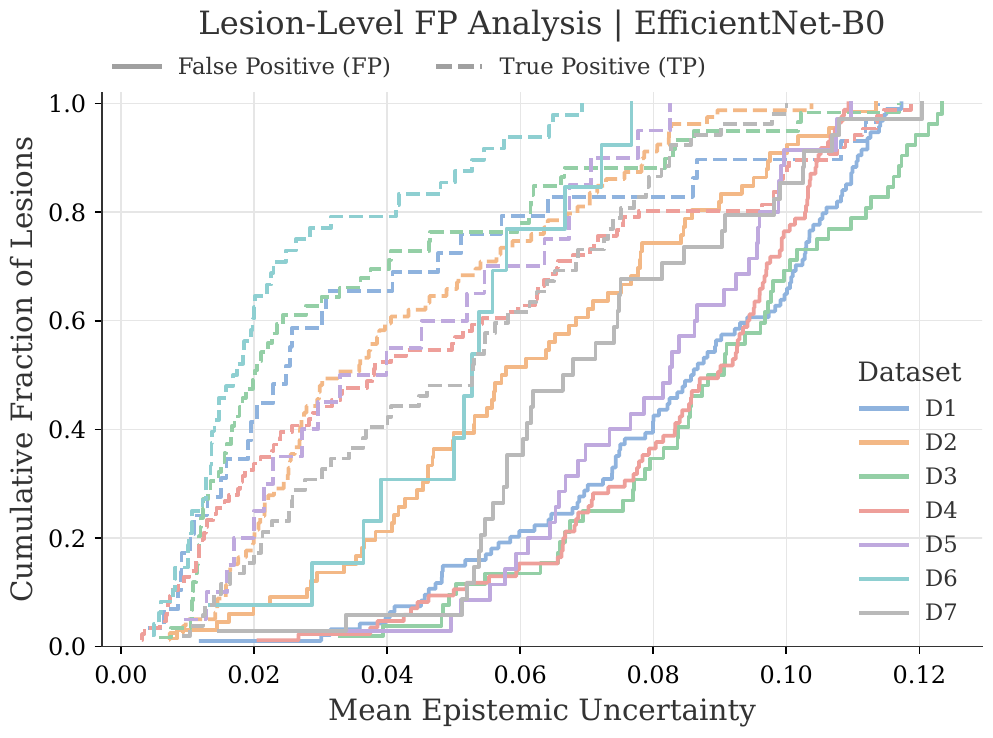}
        \caption{EfficientNet-B0}
    \end{subfigure}\quad
    \begin{subfigure}[t]{\figSuppThird}
        \centering
        \includegraphics[width=\linewidth]{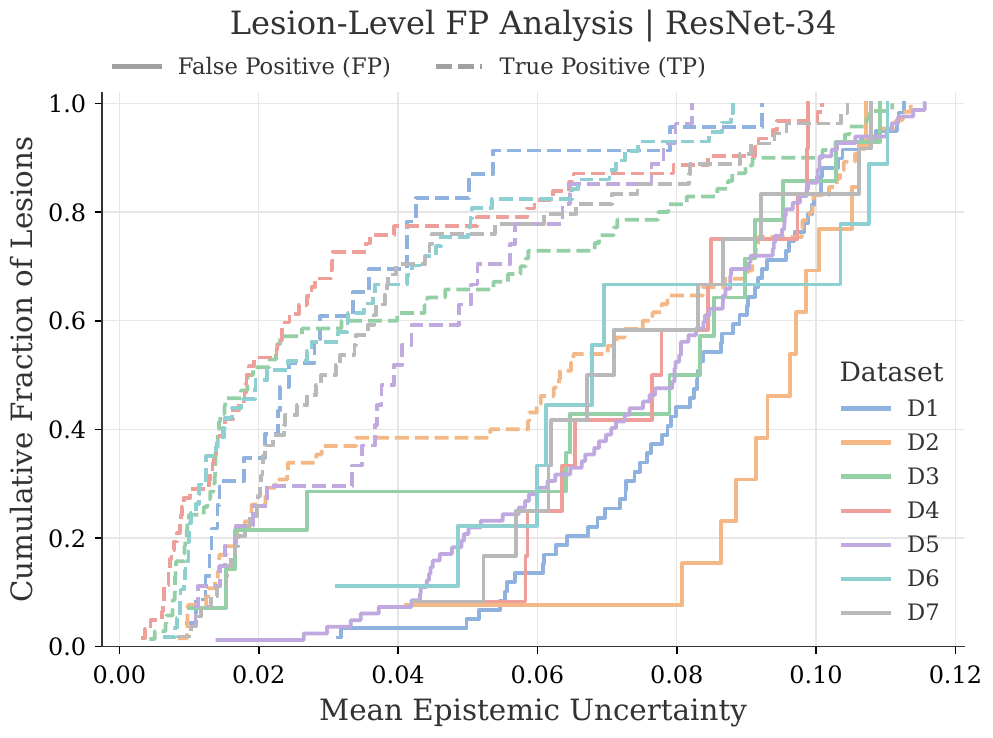}
        \caption{ResNet-34}
    \end{subfigure}

    \vspace{0.4em}
    \begin{subfigure}[t]{\figSuppThird}
        \centering
        \includegraphics[width=\linewidth]{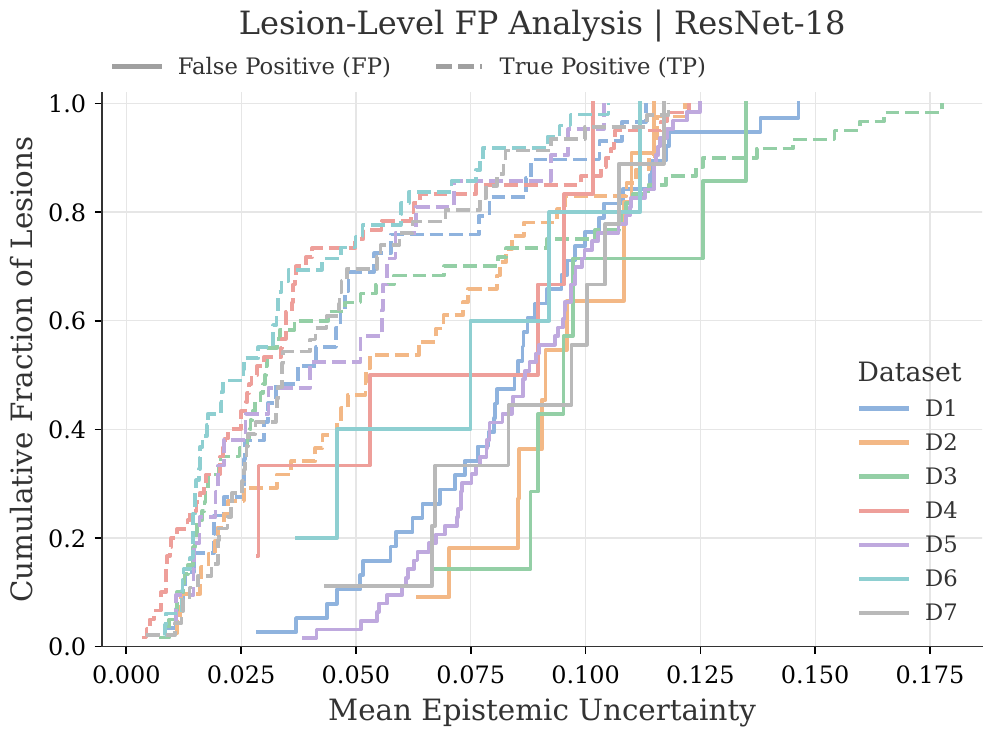}
        \caption{ResNet-18}
    \end{subfigure}
    \caption{Lesion-level false-positive analysis for each backbone.}
    \label{figS:fp}
\end{figure}

Empirical cumulative distributions of the mean epistemic uncertainty of false-positive and true-positive predicted lesions of the C2F model, one line per target dataset, for all seven backbones (Fig.~\ref{figS:fp}).

\subsection{Head Comparison on the Audit Episodes}
\label{supp:audit-heads}

\begin{figure}[!htbp]
    \centering
    \includegraphics[width=\figSuppAudit]{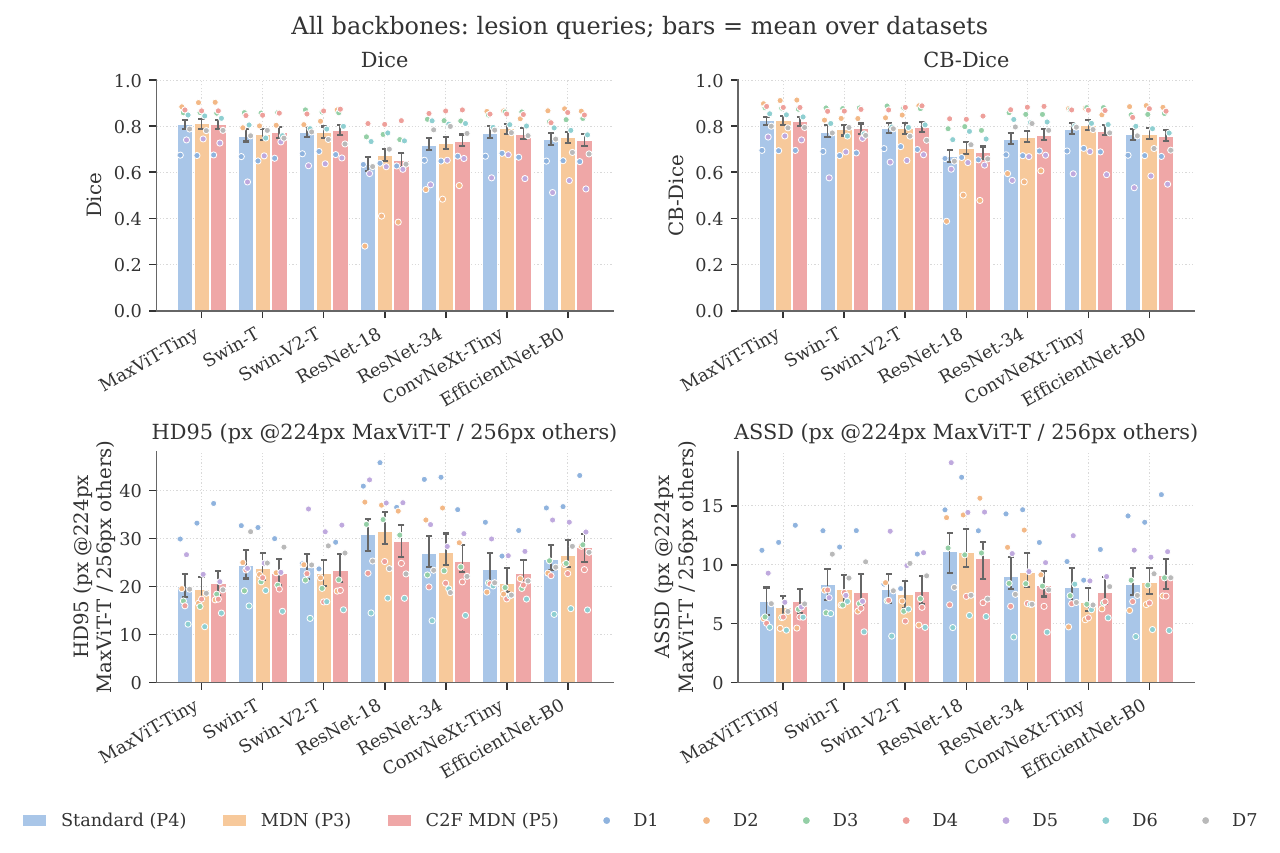}
    \caption{Segmentation metrics of the three heads on the audit episodes (lesion queries): Dice, class-balanced Dice (CB-Dice), HD95, and ASSD. Bars: mean over the seven target datasets with 95\% confidence intervals; dots: individual datasets ($D_1$--$D_7$). HD95 and ASSD are in pixels (224 × 224 inputs for MaxViT-Tiny, 256 × 256 inputs for the other backbones).}
    \label{figS:audit-phase}
\end{figure}

\begin{figure}[!htbp]
    \centering
    \includegraphics[width=0.72\textwidth]{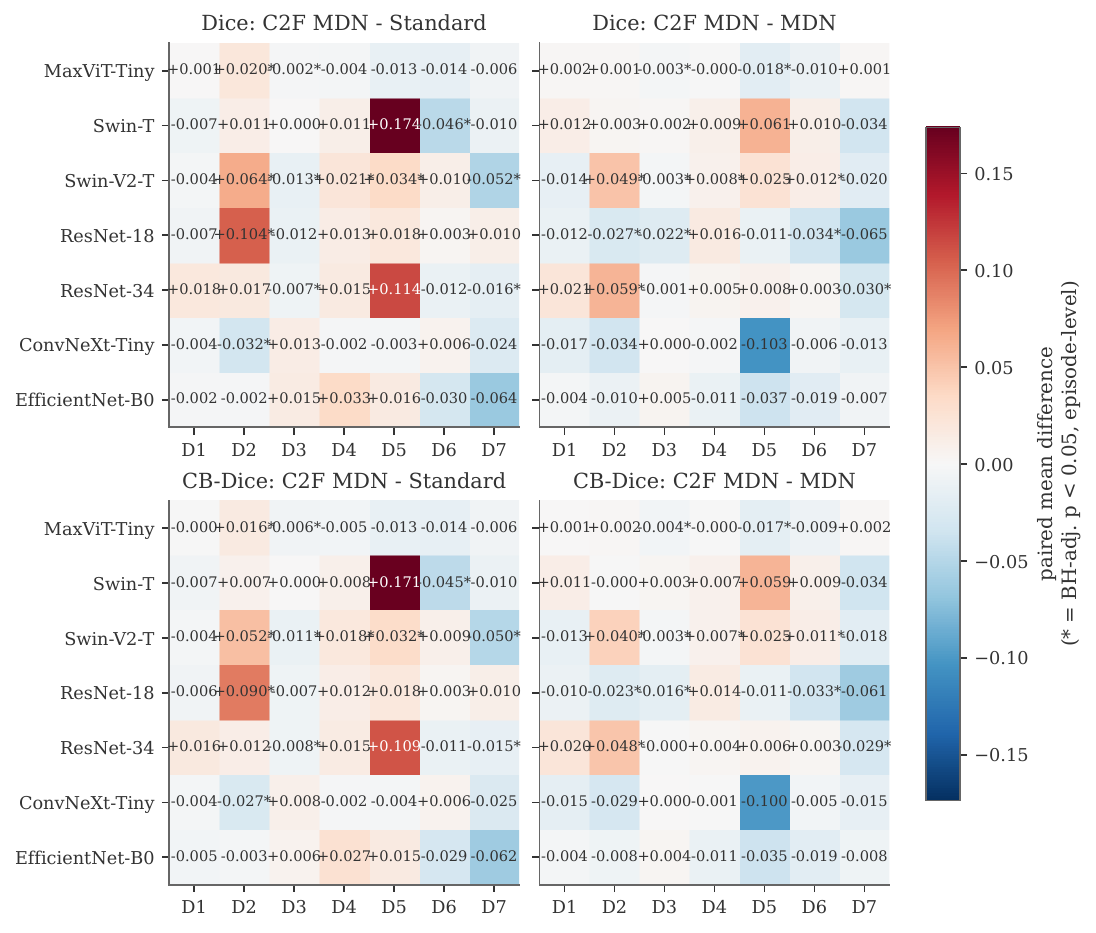}
    \caption{Paired mean difference in Dice (top) and CB-Dice (bottom) between the C2F model and the Standard head (left) or the MDN head (right), for each backbone and target dataset (lesion queries). Asterisks mark episode-level BH-adjusted $p<0.05$.}
    \label{figS:audit-heat}
\end{figure}

Lesion-query segmentation metrics of the Standard, MDN, and C2F heads on the identical audit episodes of Section~\ref{sec:xai-audit}, for all seven backbones and target datasets (Figs.~\ref{figS:audit-phase} and~\ref{figS:audit-heat}).

\subsection{Pixel Error Detection Across Datasets}
\label{supp:audit-pix}

\begin{figure}[!htbp]
    \centering
    \includegraphics[width=0.70\textwidth]{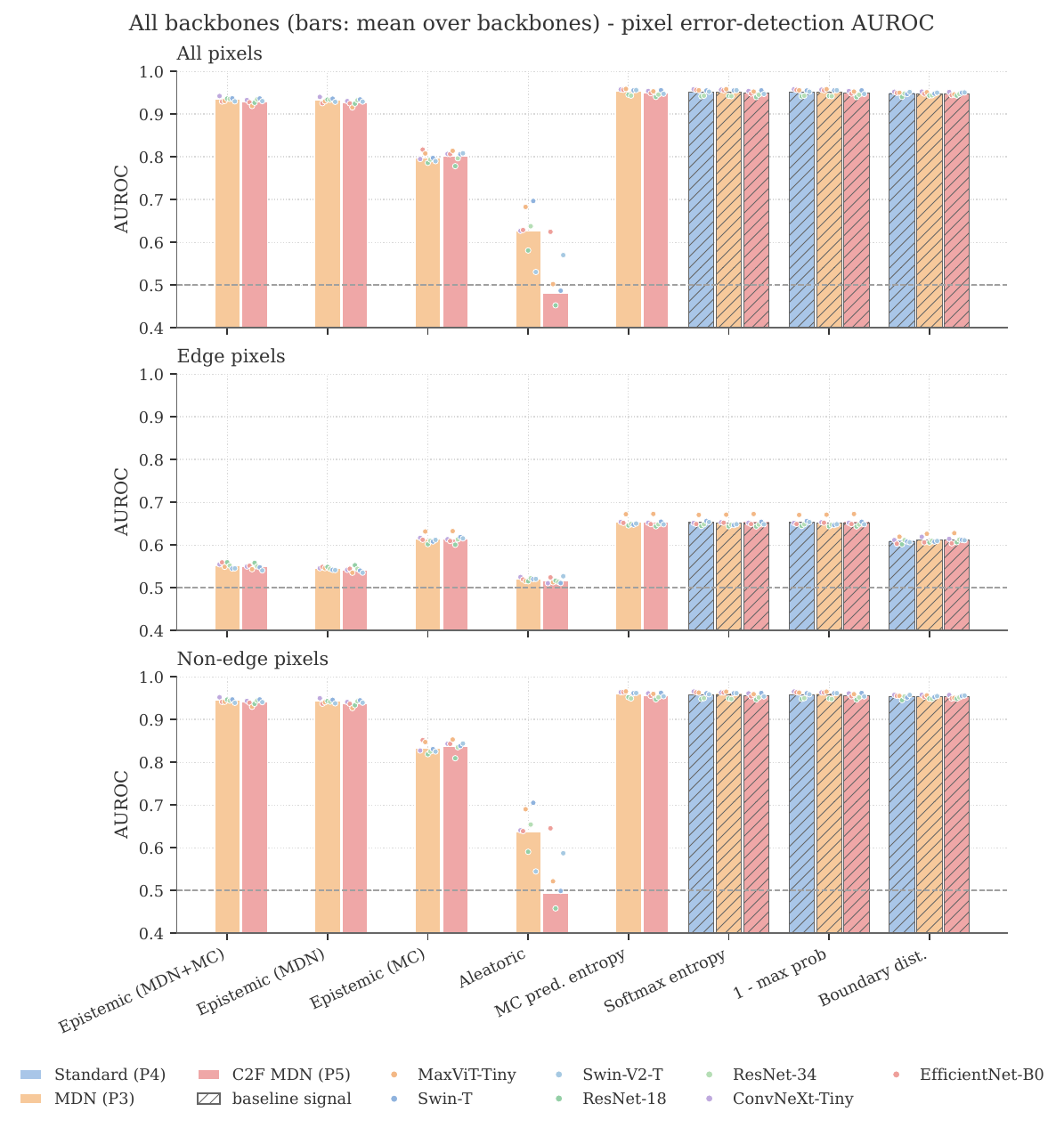}
    \caption{Pixel error-detection AUROC for all pixels, edge pixels (within 3 pixels of the reference contour), and non-edge pixels. Bars: mean over backbones; dots: individual backbones; hatched bars: baseline uncertainty measures available to every head; dashed line: chance level.}
    \label{figS:audit-err}
\end{figure}

Pixel error-detection AUROC of every uncertainty level and baseline by pixel stratum (Table~\ref{tabS:strata}, Fig.~\ref{figS:audit-err}), and the per-dataset AUROC of the main uncertainty measures (Table~\ref{tabS:domain-auroc}). Error ranking was less reliable within 3 pixels of the reference contour (edge band) than over all pixels: all uncertainty measures reached AUROC 0.52--0.65 there, with $\mathcal{U}_{\mathrm{e}}$ at 0.55 against 0.65 for softmax entropy and 0.61 for the contour-distance baseline. The edge band is defined from the reference contour whereas the contour-distance baseline uses the predicted contour, so the two are not strictly matched.

\begin{table}[!htbp]
\centering
\caption{Pixel error-detection AUROC ($\uparrow$) over all pixels and within the edge band (3 pixels around the reference contour), averaged over the 49 backbone--dataset configurations. Dashes: uncertainty measure not defined for the Standard head.}
\footnotesize
\setlength{\tabcolsep}{4pt}%
\begin{tabular}{@{}lcccccc@{}}
\toprule
 & \multicolumn{2}{c}{\textbf{Standard}} & \multicolumn{2}{c}{\textbf{MDN}} & \multicolumn{2}{c}{\textbf{C2F}} \\
\cmidrule(lr){2-3}\cmidrule(lr){4-5}\cmidrule(l){6-7}
\textbf{Uncertainty measure} & All & Edge & All & Edge & All & Edge \\
\midrule
Epistemic $\mathcal{U}_{\mathrm{e}}$ (MDN+MC) & -- & -- & 0.934 & 0.552 & 0.929 & 0.549 \\
Epistemic, mixture only $\mathcal{U}_{\mathrm{m}}$ & -- & -- & 0.932 & 0.545 & 0.927 & 0.542 \\
Epistemic, MC only $\mathcal{U}_{\mathrm{I}}$ & -- & -- & 0.798 & 0.613 & 0.802 & 0.615 \\
Aleatoric $\mathcal{U}_{\mathrm{a}}$ & -- & -- & 0.626 & 0.520 & 0.482 & 0.517 \\
MC predictive entropy & -- & -- & 0.953 & 0.653 & 0.949 & 0.653 \\
Softmax entropy & 0.952 & 0.653 & 0.952 & 0.652 & 0.949 & 0.653 \\
Distance to predicted contour & 0.948 & 0.609 & 0.948 & 0.612 & 0.947 & 0.613 \\
\bottomrule
\end{tabular}
\label{tabS:strata}
\end{table}

\begin{table}[!htbp]
\centering
\caption{Pixel error-detection AUROC ($\uparrow$, all pixels) on each held-out target dataset, averaged over the seven backbones. Epistemic: $\mathcal{U}_{\mathrm{e}}$ (MDN+MC); contour distance: distance to the predicted contour.}
\footnotesize
\setlength{\tabcolsep}{4pt}%
\begin{tabular}{@{}lcccccc@{}}
\toprule
 & \textbf{Standard} & \multicolumn{2}{c}{\textbf{MDN}} & \multicolumn{3}{c}{\textbf{C2F}} \\
\cmidrule(lr){2-2}\cmidrule(lr){3-4}\cmidrule(l){5-7}
\textbf{Dataset} & Softmax ent. & Epistemic & Softmax ent. & Epistemic & Softmax ent. & Contour dist. \\
\midrule
$D_1$ & 0.923 & 0.911 & 0.928 & 0.899 & 0.918 & 0.933 \\
$D_2$ & 0.944 & 0.932 & 0.936 & 0.933 & 0.947 & 0.938 \\
$D_3$ & 0.951 & 0.929 & 0.948 & 0.923 & 0.943 & 0.941 \\
$D_4$ & 0.959 & 0.927 & 0.954 & 0.924 & 0.956 & 0.945 \\
$D_5$ & 0.942 & 0.941 & 0.952 & 0.931 & 0.942 & 0.942 \\
$D_6$ & 0.981 & 0.962 & 0.983 & 0.962 & 0.980 & 0.979 \\
$D_7$ & 0.960 & 0.937 & 0.964 & 0.934 & 0.955 & 0.953 \\
\midrule
Mean & 0.952 & 0.934 & 0.952 & 0.929 & 0.949 & 0.947 \\
\bottomrule
\end{tabular}
\label{tabS:domain-auroc}
\end{table}

\subsection{Image-Level Triage and Deferral}
\label{supp:audit-img}

\begin{figure}[!htbp]
    \centering
    \includegraphics[width=0.90\textwidth]{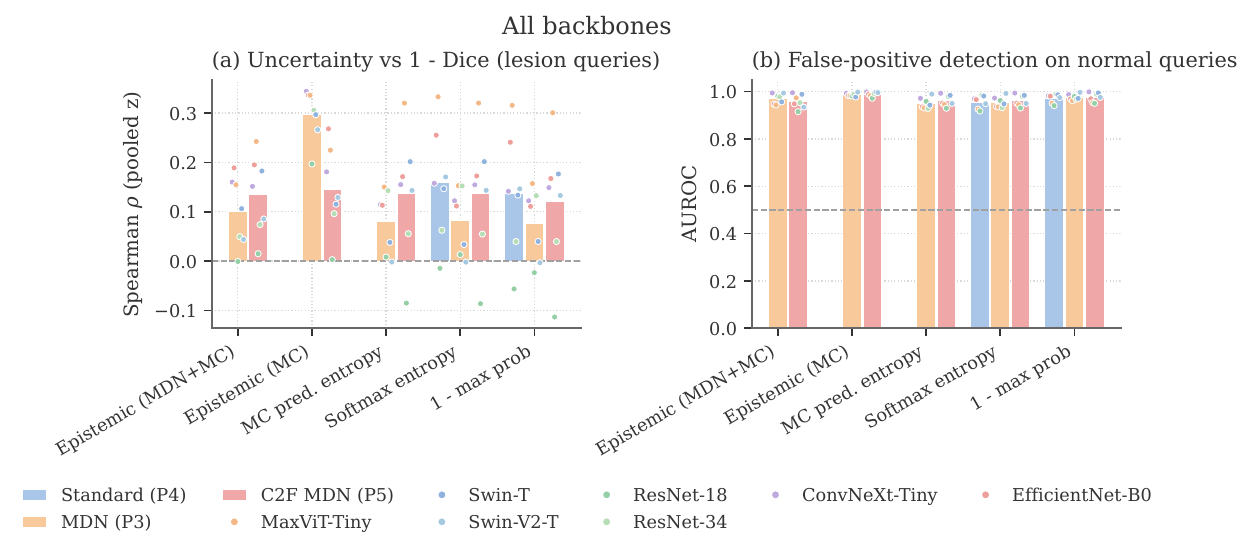}
    \caption{(a)~Spearman correlation between image-level uncertainty and $1-$Dice on lesion queries (pooled $z$). (b)~AUROC for detecting false-positive predictions on lesion-free queries ($D_1$, $D_5$). Bars: mean over backbones; dots: individual backbones.}
    \label{figS:audit-triage}
\end{figure}

\begin{figure}[!htbp]
    \centering
    \includegraphics[width=0.86\textwidth]{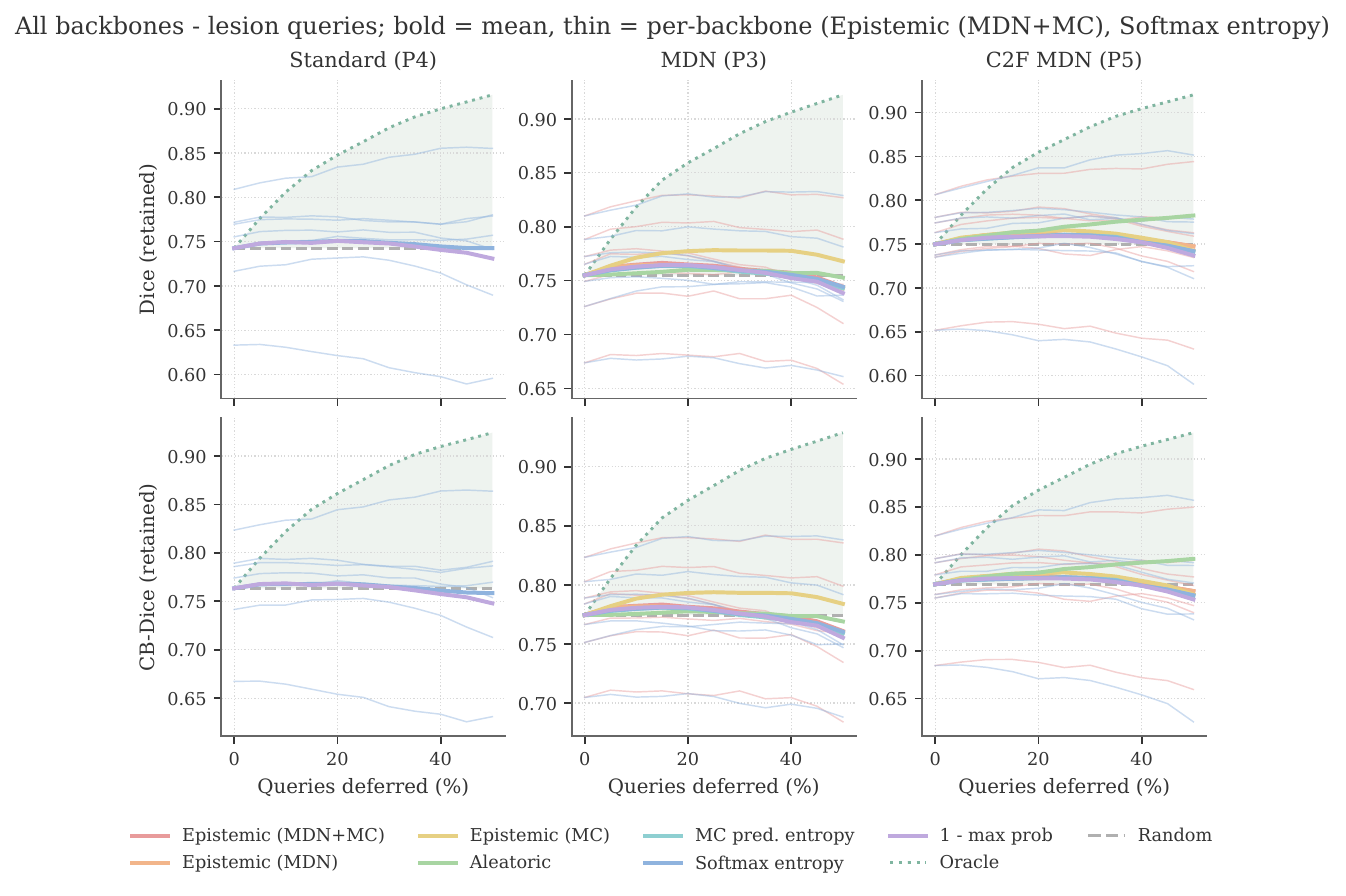}
    \caption{Image-level deferral on lesion queries: Dice (top) and CB-Dice (bottom) of the retained query images against the percentage of query images deferred, for the Standard, MDN, and C2F heads. Bold lines: mean over backbones for each uncertainty level; thin lines: individual backbones for the epistemic uncertainty level and softmax entropy; dotted: oracle (worst-first) deferral; dashed: random deferral; shading: region between random and oracle.}
    \label{figS:audit-defer}
\end{figure}

Image-level triage and false-positive detection (Fig.~\ref{figS:audit-triage}) and image-level deferral curves on lesion queries (Fig.~\ref{figS:audit-defer}).

\subsection{Prototype-Attention Deletion Test}
\label{supp:audit-del}

\begin{figure}[!htbp]
    \centering
    \includegraphics[width=0.60\textwidth]{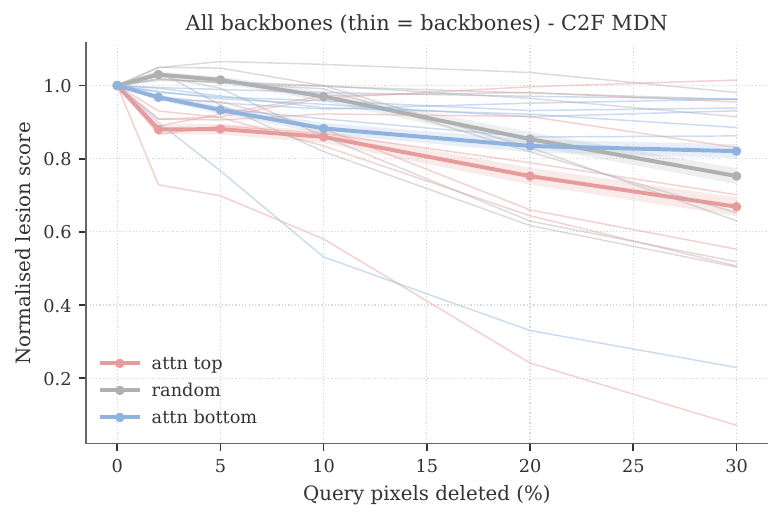}
    \caption{Deletion test of the prototype attention map (C2F model): normalized lesion score against the percentage of query pixels deleted in order of decreasing attention (top), random order, or increasing attention (bottom). Bold lines: mean pooled over backbones with 95\% band; thin lines: individual backbones.}
    \label{figS:audit-del}
\end{figure}

Deletion test of the prototype attention map of the C2F model (Table~\ref{tabS:deletion}, Fig.~\ref{figS:audit-del}). Removing the highest-attention pixels lowered the normalized lesion score significantly more than random removal in two of the seven backbones (EfficientNet-B0, $-0.137$; Swin-V2-T, $-0.064$; adjusted $p<0.001$). In EfficientNet-B0, removing the lowest-attention pixels had a similar effect ($-0.117$), so the effect was not specific to the attention order, whereas Swin-V2-T showed a larger effect for top than for bottom deletion ($-0.064$ vs.\ $-0.028$). In the other five backbones, top deletion did not differ from random deletion after correction. The test replaces pixels by the image mean, which shifts the input distribution, and was therefore interpreted only relative to random deletion. ResNet-18 contributed 121 of 210 pairs (one on $D_2$ and none on $D_3$ or $D_5$).

\begin{table}[!htbp]
\centering
\caption{Deletion test of the prototype attention map (C2F model). Difference in the area under the normalized lesion-score curve relative to random deletion (mean and 95\% image-level interval); negative values mean that the score fell faster than under random deletion. Adjusted $p$: Wilcoxon signed-rank test with BH correction within each backbone. Pairs: lesion queries pooled over the target datasets.}
\footnotesize
\setlength{\tabcolsep}{4pt}%
\begin{tabular}{@{}lcccccc@{}}
\toprule
 & & \multicolumn{2}{c}{\textbf{Top attention $-$ random}} & \multicolumn{2}{c}{\textbf{Bottom attention $-$ random}} \\
\cmidrule(lr){3-4}\cmidrule(l){5-6}
\textbf{Backbone} & \textbf{Pairs} & Difference [95\% CI] & Adj.\ $p$ & Difference [95\% CI] & Adj.\ $p$ \\
\midrule
MaxViT-Tiny & 210 & $-0.009$ [$-0.017$, $-0.001$] & 0.262 & $-0.003$ [$-0.009$, $+0.003$] & 0.536 \\
ConvNeXt-Tiny & 210 & $-0.001$ [$-0.010$, $+0.009$] & 0.150 & $-0.007$ [$-0.016$, $+0.005$] & 0.005 \\
Swin-T & 210 & $+0.003$ [$-0.011$, $+0.017$] & 0.863 & $+0.018$ [$+0.006$, $+0.031$] & 0.043 \\
EfficientNet-B0 & 210 & $-0.137$ [$-0.148$, $-0.124$] & $<0.001$ & $-0.117$ [$-0.132$, $-0.099$] & $<0.001$ \\
Swin-V2-T & 210 & $-0.064$ [$-0.075$, $-0.054$] & $<0.001$ & $-0.028$ [$-0.039$, $-0.017$] & $<0.001$ \\
ResNet-34 & 210 & $-0.007$ [$-0.021$, $+0.015$] & 0.363 & $+0.040$ [$+0.023$, $+0.057$] & $<0.001$ \\
ResNet-18 & 121 & $+0.010$ [$-0.012$, $+0.037$] & 0.952 & $+0.058$ [$+0.041$, $+0.081$] & $<0.001$ \\
\bottomrule
\end{tabular}
\label{tabS:deletion}
\end{table}

\end{document}